\IfFileExists{elsarticle.cls}{\documentclass[preprint,12pt]{elsarticle}}{\documentclass[11pt]{article}}
\usepackage[T1]{fontenc}
\usepackage[utf8]{inputenc}
\usepackage{lmodern}
\usepackage{amsmath}
\usepackage{graphicx}
\usepackage{booktabs}
\usepackage{array}
\usepackage{xcolor}
\usepackage{url}
\usepackage[margin=1in]{geometry}
\usepackage{algorithm}
\usepackage{algpseudocode}
\usepackage{xr-hyper}
\IfFileExists{supplement.aux}{\externaldocument[S-]{supplement}}{}
\usepackage[hidelinks]{hyperref}
\newcommand{\supref}[2]{\ifcsname r@S-#1\endcsname\ref{S-#1}\else #2\fi}
\hypersetup{pdfauthor={Christian Sanchez-Leon, Dongming Chen},
  pdftitle={Specification Conformance and Context Dependence of Pixel Values in the MESSENGER MDIS Image
  Archive}}
\usepackage{orcidlink}
\usepackage{amssymb}
\usepackage{tikz}
\usetikzlibrary{arrows.meta,positioning,calc}
\usepackage[section]{placeins}
\usepackage{etoolbox}

\renewcommand{\paragraph}[1]{\par\textit{#1.}\ \ignorespaces}
\AtBeginDocument{\renewcommand{\_}{\textunderscore\penalty300\relax}}

\makeatletter
\@ifclassloaded{elsarticle}{}{%
  \let\els@origauthor\author
  \def\els@authors{}
  \renewcommand{\author}[2][]{\g@addto@macro\els@authors{\and #2}}
  \newcommand{\affiliation}[2][]{}
  \newcommand{\ead}[1]{}
  \newcommand{\cortext}[2][]{}
  \newcommand{\corref}[1]{}
  \newcommand{\tnoteref}[1]{}
  \newcommand{\tnotetext}[2][]{}
  \newcommand{\nonumnote}[1]{}
  \newenvironment{keyword}{\par\noindent\textbf{Keywords:} \def\sep{; }}{\par}
  \newenvironment{frontmatter}{}{}
  \let\els@abstract\abstract
  \def\abstract{\expandafter\els@origauthor\expandafter{\els@authors}\maketitle\els@abstract}
}
\makeatother

\makeatletter
\def\mdis@datasets{sanchezleon2026mlite,naif_messsp1000,mdis_ddr_ds,mdis_edr_ds,mdis_cdr_ds,mdis_dem_ds}
\def\mdis@bibitemopt[#1]#2{\mdis@bibitem[#1]{#2}\mdis@dataset{#2}}
\def\mdis@bibitemnoopt#1{\mdis@bibitem{#1}\mdis@dataset{#1}}
\def\mdis@dataset#1{\def\mdis@found{0}%
  \@for\mdis@k:=\mdis@datasets\do{\expandafter\ifstrequal\expandafter{\mdis@k}{#1}{\def\mdis@found{1}}{}}%
  \ifnum\mdis@found=1 [dataset]\ \fi}
\def\mdis@newbibitem{\@ifnextchar[\mdis@bibitemopt\mdis@bibitemnoopt}
\AtBeginDocument{\let\mdis@bibitem\bibitem\let\bibitem\mdis@newbibitem}
\makeatother

\newcommand{\AgreeEquiv}{123}
\newcommand{\AgreeExact}{87}
\newcommand{\AgreeLimb}{27}

\newcommand{\AgreeTotal}{150}
\newcommand{\BitFineMovedPct}{79.4}
\newcommand{\BitIsisMovedPct}{86.2}
\newcommand{\BitIsisMovedPctNinety}{98.5}
\newcommand{\BitNaiveOneLevel}{1,127}
\newcommand{\BitPercentileMovedPct}{86.7}
\newcommand{\BitPercentileMovedPctNinety}{97.6}
\newcommand{\BitProducts}{1,127}
\newcommand{\BitValidLevels}{224}
\newcommand{\BitValidLevelsMin}{26}
\newcommand{\CdrIf}{281,737}
\newcommand{\CdrImagesNoRa}{1}
\newcommand{\CdrImagesRaOnly}{7,143}

\newcommand{\CdrIndexRows}{694,232}
\newcommand{\CdrIndexSha}{ffacdb55da59}
\newcommand{\CdrIu}{123,616}
\newcommand{\CdrNac}{309,657}
\newcommand{\CdrProductsShared}{11}
\newcommand{\CdrRa}{288,879}
\newcommand{\CdrWac}{384,575}
\newcommand{\CdrWithoutEdr}{0}
\newcommand{\CmpBayesAboveOne}{25}
\newcommand{\CmpBayesHi}{0.0}
\newcommand{\CmpBayesLo}{0.0}
\newcommand{\CmpBayesPct}{0.0}
\newcommand{\CmpBayesPctMax}{18.1}
\newcommand{\CmpBayesPctNinety}{1.1}

\newcommand{\CmpHSV}{0.0}

\newcommand{\CmpHSVMax}{0.7}
\newcommand{\CmpHSVNinety}{0.1}
\newcommand{\CmpHellmanHolds}{234}
\newcommand{\CmpHellmanImages}{234}
\newcommand{\CmpImages}{234}
\newcommand{\CmpMinmaxOneLevel}{234}
\newcommand{\CmpPercentileMovedPct}{94.7}

\newcommand{\CmpValidChanged}{0}
\newcommand{\CmpWinFifteen}{0.0}
\newcommand{\CmpWinFifteenAboveOne}{22}

\newcommand{\CmpWinFifteenMax}{18.7}

\newcommand{\CmpWinSixtyThree}{0.0}
\newcommand{\CmpWinSixtyThreeAboveOne}{22}

\newcommand{\CmpWinSixtyThreeMax}{15.8}

\newcommand{\CmpWinThree}{0.0}
\newcommand{\CmpWinThreeAboveOne}{23}

\newcommand{\CmpWinThreeImages}{227}

\newcommand{\CmpWinThreeMax}{19.4}

\newcommand{\CovWithImages}{279,472}
\newcommand{\CovWithQualityByte}{4,603}
\newcommand{\CovWithSaturated}{8,566}
\newcommand{\CovWithSaturatedMax}{252,719}

\newcommand{\CovWithSaturatedPct}{3.1}
\newcommand{\CovWithSubframe}{1,034}

\newcommand{\CovWithoutQualityByte}{1,936}
\newcommand{\CovWithoutSaturated}{1,936}
\newcommand{\CovWithoutSaturatedMax}{1,044,480}
\newcommand{\CovWithoutSaturatedMedian}{253,500}
\newcommand{\CovWithoutSaturatedPTen}{115,101}

\newcommand{\DdrCdrMercuryNone}{11}
\newcommand{\DdrCdrMercuryNoneNoGeom}{9}

\newcommand{\DdrCmpEmpty}{73}
\newcommand{\DdrCmpFiles}{246}

\newcommand{\DdrEarth}{3}
\newcommand{\DdrImages}{281,512}
\newcommand{\DdrImagesVtwo}{39,086}
\newcommand{\DdrIndexRows}{320,598}
\newcommand{\DdrLabels}{252}

\newcommand{\DdrLabelsPck}{252}

\newcommand{\DdrNotMercury}{115}
\newcommand{\DdrNotMercuryCruise}{115}
\newcommand{\DdrNotMercuryNoGeom}{115}
\newcommand{\DdrVenus}{112}
\newcommand{\DdrWithoutCdr}{1,936}
\newcommand{\DdrWithoutCdrByteTwo}{1,936}
\newcommand{\DdrWithoutCdrMedPct}{63.3}
\newcommand{\DdrWithoutCdrMercury}{1,936}
\newcommand{\DdrWithoutCdrMinPct}{20.1}
\newcommand{\DdrWithoutCdrOverLimit}{1,936}

\newcommand{\EdrIndexRows}{291,008}
\newcommand{\EdrIndexSha}{46cc23dda973}
\newcommand{\EdrMercury}{281,408}
\newcommand{\EdrNac}{156,234}
\newcommand{\EdrOrbitImages}{277,928}
\newcommand{\EdrWac}{134,774}
\newcommand{\EdrWithCdr}{288,880}
\newcommand{\EdrWithoutCdr}{2,128}
\newcommand{\EraImages}{481}

\newcommand{\EraUnmatched}{86}

\newcommand{\GxIndexExpectations}{211}

\newcommand{\GxIndexRows}{1,305,838}
\newcommand{\GxIndexTables}{3}

\newcommand{\GxProductExpectations}{8,607}
\newcommand{\GxProductFailed}{1,687}
\newcommand{\GxProducts}{1,860}
\newcommand{\GxProductsFailed}{676}

\newcommand{\GxVersion}{1.25.0}
\newcommand{\GxViolatedPredicates}{14}

\newcommand{\LagMs}{\textminus 8.1}

\newcommand{\LearnBoundIsis}{22.10}
\newcommand{\LearnBoundMinmax}{41.74}
\newcommand{\LearnBoundOurs}{6.90}
\newcommand{\LearnBoundPctl}{23.92}
\newcommand{\LearnBoundPctlMasked}{27.64}
\newcommand{\LearnBoundPhys}{4.81}
\newcommand{\LearnFolds}{5}
\newcommand{\LearnImages}{254}
\newcommand{\LearnIsisTable}{22.92}

\newcommand{\LearnIsisValue}{23.03}

\newcommand{\LearnIsisWindow}{7.05}

\newcommand{\LearnMinmaxTable}{41.74}

\newcommand{\LearnMinmaxValue}{41.74}

\newcommand{\LearnMinmaxWindow}{41.74}

\newcommand{\LearnOursTable}{7.03}

\newcommand{\LearnOursValue}{7.03}

\newcommand{\LearnOursWindow}{5.93}

\newcommand{\LearnPctlMaskedTable}{28.19}

\newcommand{\LearnPctlMaskedValue}{28.25}

\newcommand{\LearnPctlMaskedWindow}{6.82}

\newcommand{\LearnPctlTable}{24.89}

\newcommand{\LearnPctlValue}{25.02}

\newcommand{\LearnPctlWindow}{6.29}

\newcommand{\LearnPhysTable}{5.67}

\newcommand{\LearnPhysValue}{5.51}

\newcommand{\LearnPhysWindow}{2.42}

\newcommand{\LearnPixels}{10,000}
\newcommand{\LearnSeeds}{3}
\newcommand{\MFourEdrRead}{20}
\newcommand{\MFourFilled}{20}
\newcommand{\MFourPerStratum}{10}
\newcommand{\MFourPopulation}{1,034}
\newcommand{\MFourProducts}{20}
\newcommand{\MFourSeed}{20261128}
\newcommand{\MFourStrata}{2}
\newcommand{\MOneCdrProducts}{220}
\newcommand{\MOnePerStratum}{3}
\newcommand{\MOnePopulation}{281,408}
\newcommand{\MOneProducts}{96}
\newcommand{\MOneSeed}{20261124}
\newcommand{\MOneStrata}{32}
\newcommand{\MOneWithCdr}{94}
\newcommand{\MThreeCdrProducts}{582}
\newcommand{\MThreePerStratum}{40}
\newcommand{\MThreePopulation}{79,229}
\newcommand{\MThreeProducts}{240}
\newcommand{\MThreeSeed}{20260716}
\newcommand{\MThreeStrata}{6}

\newcommand{\MTwoCdrProducts}{336}
\newcommand{\MTwoPerStratum}{3}
\newcommand{\MTwoPopulation}{281,408}
\newcommand{\MTwoProducts}{150}
\newcommand{\MTwoSeed}{20261222}
\newcommand{\MTwoStrata}{50}
\newcommand{\MTwoWithCdr}{150}
\newcommand{\MercuryWithoutCdr}{1,936}

\newcommand{\MliteCornerIdentity}{146}
\newcommand{\MliteCornerRatioMin}{12.3}

\newcommand{\MliteCornerTested}{146}

\newcommand{\MliteImagesOk}{254}
\newcommand{\MliteMFourImages}{20}
\newcommand{\MliteMFourOk}{20}
\newcommand{\MliteMThreeImages}{240}
\newcommand{\MliteMThreeOk}{234}
\newcommand{\MliteMiB}{751.1}
\newcommand{\MlitePixelMMax}{133.8}

\newcommand{\MlitePixelUradMax}{20.1}
\newcommand{\MlitePixelUradMaxMedian}{0.1}
\newcommand{\MliteShareDark}{0.4}
\newcommand{\MliteShareFill}{8.2}
\newcommand{\MliteShareLit}{45.0}
\newcommand{\MliteShareSaturated}{0.1}
\newcommand{\MliteShareSpace}{45.2}
\newcommand{\MliteShareUnlit}{1.1}
\newcommand{\MliteTiles}{2,927}
\newcommand{\NaiveHellmanHolds}{234}
\newcommand{\NaiveImages}{234}
\newcommand{\NaiveMaskedImages}{28}
\newcommand{\NaiveMaskedMaxPct}{0.6}
\newcommand{\NaiveMinmaxAtPrior}{234}
\newcommand{\NaiveMinmaxMultiPct}{35.5}
\newcommand{\NaiveMinmaxMultiPctMax}{49.9}
\newcommand{\NaiveMinmaxMultiPctNinety}{42.4}
\newcommand{\NaiveMultiImages}{37}
\newcommand{\NaiveOursMultiPct}{2.1}
\newcommand{\NaiveOursMultiPctMax}{18.1}
\newcommand{\NaiveOursMultiPctNinety}{10.2}

\newcommand{\NaivePctAsMinmax}{10}
\newcommand{\NaivePctAsMinmaxBoth}{10}
\newcommand{\NaivePctBetter}{25}
\newcommand{\NaivePctBetterMaxPct}{2.7}
\newcommand{\NaivePctMultiPct}{2.4}
\newcommand{\NaivePctMultiPctMax}{42.4}
\newcommand{\NaivePctMultiPctNinety}{16.1}
\newcommand{\NaivePctSameMulti}{2}
\newcommand{\NaivePctStripImages}{195}
\newcommand{\NaivePctStripPct}{0.4}
\newcommand{\NaivePctWorse}{10}

\newcommand{\NaiveSingleImages}{197}
\newcommand{\NaiveSpecialOverOne}{10}
\newcommand{\NullCdrColumns}{28}
\newcommand{\NullCdrValues}{7,007,492}
\newcommand{\NullEdrColumns}{28}
\newcommand{\NullEdrValues}{3,019,470}
\newcommand{\OfficialPhases}{19}

\newcommand{\PdsFourCdrLids}{694,232}
\newcommand{\PdsFourEdrLids}{291,008}
\newcommand{\PdsFourHosts}{3}

\newcommand{\PdsFourProducts}{20}

\newcommand{\PdsFourRelease}{22 September 2024}

\newcommand{\PixCdrMasked}{1,127}
\newcommand{\PixCdrProducts}{1,127}
\newcommand{\PixEdrImages}{481}
\newcommand{\PixFilledCdrProducts}{20}
\newcommand{\PixFilledImages}{10}
\newcommand{\PixFilledNegativePct}{79.8}
\newcommand{\PixFilledZeroPct}{74.6}
\newcommand{\PixNullPixels}{3,479,808}
\newcommand{\PixOtherSpecial}{0}
\newcommand{\PixOtherZero}{0}
\newcommand{\PixSatPixels}{1,492,211}
\newcommand{\PixSatProducts}{137}
\newcommand{\PixSpecialOnZero}{0}
\newcommand{\PixSpecialPct}{0.4}
\newcommand{\PixSpecialPctMax}{48.8}
\newcommand{\PoolImages}{254}

\newcommand{\PoolIsisAllBayesPooled}{30.49}

\newcommand{\PoolIsisSurfaceBayesPooled}{2.98}

\newcommand{\PoolIsisThreeBayesPooled}{24.01}

\newcommand{\PoolLitImages}{78}

\newcommand{\PoolMinmaxSurfaceBayesPooled}{3.47}

\newcommand{\PoolMinmaxThreeBayesPooled}{50.49}

\newcommand{\PoolMinmaxWinFifteenPooled}{50.31}

\newcommand{\PoolMinmaxWinSixtyThreePooled}{49.82}

\newcommand{\PoolMinmaxWinThreePooled}{50.46}

\newcommand{\PoolOursLitBayesPooled}{0.65}

\newcommand{\PoolOursSurfaceBayesImage}{0.59}
\newcommand{\PoolOursSurfaceBayesPooled}{2.32}
\newcommand{\PoolOursSurfaceBayesPooledHi}{3.40}
\newcommand{\PoolOursSurfaceBayesPooledLo}{1.26}

\newcommand{\PoolOursThreeBayesImage}{0.35}

\newcommand{\PoolOursThreeBayesPooled}{6.20}
\newcommand{\PoolOursThreeBayesPooledHi}{8.65}
\newcommand{\PoolOursThreeBayesPooledLo}{3.71}

\newcommand{\PoolOursThreeHImage}{0.014}

\newcommand{\PoolOursThreeHPooled}{0.275}

\newcommand{\PoolOursThreeIImage}{0.261}

\newcommand{\PoolOursWinFifteenImage}{0.28}
\newcommand{\PoolOursWinFifteenPooled}{6.01}
\newcommand{\PoolOursWinFifteenPooledHi}{8.73}
\newcommand{\PoolOursWinFifteenPooledLo}{3.60}

\newcommand{\PoolOursWinSixtyThreeImage}{0.18}
\newcommand{\PoolOursWinSixtyThreePooled}{4.78}
\newcommand{\PoolOursWinSixtyThreePooledHi}{7.23}
\newcommand{\PoolOursWinSixtyThreePooledLo}{2.53}

\newcommand{\PoolOursWinThreeImage}{0.37}
\newcommand{\PoolOursWinThreePooled}{6.80}
\newcommand{\PoolOursWinThreePooledHi}{9.82}
\newcommand{\PoolOursWinThreePooledLo}{4.35}

\newcommand{\PoolPctlMaskedAllBayesPooled}{26.03}

\newcommand{\PoolPctlMaskedSurfaceBayesPooled}{3.05}

\newcommand{\PoolPctlMaskedThreeBayesPooled}{27.93}

\newcommand{\PoolPctlSurfaceBayesPooled}{3.00}

\newcommand{\PoolPctlThreeBayesPooled}{26.04}

\newcommand{\PoolSurfaceImages}{148}
\newcommand{\PrintedNumbers}{490}
\newcommand{\RunBuildMinutes}{16.3}
\newcommand{\RunCompareMinutes}{8.3}
\newcommand{\RunCpu}{Intel Core i3-9100T}
\newcommand{\RunIndexMinutes}{30.6}
\newcommand{\RunRamGib}{7.7}
\newcommand{\RunSpecMinutes}{8.0}
\newcommand{\RunSpecTests}{4,425,413}
\newcommand{\RunThreads}{4}
\newcommand{\RunVerifyMinutes}{19.9}

\newcommand{\SampleDrawn}{486}
\newcommand{\SampleShared}{5}

\newcommand{\SatCountOutsideDark}{114}
\newcommand{\SatExample}{EN1013580038M}
\newcommand{\SatExampleAbove}{6}
\newcommand{\SatExampleDark}{6}
\newcommand{\SatFlagByStrip}{46}
\newcommand{\SatFlagLowCount}{46}
\newcommand{\SatFlagLowProducts}{46}
\newcommand{\SatFlagOutsideAgree}{647}
\newcommand{\SatFlagOutsideTested}{685}
\newcommand{\SatFlagRows}{7,284}
\newcommand{\SatFlagRowsMercury}{6,539}

\newcommand{\SatFlagTested}{692}
\newcommand{\SatFlagWhole}{692}
\newcommand{\SatNoFlagHighCount}{0}
\newcommand{\SatProducts}{693}
\newcommand{\SatWithAbove}{117}

\newcommand{\SpecAngleRangesHolds}{1,003}
\newcommand{\SpecAngleRangesTested}{1,117}

\newcommand{\SpecFailAmbiguitySentences}{1}

\newcommand{\SpecFailConventionSentences}{2}
\newcommand{\SpecFailViolationFindings}{9}
\newcommand{\SpecFailViolationSentences}{11}
\newcommand{\SpecFamilies}{8}
\newcommand{\SpecHold}{47}
\newcommand{\SpecIfFromRaCorrectedHolds}{112}
\newcommand{\SpecIfFromRaCorrectedTested}{232}
\newcommand{\SpecIfFromRaHolds}{302}
\newcommand{\SpecIfFromRaTested}{422}
\newcommand{\SpecIfIuDirectionHolds}{61}

\newcommand{\SpecIfIuTested}{181}
\newcommand{\SpecInternalInconsistent}{8}
\newcommand{\SpecInternalPairs}{11}

\newcommand{\SpecNaByCameraHolds}{1,054}
\newcommand{\SpecNaByCameraTested}{1,860}
\newcommand{\SpecNaFlybyTwoHolds}{1,660}
\newcommand{\SpecNaFlybyTwoTested}{1,860}
\newcommand{\SpecNaUploadHolds}{1,860}
\newcommand{\SpecNaUploadTested}{1,860}

\newcommand{\SpecPredicates}{61}

\newcommand{\SpecSaturationCountHolds}{639}
\newcommand{\SpecSaturationCountTested}{693}
\newcommand{\SpecSentences}{83}
\newcommand{\SpecSentencesNotRule}{2}
\newcommand{\SpecSentencesNotRun}{1}
\newcommand{\SpecSentencesNotTestable}{7}
\newcommand{\SpecSentencesTested}{62}
\newcommand{\SpecStatsExposedHolds}{534}
\newcommand{\SpecStatsExposedTested}{693}
\newcommand{\SpecSubframeNullHolds}{0}
\newcommand{\SpecSubframeNullTested}{40}
\newcommand{\SpecSubframeZeroHolds}{30}
\newcommand{\SpecSubframeZeroTested}{30}
\newcommand{\SpecViolated}{14}

\newcommand{\SpiceFinalSfiveCdrNacOrbitRefpix}{0.1}

\newcommand{\SubFillExact}{20}
\newcommand{\SubFillPctMax}{84.8}
\newcommand{\SubFillPctMin}{74.6}
\newcommand{\SubImages}{20}
\newcommand{\SubMinmaxAllPctMax}{25.0}
\newcommand{\SubMinmaxAllPctMin}{14.8}
\newcommand{\SubMinmaxIsRest}{20}
\newcommand{\SubMinmaxOneLevel}{20}
\newcommand{\SubOursMaskedIsSpecial}{20}
\newcommand{\SubOursMaskedPctMax}{0.4}
\newcommand{\SubPlanetPxMax}{778}
\newcommand{\SubPlanetPxMin}{36}
\newcommand{\SubValidChanged}{0}
\newcommand{\Subphases}{5}
\newcommand{\VerifyChecks}{2,563}
\newcommand{\VerifyDiffs}{0}
\newcommand{\VerifyPrintedChecked}{490}

\usepackage{pdfpages}
\begin{document}

\begin{frontmatter}

\title{Specification Conformance and Context Dependence of Pixel Values in the MESSENGER MDIS Image Archive}
\nonumnote{Abbreviations: CDR, calibrated data record; CK, FK, IK, PCK, SCLK and SPK, SPICE kernels of
  attitude, frames, instrument, planetary constants, spacecraft clock and position; EDR, experiment data record;
  IF, IU, RA, calibrated I/F with and without the empirical correction, and radiance; LT+S, light time and stellar
  aberration; NAC, WAC, narrow- and wide-angle camera; PDS, Planetary Data System; SIS, software interface
  specification.}

\author[neu]{Christian Sanchez-Leon\,\orcidlink{0009-0005-0994-9946}}
\makeatletter\ifdefined\@eadauthor\global\@eadauthor={Christian Sanchez-Leon}\fi\makeatother
\ead{christian.sanchez.research@tutamail.com}
\author[neu]{Dongming Chen\corref{cor1}}
\ead{chendm@mail.neu.edu.cn}
\cortext[cor1]{Corresponding author.}
\affiliation[neu]{organization={Northeastern University},
  addressline={No. 195 Chuangxin Road, Hunnan District},
  city={Shenyang},
  postcode={110819},
  country={China}}

\begin{abstract}
Planetary mission archives hold image values whose meaning depends on context kept elsewhere: product labels,
index tables and interface specifications written in prose. We audit the MESSENGER Mercury Dual Imaging System
(MDIS) image archive as input to machine learning. We register the \SpecSentences{} sentences of its two interface specifications that could state a rule, run the
testable ones as predicates on index rows, labels and products, and measure, as a Bayes error per image and pooled
across images, how much of a pixel's state only its context carries. Of \SpecPredicates{} predicates run,
\SpecHold{} hold for every item. Of the \SpecViolated{} that fail, \SpecFailViolationSentences{} are violations of a
rule with one reading (\SpecFailViolationFindings{} findings), \SpecFailAmbiguitySentences{} is an ambiguity of the
text and \SpecFailConventionSentences{} are conventions of the labels. Calibrated products
store the fill outside downlinked subframes as valid radiance or radiance factor (I/F), and validation generated with Great
Expectations from the archive's declared constraints passes them. On the \PoolSurfaceImages{} images left after common
filters, the Bayes error of the 8-bit value under a masked min--max stretch is \PoolOursSurfaceBayesImage\,\% per image
and \PoolOursSurfaceBayesPooled\,\% pooled; on the whole sample it rises from
\PoolOursThreeBayesImage{} to \PoolOursThreeBayesPooled\,\%. A lookup table and gradient-boosted trees trained on
the value alone reach, on held-out images, the pooled bound of their pixels (\LearnOursTable{} and
\LearnOursValue\,\% against \LearnBoundOurs\,\%). We release a sample rebuilt with masks and a per-pixel context
layer, and list what studies of the archive should report.
\end{abstract}

\begin{keyword}
\interlinepenalty=10000
data quality \sep data validation \sep specification conformance \sep machine learning \sep Planetary Data System
  \sep MESSENGER \sep Mercury
\end{keyword}

\end{frontmatter}
\suppressfloats[t]

\section{Introduction}
\label{sec:intro}
A machine learning pipeline reads a data set as values. In a planetary mission archive, much of what a value means
is recorded elsewhere: in the label of its product, in index tables, in interface specifications written in prose
and in auxiliary files, such as SPICE kernels, that are versioned on their own. The Planetary Data System checks the
archives it receives with a tool that tests each label against its schema and the content of tables and arrays
against the types, ranges and statistics that the label declares~\cite{pds_validate}, and general validation tools
check the batches of a training pipeline in the same way~\cite{breck2019validation,schelter2018deequ}. Data sets
prepared for machine learning from planetary and astronomical archives record their own choices for gaps, units and
normalisation~\cite{patil2026sombench,prasad2026moonstone,mmu2024}. None of these tells a user of a mission archive
which of the rules written in its specifications the products follow, nor how much of the meaning of a value a
pipeline loses when it reads the value alone.

We audit one such archive as input to machine learning: the images of the Mercury Dual Imaging System (MDIS) of
the MESSENGER mission, which orbited Mercury from 18 March 2011 to 30 April 2015~\cite{denevi2018mdis}. The
cumulative index of the raw archive lists \EdrOrbitImages{} images taken in the orbital phases. The archive is already used for
machine learning: Bickel et al.\ ran a deep detector of hollows on more than one hundred thousand of its
images~\cite[Sections~2.1 and 2.3]{bickel2025hollows}, and the same group mapped slope
lineae~\cite{bickel2026lineae}. Each study prepares the data on its own. A calibrated pixel may hold surface
radiance, dark space beside the planet, a masked detector column or a special value; a missing value in the index
is written as a constant chosen per column; and a coordinate in a label depends on the kernels available on the
day the label was made. The hollow catalogue converted the 32-bit calibrated products to 8 bits and placed its
detections with the image corners in the labels, and removing the duplicates that those corners could not resolve
took about 50 person-hours~\cite[Sections~2.1 and 2.3]{bickel2025hollows}.

The audit asks three questions. Which rules of its specification does the archive follow, and which of them could
a general validation tool have checked? How much of the state of a pixel is carried only by its context, for one
image and for a training set that pools many images, and how do common 8-bit encodings change it? And what must a
study report so that its input can be rebuilt? The contributions are:
\begin{itemize}
\item A register of the two interface specifications of the archive: the \SpecSentences{} sentences that could state a rule are listed
  with a status, and the testable ones are run as predicates on index rows, labels and products
  (Sections~\ref{sec:predicates} and~\ref{sec:res-archive}).
\item A comparison of coverage between these predicates and validation built automatically from the constraints
  that the archive declares in machine-readable form, run with Great Expectations~\cite{gx_core}, which shows the
  failing sentences that such validation cannot reach (Sections~\ref{sec:baseline} and~\ref{sec:res-gx}).
\item A measure of how much the context adds to a pixel value, as a Bayes error and a conditional entropy per
  image and pooled across images, under six encodings of the same values, and a test of the measure with models
  trained on held-out images (Sections~\ref{sec:model}, \ref{sec:learnmethod}, \ref{sec:res-pool} and~\ref{sec:res-learn}).
\item A sample of the archive rebuilt with the masks and the per-pixel context that the audit calls for,
  M\_lite~\cite{sanchezleon2026mlite}, and a list of what a study based on the archive should report
  (Sections~\ref{sec:product}, \ref{sec:res-product} and~\ref{sec:declare}).
\end{itemize}
A second implementation recomputes the numbers that the text prints (Section~\ref{sec:tool}). The test of the
label geometry against the navigation kernels, which supports three items of the list (the source of the
geometry, its conventions and the EDR labels), is in the supplementary material.

Section~\ref{sec:related} reviews related work, Section~\ref{sec:data} describes the archive and the design of
the audit, Section~\ref{sec:results} gives the results, Section~\ref{sec:declare} the reporting list,
Section~\ref{sec:discussion} the limits and what carries over to other archives, and Section~\ref{sec:conclusion}
concludes.

\section{Related work}
\label{sec:related}

\paragraph{Archive and data validation} The Planetary Data System checks the PDS4 archives it
receives with a tool that tests each label against its schema and Schematron rules, file references and checksums,
and the content of tables and arrays against the types, ranges and statistics that the label
declares~\cite{pds_validate}. Outside archives, Wang and Strong define data quality as fitness for the use that a
consumer makes of the data, with context as one of its dimensions~\cite{wang1996beyond}, and Gebru et al.\ propose
datasheets that document how a data set was made~\cite{gebru2021datasheets}. Breck et al.\ validate every batch of
input to a production machine learning system against a schema~\cite{breck2019validation}, and Schelter et al.\ let
engineers declare such checks as unit tests for data, with constraints that can also be suggested from the
data~\cite{schelter2018deequ}. Recent work turns rules written in natural language into executable checks.
Abughazala et al.\ convert data quality requirements into Great Expectations rules with a fine-tuned language
model~\cite{abughazala2025quality}; Akella et al.\ let language models draft quality rules and generate the code
that checks them~\cite{akella2025quality}; Chen et al.\ learn semantic-domain constraints from table corpora and
detect errors without rules written per table~\cite{chen2025autotest}; and Afonja et al.\ (EVS) extract candidate
constraints from column metadata with a language model, verify them against the training data and keep a subset
that preserves the utility of synthetic tables~\cite{afonja2026evs}. All of these check rules that are written in a
machine-readable form, derived from short requirements or metadata, or found in the data. In a mission archive the rules are also written in prose, in the interface specifications, and part of the
meaning of a value is not a property of the value at all: it depends on where the ray of the pixel meets the
planet, or on the kernels used to compute a coordinate. Our predicates start from the prose of an interface
specification. The translation of each sentence is done by hand, and these methods could automate part of it; what
the audit adds is the register: the sentences that could state a rule are listed with their status (run, not run, not testable,
not a rule), so the coverage of the check relative to this register is known, and pairs of statements are compared with each other.

\paragraph{Data quality and model performance} Mohammed et al.\ measured how six dimensions of data quality affect
classification, regression and clustering on ten tabular data sets, by polluting the data on purpose; completeness,
feature accuracy and target accuracy had the largest effect~\cite{mohammed2025dqml}. Hagn et al.\ classify the
research on machine learning with data quality defects by defect, stage of the pipeline and way of handling the
defect~\cite{hagn2025taxonomy}. Nevin et al.\ fitted over 6,000 regression models and found that cleaning the
training and the test data in different ways can change the test performance and which model is
chosen~\cite{nevin2025mismatched}; two studies that convert the same archive products to 8 bits with different
rules are in the same position (Section~\ref{sec:res-encode}). In these works the defects are injected into
records or known in advance, and their effect is read from the models. Ours are not injected: they are properties
of the archive as it is, and the loss they cause is measured before any model is trained, then checked with models
(Section~\ref{sec:res-learn}).

\paragraph{Limits on what a model can learn} The lowest error that any classifier can reach on a distribution is the
Bayes error, and Hellman and Raviv bound it by the conditional entropy of the label given the
input~\cite{hellman1970error,cover2006elements}. Ishida et al.\ estimate it directly, without a model, from labels that carry the uncertainty of
the class~\cite{ishida2023bayes}. Ethayarajh et al.\ define the difficulty of a data set for a family of models as
the lack of information that the family can use, and transform the input to see which attributes make the data set
easy or hard~\cite{ethayarajh2022vinfo}. We use the same quantities for a different question. The state of a pixel
is not annotated but computed from the geometry, so the counts are exact and the Bayes error and the entropy follow
from them without a model. We compute them per image and for a training set pooled across images, and we treat each
input encoding as a transformation of the value, so that the loss can be split into what the data imply and what
the encoding adds.

\paragraph{Data prepared for machine learning in Earth, planetary and astronomical science} Roscher et al.\ argue that for Earth
observation the quality and curation of the training data matter as much as the model, and review automated ways
to curate geospatial data~\cite{roscher2024better}. Checklists and frameworks of AI-readiness ask, item by item,
whether an Earth or environmental data set documents its quality, its processing, its access and its
preparation~\cite{esip2023checklist,weigel2026aiready}; the latest, by T.~Weigel et al., sets 25 criteria and does
not claim that they carry over to other fields~\cite{weigel2026aiready}. Planetary data nodes now produce
analysis-ready data~\cite{palmer2025ard,fergason2021ard}. Reviews of planetary data note that archives are made
first for human analysis and that preparing the data is a large part of any machine learning
work~\cite{azari2020ml,pdeirb2021}. These works say what a data set should record or build better products; they do
not test, for one archive, which documented rules its products follow or how much of the meaning of a value is held
only by its context. In astronomy, Mart\'{\i}nez S\'{a}nchez tested the common assumption that the residuals of
the SDSS/BOSS spectroscopic pipeline behave as independent noise, and found correlations that persist across
spectra~\cite{martinezsanchez2026residuals}. Like ours, that study checks an assumption that users of a pipeline
product make, but it tests the statistics of the residuals, not the rules of a written specification.

Data sets prepared for machine learning from these archives decide, product by product, what happens to gaps and
special values. SomBench imports and calibrates LROC images with ISIS, map-projects them with the Ames Stereo Pipeline, keeps gaps as NaN, records the null
fraction of each layer in its catalogue and asks users to handle gaps explicitly~\cite[Sections~2.3, 2.4
and~5]{patil2026sombench}. Moonstone sets missing data to zero after normalisation and weights its training loss by
the share of valid pixels in each patch~\cite[Sections~3.2 and~4.1]{prasad2026moonstone}, which is the kind of choice
that Table~\ref{tab:declare} asks a study to state. The Multimodal Universe fixes a small set of image fields, among
them the inverse variance of the noise, and leaves the cuts applied to each survey to the script that builds
it~\cite[Sections~3.1 and~3.2]{mmu2024}. The standard 8-bit export of ISIS, the USGS processing system for planetary images, sets
special pixels to black or white and by default stretches the band linearly between the 0.5 and 99.5 percentiles of
its histogram~\cite{isis2std}; we include this rule among the encodings we compare (Section~\ref{sec:encodings}). These data sets and tools fix how they treat the
special values of their sources; they do not test the source archive against its specification or measure what a
value loses without its context. Table~\ref{tab:related} sets out what each line of work covers.

\begin{table}[!htbp]
\centering
\caption{What the closest lines of work cover, against the two measurements of the audit. \checkmark: yes;
(\checkmark): partly, in general or for another kind of data, not for the values of one archive; --: no.}
\label{tab:related}
\small
\begin{tabular}{@{}>{\raggedright\arraybackslash}p{0.56\linewidth}cc@{}}
\toprule
 & Specification run & Context of \\
 & on the products, & a value \\
Line of work & with its coverage & measured \\
\midrule
Data quality and datasheets~\cite{wang1996beyond,gebru2021datasheets} & -- & -- \\
Data validation~\cite{breck2019validation,schelter2018deequ}
  & (\checkmark)\rlap{$^{a}$} & -- \\
Rules from natural-language requirements~\cite{abughazala2025quality,akella2025quality}, metadata~\cite{afonja2026evs}
  and learned constraints~\cite{chen2025autotest} & (\checkmark)\rlap{$^{b}$} & -- \\
Archive validation in the PDS~\cite{pds_validate} & (\checkmark)\rlap{$^{c}$} & -- \\
Data quality and model performance~\cite{mohammed2025dqml,hagn2025taxonomy,nevin2025mismatched} & -- & -- \\
Bayes error and usable information~\cite{hellman1970error,ishida2023bayes,ethayarajh2022vinfo} & -- &
  (\checkmark)\rlap{$^{d}$} \\
Data-centric Earth observation and AI-readiness~\cite{roscher2024better,esip2023checklist,weigel2026aiready} & -- & -- \\
Planetary analysis-ready data~\cite{palmer2025ard,fergason2021ard} & -- & -- \\
Residual diagnostics of an astronomical pipeline~\cite{martinezsanchez2026residuals} & -- & -- \\
Planetary and astronomical data sets for machine learning~\cite{patil2026sombench,prasad2026moonstone,mmu2024} & -- &
  -- \\
8-bit export of special pixels in ISIS~\cite{isis2std} & -- & -- \\
\midrule
This work & \checkmark & \checkmark \\
\bottomrule
\end{tabular}
\par\smallskip
\parbox{\linewidth}{\footnotesize $^{a}$Declared or discovered constraints, not the prose of a specification;
compared with our predicates in Section~\ref{sec:res-gx}. $^{b}$Executable rules from short requirements, column
metadata or table corpora, with no record of which sentences of a specification were tested. $^{c}$Constraints in
the label and schema (Validate tool, PDS4), not the prose of the specification. $^{d}$What an input allows a model
to learn, not the context of a value.}
\end{table}

\section{The archive and the design of the audit}
\label{sec:data}

\subsection{The archive as a data system}
\label{sec:archive}
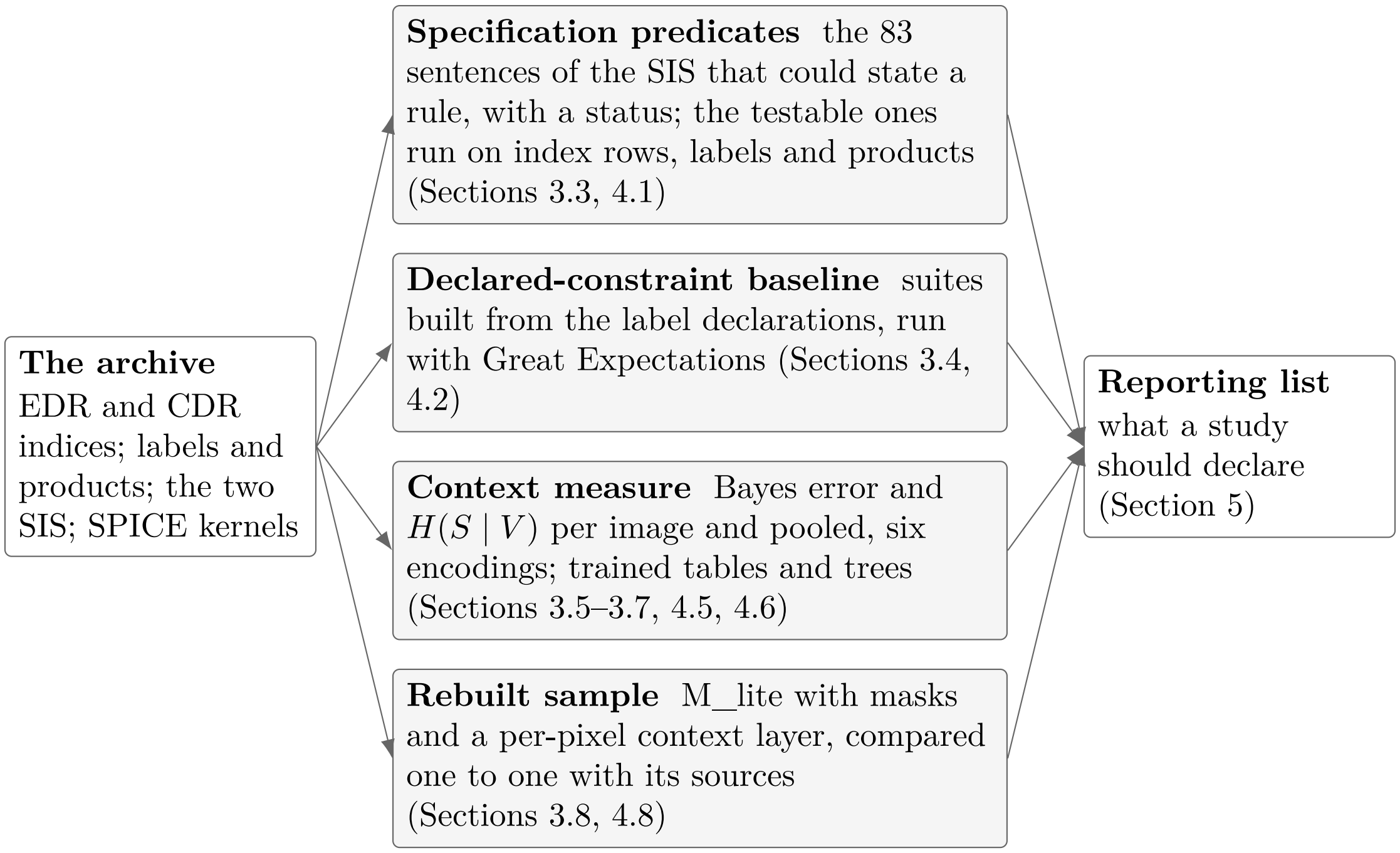
\begin{figure}[!htbp]
\centering
\begin{tikzpicture}[font=\footnotesize, node distance=3mm,
  box/.style={draw=black!60, rounded corners=2pt, align=flush left, inner sep=4pt, text width=#1},
  part/.style={box=6.2cm, fill=black!4}, arr/.style={-{Latex[length=2mm]}, black!60}]
\node[part] (a) {\textbf{Specification predicates} \ the \SpecSentences{} sentences of the SIS that could state a rule, with a status; the
  testable ones run on index rows, labels and products (Sections~\ref{sec:predicates}, \ref{sec:res-archive})};
\node[part, below=of a] (b) {\textbf{Declared-constraint baseline} \ suites built from the label declarations, run
  with Great Expectations (Sections~\ref{sec:baseline}, \ref{sec:res-gx})};
\node[part, below=of b] (c) {\textbf{Context measure} \ Bayes error and $H(S \mid V)$ per image and pooled, six
  encodings; trained tables and trees (Sections~\ref{sec:model}--\ref{sec:learnmethod}, \ref{sec:res-pool},
  \ref{sec:res-learn})};
\node[part, below=of c] (d) {\textbf{Rebuilt sample} \ M\_lite with masks and a per-pixel context layer, compared
  one to one with its sources (Sections~\ref{sec:product}, \ref{sec:res-product})};
\node[box=3.0cm, left=8mm of $(b.west)!0.5!(c.west)$] (arch) {\textbf{The archive}\\[1pt] EDR and CDR indices;
  labels and products; the two SIS; SPICE kernels};
\node[box=3.0cm, right=8mm of $(b.east)!0.5!(c.east)$] (out) {\textbf{Reporting list}\\[1pt] what a study should
  declare (Section~\ref{sec:declare})};
\foreach \n in {a,b,c,d} {\draw[arr] (arch.east) -- (\n.west); \draw[arr] (\n.east) -- (out.west);}
\end{tikzpicture}
\caption{The parts of the audit, what each takes from the archive, and where each is defined and reported.}
\label{fig:method}
\end{figure}

Seen as a data system, a planetary image archive is a set of files and tables with a written specification.
Each image is stored as products at several processing levels; a product is a binary array of
values and a label of keyword--value pairs that describes it: the instrument and its settings, the time, the viewing
geometry and the special values that stand for missing or saturated pixels. Cumulative index tables give one row per
product, with a subset of the label keywords. The names, formats, keywords and processing of the products are
defined in prose by two software interface specifications (SIS)~\cite{mdis_edr_sis,mdis_cdr_sis}. The geometry of a
label is not measured with the image: it is computed from SPICE kernels, versioned files of position, attitude,
clock and constants~\cite{acton1996}, which the mission team kept improving after many products had been made. The
meaning of a value therefore depends on its level, its label, the specification and the kernels used.
Fig.~\ref{fig:method} shows the parts of the audit and what each takes from the archive.

\begin{figure*}[!htbp]
\centering
\includegraphics[width=\linewidth]{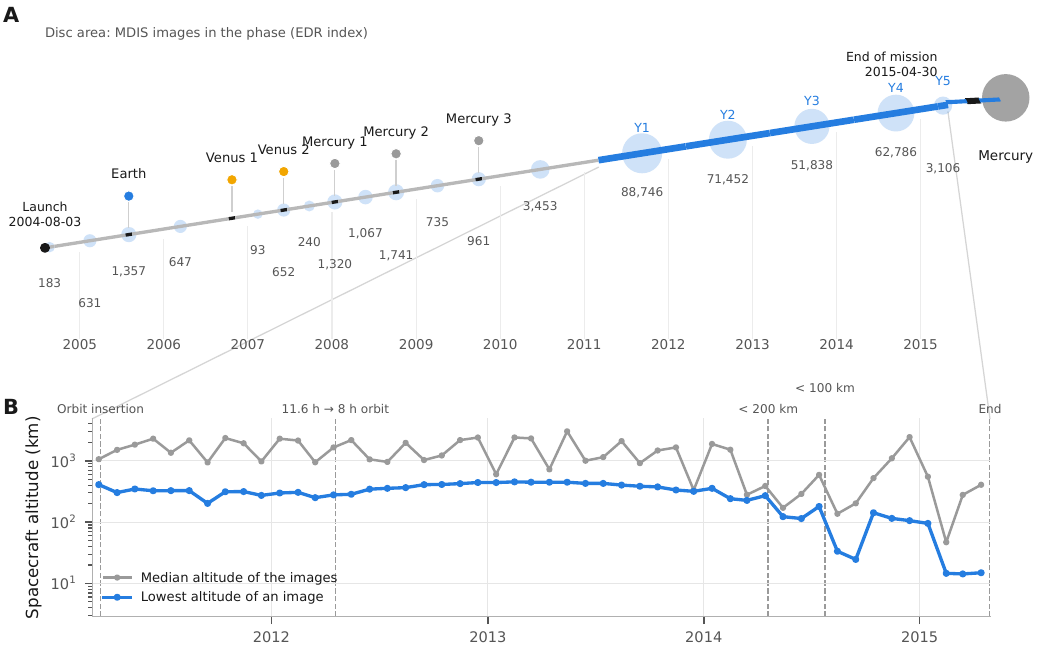}
\caption{(A) MESSENGER's journey as the PDS mission catalogue divides it~\cite{messenger_mission_cat}: the track is grey in the cruise phases, black in the flybys of Earth, Venus and Mercury (each marked above the track in the colour of the planet) and blue in the five years in orbit (Y1--Y5). The area of each disc and the number under it give the MDIS images of that phase in the EDR index. (B) The orbit years: lowest and median spacecraft altitude of the MDIS images of each month (EDR index). Dashed: orbit insertion (18 March 2011)~\cite{denevi2018mdis}, the two manoeuvres of mid-April 2012 that cut the period from 11.6 to 8.0 hours~\cite{mcadams2012iac}, the first periapsis below 200 km (20 April 2014) and below 100 km (25 July 2014)~\cite{solomon2014agu}, and the end of the mission (30 April 2015)~\cite{denevi2018mdis}.}
\label{fig:timeline}
\end{figure*}

\paragraph{The cameras and the levels} The Mercury Dual Imaging System (MDIS) has two cameras, a narrow-angle camera (NAC) with a field of view of
$1.5^\circ$ and a wide-angle camera (WAC) with $10.5^\circ$~\cite{hawkins2007mdis}. Both are mounted on a pivot
platform, so the pointing of an image depends on the spacecraft attitude and on the platform angle. MESSENGER
was in orbit around Mercury from 18 March 2011 to 30 April 2015~\cite{denevi2018mdis}; before that, MDIS also
imaged Mercury during three flybys. Fig.~\ref{fig:timeline} shows the phases of the mission, the number of images
taken in each and, in orbit, the altitude of the images, which sets their pixel scale.

We audit two levels of the archive held by the PDS Imaging Node (Table~\ref{tab:levels}). The experiment data
records (EDR, data set \path{MESS-E/V/H-MDIS-2-EDR-RAWDATA-V1.0}~\cite{mdis_edr_ds}) hold the raw images, one product per image.
The calibrated data records (CDR, \path{MESS-E/V/H-MDIS-4-CDR-CALDATA-V1.0}~\cite{mdis_cdr_ds}) hold up to three products per
image: radiance (RA) and I/F (IF) and, for the WAC only, a second I/F without the empirical correction for
time-varying responsivity (IU); for the NAC that correction is unity and only IF exists~\cite{mdis_cdr_sis,denevi2016lpsc}.
A third level, the derived data records (DDR, \path{MESS-E/V/H-MDIS-6-DDR-GEOMDATA-V1.0}), gives for each image
five backplanes of the same size as the calibrated image: latitude, longitude, and the incidence, emission and
phase angles~\cite{mdis_ddr_ds,mdis_cdr_sis}. In version~1 the latitude and longitude are the intercept with a
global digital elevation model, and the pointing of the images used to build that model is the one adjusted by its
bundle adjustment~\cite{becker2016dem}; version~2 repeats this, with a later adjustment, for the WAC images of the
750-nm filter used in the colour maps~\cite{mdis_ddr_ds}. The DDR index has \DdrIndexRows{} rows for
\DdrImages{} images, \DdrImagesVtwo{} of them in both versions. We do not audit the DDR pixel by pixel; the comparison of our
geometry with it is in the supplementary material.
Some recent machine learning studies start from the CDR; for example, the hollow catalogue of Bickel et al.\
was built from NAC radiance products~\cite[Section~2.1]{bickel2025hollows}.
\begin{table}[!htbp]
\centering
\small
\caption{The two archive levels audited (cumulative indices). NAC/WAC: rows per camera (images in the EDR,
products in the CDR).
RA: radiance; IF: I/F; IU: I/F without the empirical WAC correction.}
\label{tab:levels}
\begin{tabular}{@{}lrrr@{}}
\toprule
 & Rows & NAC & WAC \\
\midrule
EDR, \texttt{MSGRMDS\_1001} & \EdrIndexRows & \EdrNac & \EdrWac \\
CDR, \texttt{MSGRMDS\_2001} & \CdrIndexRows & \CdrNac & \CdrWac \\
\quad RA / IF / IU & \multicolumn{3}{r}{\CdrRa{} / \CdrIf{} / \CdrIu} \\
\bottomrule
\end{tabular}
\end{table}

The EDR cumulative index has \EdrIndexRows{} rows (\EdrNac{} NAC and \EdrWac{} WAC images), of which
\EdrMercury{} have Mercury as target. The CDR index has \CdrIndexRows{} rows. Matching the two indices by
image, \EdrWithCdr{} EDR images have at least one CDR product and \EdrWithoutCdr{} have none
(\MercuryWithoutCdr{} of them Mercury images); the number of CDR products without an EDR is \CdrWithoutEdr. Both indices
and all products were read from the JPL mirror of the Imaging Node in November 2026, and the SHA-256 of every file
was kept (EDR index \texttt{\EdrIndexSha\ldots}, CDR index \texttt{\CdrIndexSha\ldots}). The product
types do not always come together: \CdrImagesNoRa{} image with a CDR has no radiance product, and
\CdrImagesRaOnly{} have radiance but no I/F, which is why the counts of RA and IF in Table~\ref{tab:levels} differ.

Image labels carry the viewing geometry. The EDR documentation states that this geometry is computed at the
middle of the exposure, that it is observed rather than true geometry, with light-time and stellar aberration
corrections used as appropriate, and that the geometry in EDR labels should not be used for precision science
data analyses; for the final geometry it refers users to the CDR and higher-level products~\cite{mdis_edr_sis}. We
read the labels as a user would and test them against SPICE in the supplementary material
(Section~\supref{sec:supp-geometry}{S2}).

\subsection{Samples}
\label{sec:samples}
Pixel-level checks need the products themselves, so products are downloaded for stratified samples
(Table~\ref{tab:samples}); counts from them are reported as counts, not as rates of the archive. Each sample has its
own seed, a fixed integer (\ref{app:fixed}). The strata use the mission phases of the PDS mission catalogue, which
defines \OfficialPhases{} phases~\cite{messenger_mission_cat}, with \Subphases{} sub-phases in their place where the data
change considerably from month to month (bounded by calendar months, chosen from the monthly statistics of the index
before any result was computed on them; all but S2 cross the boundaries of the official phases; Table~\supref{tab:subphases}{S7}
of the supplementary material), and a scene class per image.
The same pixel value means different things in different scenes: a dark pixel can be a shadow on the surface,
empty space beside the planet, or a fill value outside the read-out area. We therefore give every image a scene
class: subframe, other target, whole disk in the frame, limb, surface with grazing light, lit surface, or no
planet in the frame. Classes come from the label (the image corners on the surface tell a limb image from a
surface image). For the whole archive an index-only version of the same rules is used; the index does not carry
the corner coordinates, so it has no limb class, and an image whose centre misses the planet is called ``no
centre geometry''. The grazing-light cut is an incidence angle of $75^\circ$; the counts for other cuts are in
Table~\supref{tab:grazing}{S8} of the supplementary material.

In M1, \MOneWithCdr{} of the images have a CDR, which gives \MOneCdrProducts{} CDR products; in M2, \MTwoWithCdr{}
have a CDR (\MTwoCdrProducts{} products); in M3, \MliteMThreeOk{} have a CDR I/F product (\MThreeCdrProducts{} CDR products). M3 is the main input of the
rebuilt sample M\_lite (Section~\ref{sec:product}). M4 serves the check of subframes and is the second part of
M\_lite; the pixel audit of its products (Section~\ref{sec:res-archive}) reads only the EDR and the CDR radiance, while the predicates that pair a CDR product with its EDR read some or all of its CDR products (Table~\supref{tab:specmatrix}{S1} gives the count for each). The samples were drawn
independently, so \SampleShared{} of the \SampleDrawn{} images of M1 to M3 are in two of them.

\begin{table}[!htbp]
\centering
\caption{The four samples. Pool: the images that the sample is drawn from. Strata: the classes that the pool is
split into, and their number.}
\label{tab:samples}
\small
\setlength{\tabcolsep}{4pt}
\begin{tabular}{@{}l>{\raggedright\arraybackslash}p{0.24\linewidth}>{\raggedright\arraybackslash}p{0.27\linewidth}cccc@{}}
\toprule
 & & & & Per & & \\
Sample & Pool & Strata & Strata & stratum & Images & Seed \\
\midrule
M1 & Mercury EDR images (\MOnePopulation) & camera, 12-to-8-bit compression, wavelet compression, incidence class
  & \MOneStrata & \MOnePerStratum & \MOneProducts & \MOneSeed \\
M2 & Mercury EDR images (\MTwoPopulation) & sub-phase, scene class, camera & \MTwoStrata & \MTwoPerStratum
  & \MTwoProducts & \MTwoSeed \\
M3 & Mercury EDR images of sub-phase S5 (\MThreePopulation) & scene class of the index, camera & \MThreeStrata
  & ${\le}\,$\MThreePerStratum & \MThreeProducts & \MThreeSeed \\
M4 & Mercury images with \texttt{MESS:SUBFRAME}~=~1 (\MFourPopulation) & official phase, camera & \MFourStrata
  & ${\le}\,$\MFourPerStratum & \MFourProducts & \MFourSeed \\
\bottomrule
\end{tabular}
\end{table}

\subsection{The specification as predicates}
\label{sec:predicates}
We read the two software interface
specifications~\cite{mdis_edr_sis,mdis_cdr_sis}, in the copies of the archive volumes, page by page, and listed
the sentences that could state a rule about the products or their labels; a sentence that, read in full, states
none is kept with the status not a rule. The unit of the register is one rule as the specification words it: usually
one sentence, sometimes a sentence that refers to a table (the keyword domains of Tables 3-8 and 3-9 of the CDR SIS
are one entry, tested as one predicate on every keyword) or a short list of specifications (the instrument
description of the EDR SIS); in the family of internal consistency, an entry is a pair of statements compared with
each other. We call each entry a sentence. Each listed sentence carries its document,
section and page, and one status: tested, testable but not run, not testable with the archive, not a rule, or a
comparison between two statements with no data (internal consistency). A tested sentence whose predicate finds no
item to test is reported as such (No item in Table~\ref{tab:specfam}, nothing to test in Table~\supref{tab:specmatrix}{S1}). The sentences are grouped in families of
related rules (names and file structure, conventions and units, keyword domains, quality flags and saturation,
pixel structure and special values, calibration, internal consistency, not testable or not a rule). Each tested sentence is written as a
predicate $P_j(x) \in \{0, 1\}$ on the items
$x$ it is about: a product, a label, a row of an index. For example, ``in the CDR, \texttt{CORE\_NULL} marks the
pixel locations outside the downlinked subframes'' is a predicate on the CDR products of images with subframe
fill, and holds when the fill is special in the CDR. For each predicate we count the items tested and the items for
which it holds,
\begin{equation}
n_j = \lvert T_j \rvert, \qquad h_j = \sum_{x \in T_j} P_j(x),
\label{eq:pred}
\end{equation}
with $T_j$ the items tested; the archive agrees with the sentence on the tested items when $h_j = n_j$, and
the items for which a predicate fails are listed, with the value that was tested, in a CSV file of the
supplementary material (Table\_S1\_failing\_items.csv). The tolerances of the predicates that compare numbers are fixed before
the run (\ref{app:fixed}). Algorithm~\ref{alg:predicates} summarises the procedure.

\begin{algorithm}[!htbp]
\caption{Register of the specification and its predicates.}\label{alg:predicates}
\begin{algorithmic}[1]
\For{each page of the two SIS, in order}
  \For{each sentence that could state a rule about the products or their labels}
    \State record document, section, page, family and one status
  \EndFor
\EndFor
\For{each sentence with status tested}
  \State write the predicate $P_j$ and the set $T_j$ of items it is about (index rows, labels or products)
  \State $n_j \gets |T_j|$; \quad $h_j \gets \sum_{x \in T_j} P_j(x)$; \quad list every $x$ with $P_j(x) = 0$
\EndFor
\For{each pair of sentences that state the same quantity}
  \State compare the two statements (internal consistency, no data)
\EndFor
\end{algorithmic}
\end{algorithm}

\subsection{Validation from declared constraints}
\label{sec:baseline}
To compare the predicates with what a general validation tool can check, we
build its suites automatically from what the archive declares in machine-readable form, with no rule written by
hand, and run them with Great Expectations~\cite{gx_core}. For each column of an index label: the values match the
declared \texttt{FORMAT} or, without one, the \texttt{DATA\_TYPE}; character values are no longer than
\texttt{BYTES}; values lie within \texttt{VALID\_MINIMUM} and \texttt{VALID\_MAXIMUM} (or \texttt{MINIMUM} and
\texttt{MAXIMUM}) where the column declares them; and the table has the declared number of rows. Values equal to
a declared not-applicable or unknown constant are left out. For the image object of every EDR and CDR product of
the samples, and of the EDR products of the rows selected for the saturation check (Section~\ref{sec:res-archive} and
\ref{app:repro}): the minimum, maximum, mean and standard deviation that the label declares, computed over all pixels
with a tolerance of half a unit of the last printed decimal, and the declared valid range and bit mask where
present; pixels equal to a declared special constant are left out. Keywords that a label declares but whose rule is
written only in the specification, such as the saturated pixel count, give no expectation. For each sentence that
fails on at least one item, a violation is \emph{seen} by this baseline when an expectation on one of the keywords of the
sentence fails on the same product; the keywords of each sentence were fixed before the run.

\subsection{How much the context adds to a value}
\label{sec:model}
\begin{figure*}[!htbp]
\centering
\includegraphics[width=\linewidth]{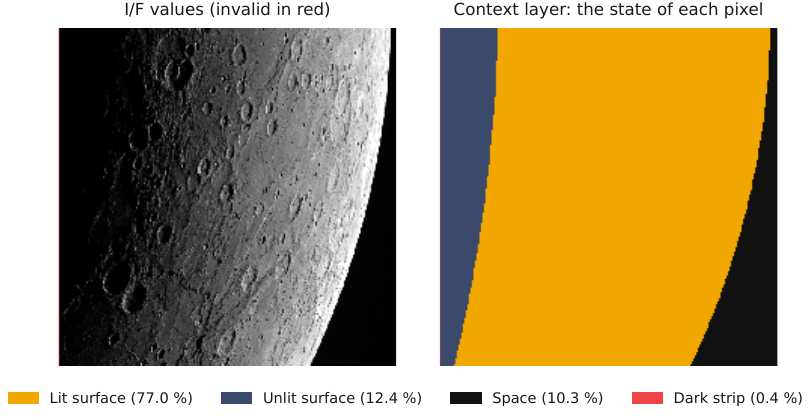}
\caption{One calibrated I/F image of M\_lite (product \texttt{CW1048360724G\_IF\_5}, MDIS-WAC) and its per-pixel context layer. Left: the values, stretched between the 1st and 99th percentiles, with the pixels that do not hold a valid value in red. Right: the state of each pixel, with its share of the image. The state comes from the metadata (labels and geometry), not from the value.}
\label{fig:states}
\end{figure*}

Let $v$ be a pixel value that a study reads from the archive. Its meaning is a state $s$: lit surface, unlit
surface, space, dark strip, saturated, subframe fill or another special value. The state depends on $v$ and on a
context $c$ that the value does not carry: the processing level, the scene, the kernels used to make the label, the
conventions of the producer and the ray of the pixel. We assume that the state is a function of the context,
$s = g(c)$, because it is computed from the metadata (the ray meets the planet or not, the label marks the column or
not). The per-pixel context layer of the rebuilt sample (Section~\ref{sec:product}) is that function, so
$H(S \mid V, C) = 0$ by construction, and every measure below is a measure of what $V$ alone does not give.
Fig.~\ref{fig:states} shows these states in one image of the rebuilt sample.

\paragraph{The value alone} For one image, let $n(s, v)$ be the number of pixels in
state $s$ with 8-bit value $v$, and $N = \sum n$. The lowest error of any rule that sees only the value is the
Bayes error
\begin{equation}
\varepsilon(V) = 1 - \frac{1}{N}\sum_{v=0}^{255} \max_s n(s, v),
\label{eq:bayes}
\end{equation}
to be compared with $1 - \max_s \sum_v n(s, v)/N$, the error of always guessing the most common state. The
information that the context adds to the value is
\begin{equation}
I(S; C \mid V) = H(S \mid V) - H(S \mid V, C) = H(S \mid V)
 = -\sum_{s, v} \frac{n(s, v)}{N} \log_2 \frac{n(s, v)}{\sum_{s'} n(s', v)},
\label{eq:info}
\end{equation}
in bits per pixel: the part of the meaning that a study has to take from the metadata because the values do not
hold it~\cite{cover2006elements}. The two measures vanish together, and the error is bounded by the information,
$\varepsilon(V) \le \tfrac{1}{2} H(S \mid V)$~\cite{hellman1970error}; since the bound holds for any
distribution, it holds for the counts of each image, which gives a check of the two computations. Both are plug-in estimates from the counts of one image. With $N$ pixels and at most $3 \times 256$ cells, the bias
of the entropy is about $(3 \times 256 - 1)/(2N \ln 2)$ bits~\cite{paninski2003estimation}, below 0.01 bit for
$N > 5.6 \times 10^4$; the pixel count of each image is in the log. We use the
states lit, unlit and space, which a model trained on the values has to tell apart.

\paragraph{A window of values} Equation~\eqref{eq:bayes} bounds every rule that sees one pixel. A model that sees
the neighbourhood uses a window $W_w$ of $w \times w$ pixels around the pixel, and since the pixel is part of the window,
\begin{equation}
\varepsilon(W_w) \le \varepsilon(V).
\label{eq:window}
\end{equation} The window has too many possible values to compute $\varepsilon(W_w)$ from counts, so we
measure an error that a window model can reach. Three statistics of the window, the centre value, the mean and
the population standard deviation, are binned into 16, 16 and 9 classes (bins fixed before the run, \ref{app:fixed}); the
most common state of each bin is learned on the 256-pixel tiles of one colour of a checkerboard and scored on
the tiles of the other colour, and the other way round. The held-out error $\hat\varepsilon_w$ of this
decision table is the error of one window classifier, so
\begin{equation}
\mathrm{E}[\hat\varepsilon_w] \ge \varepsilon(W_w).
\label{eq:windowtable}
\end{equation}
Where $\hat\varepsilon_w$ is close to zero, the pixels of the window reveal the state and a model could learn
it; where it stays above zero, these statistics do not reveal it, but a richer model might. The windows thus give
an upper bound only: we have no lower bound on $\varepsilon(W_w)$ other than zero. We use $w$ = 3, 15 and 63. Only pixels whose whole window is
valid are scored.

\paragraph{From one image to a training set} A training set pools the pixels of many images, and a rule that sees
one value then faces the counts summed over the images. With $n_i(s, v)$ the counts of image $i$,
Equations~\eqref{eq:bayes} and~\eqref{eq:info} applied to $\sum_i n_i(s, v)$ give the pooled Bayes error and the
pooled $H(S \mid V)$. The pooled entropy minus the pixel-weighted mean of the per-image entropies,
\begin{equation}
I(S; \mathrm{image} \mid V) = H_{\mathrm{pooled}}(S \mid V) - \sum_i \frac{N_i}{N}\, H_i(S \mid V) \ge 0,
\label{eq:pool}
\end{equation}
with $N_i$ the pixels of image $i$, is what the identity of the image tells about the state once the value is
known, in bits per pixel. Intervals are 95\,\% percentile intervals over images (1,000 resamples with replacement, seed 20261207). The
same pooling is applied to the counts of the window table. Because the samples draw images per stratum, including
images with no planet in the frame, the pool is computed twice: on all the images of the rebuilt sample, and on
those that pass the filters a study is likely to apply (no subframe, surface at the centre of the image, no
saturated pixels; Fig.~\ref{fig:funnel}).

\subsection{Input encodings}
\label{sec:encodings}
An 8-bit rule maps a value $x$ to
\begin{equation}
q(x) = \operatorname{round}\Bigl(255\,\min\bigl(1, \max\bigl(0, (x - x_{\mathrm{lo}})/(x_{\mathrm{hi}} - x_{\mathrm{lo}})\bigr)\bigr)\Bigr).
\label{eq:eightbit}
\end{equation}
We compare six encodings of the same calibrated I/F values, named as follows throughout: \emph{masked min--max},
with $x_{\mathrm{lo}}, x_{\mathrm{hi}}$ the minimum and maximum of the valid pixels (the special values masked first,
as the labels declare them; the encoding of our per-image measures); \emph{unmasked min--max} and \emph{unmasked
1--99}, the minimum and maximum, or the 1st and 99th percentiles, of all the pixels, special values included, as a
reader who ignores the label would compute them; \emph{masked 1--99}, the 1st and 99th percentiles of the valid pixels
only, a control that differs from masked min--max only in the stretch and from unmasked 1--99 only in the mask;
\emph{ISIS default}, our reimplementation of the default 8-bit export of ISIS (\texttt{isis2std}~\cite{isis2std}),
not a run of ISIS itself: the 0.5th and 99.5th percentiles of the pixels that are not special values in the CDR, with the special values set to 0 and high
saturation to 255, so that the dark strip shares level 0 with the darkest data and the subframe fill, which the CDR
does not mark, counts as data; and \emph{physical}, the I/F value itself on the valid pixels, whose scale keeps its meaning across images. In the two
masked encodings every masked pixel is one extra symbol. A pixel ``moves'' between two encodings when
$|q_1 - q_2| > 8$; this count says how different two inputs are, not which one is better.

\subsection{Models trained on held-out images}
\label{sec:learnmethod}
To test whether the bounds predict what learning reaches, light models are trained with whole images held out.
From each image, up to \LearnPixels{} pixels in the states lit, unlit and space are drawn at random; the images are
split into \LearnFolds{} groups by a random permutation, and each model is trained on four groups and scored on the
fifth, so that every image is a test image once per seed. Three models are trained on each of the six encodings
(Table~\ref{tab:models}), with \LearnSeeds{} seeds. The error of a seed is the share of wrong test pixels over all test
images; Table~\ref{tab:learn} gives the mean over seeds, and Table~\supref{tab:learnseeds}{S9} of the supplementary
material the lowest and highest seed. Next to the models, the in-sample pooled Bayes error of the value on the same
pixels is the bound that the table should reach.

\begin{table}[!htbp]
\centering
\caption{The models trained on held-out images and their settings. Trees: gradient-boosted trees, scikit-learn
\texttt{HistGradientBoostingClassifier}.}
\label{tab:models}
\small
\begin{tabular}{@{}l>{\raggedright\arraybackslash}p{0.27\linewidth}>{\raggedright\arraybackslash}p{0.47\linewidth}@{}}
\toprule
Model & Input & Settings \\
\midrule
Table & 8-bit value, or 1,024 bins of equal pixel count of the training I/F & most common state of each value or
  bin \\
\addlinespace
Trees, value & the value & at most 200 iterations, learning rate 0.1, 31 leaves; early stopping on 10\,\% of the
  training pixels after 10 iterations without gain \\
\addlinespace
Trees, windows & the value, and the mean and standard deviation of windows of 3, 15 and 63 pixels & as above \\
\bottomrule
\end{tabular}
\end{table}

\subsection{The rebuilt sample (M\_lite)}
\label{sec:product}
We rebuild the images of samples M3 and M4 from the sources of the archive with the masks and the context that the
audit calls for. The rebuilt sample, M\_lite, takes the calibrated I/F values from the CDR, the subframe fill from
the EDR and the geometry from SPICE, not from the labels, and every tile carries the metadata needed to trace each
value back to its source product, kernel and processing step. It changes only what the audit shows to be a problem
for machine learning: pixels that are not data become a no-data value, and every pixel gets its context. It does not
settle what the archive leaves open, such as which of the WAC I/F products carries the empirical correction
(Section~\ref{sec:res-archive}). The dark-strip columns, the saturated pixels, the fill outside the downlinked
subframes and any other special value are set to $-\infty$; values are kept in 32-bit floating point, and no 8-bit
rule is applied.

For the context, each pixel is traced to the surface. The camera model follows the instrument kernel in the same
way as ISIS: a delivered pixel is mapped to the detector with its binning, to the focal plane, and through the
inverse of the distortion polynomial to a ray in the camera frame, with the focal length corrected for the focal
plane temperature. The ray is rotated with the attitude at mid-exposure, corrected for stellar aberration and
light time, and intersected with one sphere of 2439.4~km used for every image. The light time is computed to
each surface point, as in the current SPICE routines; the CDR labels agree with one light time to the centre of
Mercury (supplementary Section~\supref{sec:res-spice}{S2.2}), so the tile metadata also give every control point and the sub-spacecraft point
in that convention. The same rays on a regular grid
are also passed to SPICE; these points are the ground control points of the product and, at the same time, a
check of the per-pixel computation in every image. The archive already gives a per-pixel geometry in the DDR,
but it is a different model: its latitudes and longitudes lie on the elevation model, and \DdrLabelsPck{} of the
\DdrLabels{} DDR labels fetched for the images of M3 (both versions, and including the six images without an I/F product) list among their sources a planetary constants kernel, \path{pck00010_MSGR_v21}, that
is not in the SPICE archive of the mission, which holds \path{pck00009_msgr_v10} and \path{pck00010_msgr_v23}~\cite{naif_messsp1000}. Our points lie on one
sphere, computed with archived kernels that every tile names. Each pixel then receives one of eight codes: lit surface,
unlit surface, space, dark strip, saturated, subframe fill, other special value, or unknown geometry.

Images are cut into square tiles of 256 pixels without resampling. Each tile is written as a GeoTIFF with the
I/F values, a second GeoTIFF with the context codes, and a JSON file with the identity and versions of the source
products, the acquisition, the geometry with its kernels and checks, the counts per context code, the processing
steps with the finding behind each one, and the full PDS3 labels of the source products. For every control point
the JSON also gives the ground size of a pixel along the samples and along the lines (the distance to the next
pixel on the sphere) and the height of the USGS global elevation model (\path{MSGR_DEM_USG_SC_I_V02}, 665~m
grid~\cite{mdis_dem_ds,becker2016dem}) where the line of sight meets it; these heights belong to the 665~m grid, not to the
pixel, and they do not change the sphere geometry of the product. Each tile also names its DDR products and gives
the velocity of the spacecraft relative to the surface at mid-exposure.

\paragraph{Context layer} Algorithm~\ref{alg:context} gives the context code of every pixel.
\begin{algorithm}[!htbp]
\caption{Context code of every pixel (later steps win).}\label{alg:context}
\begin{algorithmic}[1]
\State code $\gets$ space; where the ray hits the sphere: lit if incidence $< 90^\circ$, else unlit
\State where there is no geometry for the image: geometry unknown (255)
\State where the CDR value is a special value: other special
\State where \texttt{MESS:SUBFRAME} $\neq 0$ and the EDR value is 0: subframe fill
\State where the CDR value is a high saturation special value: saturated
\State in every column whose pixels are all \texttt{CORE\_NULL}: dark strip
\State I/F $\gets -\infty$ wherever the code is dark strip, saturated, subframe fill or other special
\end{algorithmic}
\end{algorithm}

\paragraph{Comparison with the original products} For each image, our I/F and the original CDR I/F are compared
pixel by pixel where ours is finite (the count of different values must be 0). Since M\_lite applies the rules of
this audit, the comparison checks the build; it does not test the findings. For every image, the measures of
Section~\ref{sec:model} are computed on the masked min--max encoding, with the states lit, unlit and space of the
context layer, and Equations~\eqref{eq:bayes} and~\eqref{eq:info} also on the unmasked encodings, with these three
states and with all the states of the layer.

\paragraph{Statistics} Medians are upper medians (the value at position $\lfloor n/2 \rfloor$ of the sorted
values, counted from 0), as in the logs, because several distributions are made of discrete steps. Where a median
summarises images, we give a distribution-free 95\,\% interval from order statistics: $[x_{(l)}, x_{(u)}]$, with
$l$ and $u$ the 2.5 and 97.5 percentiles of a binomial distribution of $n$ trials with probability
$1/2$~\cite{conover1999practical}. The interval needs no resampling and no seed.

\subsection{Software and verification}
\label{sec:tool}
All steps are done by one tool written for this work; its algorithms are given in this section and its fixed
values in~\ref{app:fixed}. Every command writes a log that is never edited, and the numbers of the text are written
from these logs by a script, never by hand. Each run states its expected results before it is run; where a result
was seen before its rule was written, the paper says so.

A second implementation, written by the same authors but sharing no code with the first, recomputes the numbers.
It has its own readers of the PDS3 labels and index tables, its own camera model and its own statistics, and it
works from the raw index tables, the product files, the SPICE kernels and the per-image rows of the logs, not from
their summaries. Its checks fall in five groups: the index counts; the DDR index; the M\_lite tiles against the CDR
products, pixel by pixel; the label geometry of a sample of images, through its own camera model; and the
\PrintedNumbers{} values that the text, the captions and the supplementary material print through named macros,
of which it recomputed \VerifyPrintedChecked{} (\VerifyDiffs{} of its \VerifyChecks{} checks differ). Table cells
are written by the same script from the same logs, but the second implementation does not recompute them. The
check catches errors of computation and of transcription between the logs
and the text. It cannot catch errors that both implementations share: the samples and the files downloaded, the
definitions of the paper (a pixel state, a predicate, a kernel set) and the choice of which run of a step a number
comes from. One error of the last kind occurred during this work: both implementations counted the DDR labels of a
later download, of the subframe images, instead of those of M3, and agreed. It was found by reading the text, not
by the check. Parts of the code of both implementations were written with the help of a generative AI assistant
and reviewed by the authors.

\paragraph{Scale} The whole audit runs on one desktop computer (\RunCpu, \RunThreads{} threads,
\RunRamGib~GiB of memory), in a container. Table~\ref{tab:runs} gives the time of its longest steps.

\begin{table}[!htbp]
\centering
\caption{Time of the longest steps on the computer of the audit.}
\label{tab:runs}
\small
\begin{tabular}{@{}l>{\raggedright\arraybackslash}p{0.48\linewidth}r@{}}
\toprule
Step & Work & Time \\
\midrule
Loading the two indices & \EdrIndexRows{} and \CdrIndexRows{} rows & \RunIndexMinutes~min \\
Predicates & \SpecPredicates{} predicates, \RunSpecTests{} tests on index rows, labels and products
  & \RunSpecMinutes~min \\
Building M\_lite & \MliteImagesOk{} images, \MliteTiles{} tiles & \RunBuildMinutes~min \\
One-to-one comparison & M\_lite against the CDR products & \RunCompareMinutes~min \\
Second implementation & all its checks & \RunVerifyMinutes~min \\
\bottomrule
\end{tabular}
\end{table}

\section{Results}
\label{sec:results}

\subsection{Conformance with the specification}
\label{sec:res-archive}
\paragraph{The archive against its specification} We read the two interface specifications sentence by
sentence and kept the \SpecSentences{} sentences that could state a rule about the products or their labels, in
\SpecFamilies{} families (Table~\ref{tab:specfam}); the matrix of the supplementary material (Table~\supref{tab:specmatrix}{S1}) gives each
sentence with its document, section and page, the items it was tested on and the result. \SpecSentencesTested{}
sentences were written as predicates, and \SpecPredicates{} of them found at least one item on the samples or on
the whole index and were run; the other one found no item to test (column No item of Table~\ref{tab:specfam}).
\SpecSentencesNotRun{} sentence needs a quantity we did not compute (the twist angle, from SPICE) and was not
run, \SpecSentencesNotTestable{} cannot be tested with the archive alone, and \SpecSentencesNotRule{}, read in full,
state no rule. Of the \SpecPredicates{} predicates that were run,
\SpecHold{} hold for every item and \SpecViolated{} fail on at least one. The items differ from one predicate to
the next: a predicate on labels runs on the labels of every sample, one on pixels only on the products read pixel by
pixel, and one on the indices on every row; Table~\supref{tab:specmatrix}{S1} gives, for each predicate, what an item
is and how many come from each sample, so counts of different sentences are not added. We class each failing
sentence (Table~\ref{tab:specfam}). Of these, \SpecFailViolationSentences{} are violations, where the products break a rule
that has one reading; they make \SpecFailViolationFindings{} findings, since the three sentences on the empirical
correction of the WAC fail for one reason (paragraph on IF and IU below). Among them, the fill outside the downlinked subframes is not marked in any of the \SpecSubframeNullTested{} calibrated
products tested, so masking it requires the EDR or a context layer (paragraph on subframes below). The sentence on the count of saturated pixels is an ambiguity: the count equals the number of pixels above the onset
counted over the whole image in \SpecSaturationCountHolds{} of \SpecSaturationCountTested{} products, and the specification
does not say which pixels it covers (paragraph on saturation below). The other \SpecFailConventionSentences{} are
conventions, where the labels follow one rule throughout that is not the one the sentence states: the narrow-angle camera has a filter name
where the specification asks for N/A (\SpecNaByCameraHolds{} of \SpecNaByCameraTested{} labels agree), and the
keywords that one section of the specification declares N/A up to the second Mercury flyby follow instead the
date that its appendix gives, 18 August 2009 (\SpecNaUploadHolds{} of \SpecNaUploadTested{} labels follow that date, \SpecNaFlybyTwoHolds{} of
\SpecNaFlybyTwoTested{} the flyby). The family of internal consistency (F7) compares sentences with each other and
needs no data: of its \SpecInternalPairs{} pairs, \SpecInternalInconsistent{} contradict each other, among them the
bandpass of WAC filter F (433~nm and 18~nm wide in one example of the CDR specification, 419~nm and 44~nm in
another) and the angle of a NAC pixel (25 and 26~$\mu$rad in the EDR specification).
\providecommand{\tabdash}[1]{\addlinespace[5pt]}
\begin{table}[!htbp]
\centering
\small
\setlength{\tabcolsep}{1.5pt}
\caption{The sentences of the two interface specifications that could state a rule about the products or their labels, by family; each sentence is counted in Total and in one of the columns Tested to Consistent. Tested: run as a predicate on the samples or on the whole index, and split into Hold (for every item tested), Violated (the products break a rule with one reading), Ambiguity (the specification does not fix what the rule applies to) and Convention (the labels follow one rule throughout, not the one the sentence states). Not run: testable with our data but not run here. No item: written as a predicate that found no item to test. Not testable: not testable with the archive alone. Not a rule: read in full, the sentence states no rule. In conflict and Consistent: family F7 compares statements of the two specifications with each other and needs no data; each of its sentences is a pair of statements. The sentence-by-sentence matrix, with pages, is in the supplementary material.}
\label{tab:specfam}
\begin{tabular}{@{}llcccccccccccc@{}}
\toprule
 &  &  &  &  & \multicolumn{1}{c}{Vio-} & \multicolumn{1}{c}{Ambi-} & \multicolumn{1}{c}{Con-} & \multicolumn{1}{c}{Not} & \multicolumn{1}{c}{No} & \multicolumn{1}{c}{Not} & \multicolumn{1}{c}{Not a} & \multicolumn{1}{c}{In} & \multicolumn{1}{c@{}}{Con-} \\
\multicolumn{2}{@{}l}{Family} & \multicolumn{1}{c}{Total} & \multicolumn{1}{c}{Tested} & \multicolumn{1}{c}{Hold} & \multicolumn{1}{c}{lated} & \multicolumn{1}{c}{guity} & \multicolumn{1}{c}{vention} & \multicolumn{1}{c}{run} & \multicolumn{1}{c}{item} & \multicolumn{1}{c}{testable} & \multicolumn{1}{c}{rule} & \multicolumn{1}{c}{conflict} & \multicolumn{1}{c@{}}{sistent} \\
\midrule
F1 & Files & 16 & 16 & 15 & 1 & 0 & 0 & 0 & 0 & 0 & 0 & 0 & 0 \\
F2 & Units & 9 & 7 & 6 & 1 & 0 & 0 & 1 & 0 & 1 & 0 & 0 & 0 \\
F3 & Keywords & 10 & 10 & 7 & 1 & 0 & 2 & 0 & 0 & 0 & 0 & 0 & 0 \\
F4 & Quality & 11 & 11 & 8 & 2 & 1 & 0 & 0 & 0 & 0 & 0 & 0 & 0 \\
F5 & Pixels & 14 & 12 & 9 & 3 & 0 & 0 & 0 & 1 & 1 & 0 & 0 & 0 \\
F6 & Calibration & 5 & 5 & 2 & 3 & 0 & 0 & 0 & 0 & 0 & 0 & 0 & 0 \\
F7 & Consistency & 11 & 0 & 0 & 0 & 0 & 0 & 0 & 0 & 0 & 0 & 8 & 3 \\
F8 & Other & 7 & 0 & 0 & 0 & 0 & 0 & 0 & 0 & 5 & 2 & 0 & 0 \\
\midrule
\multicolumn{2}{@{}l}{All} & 83 & 61 & 47 & 11 & 1 & 2 & 1 & 1 & 7 & 2 & 8 & 3 \\
\bottomrule
\end{tabular}
\end{table}

\paragraph{IF, IU and the empirical correction of the WAC} For the WAC the specification gives two
versions of I/F: IF, with an empirical correction $\mathrm{Correct}(f,\mathrm{MET})$ for the time-varying
responsivity, and IU, without it; Eq.~2 of the specification divides the radiance by the correction, and the label keyword
\texttt{MESS:EC\_FACTOR} is defined as that correction~\cite{mdis_cdr_sis}. In all \SpecIfIuTested{} WAC images
with both versions, IF and IU differ by exactly this factor, but IF $=$ IU $\times$ \texttt{EC\_FACTOR}: the
division holds only in the \SpecIfIuDirectionHolds{} images whose factor is 1 within the tolerance. Against the
radiance product of the same image, Eq.~2 with the correction set to one holds for the NAC IF and the WAC IU in
\SpecIfFromRaHolds{} of \SpecIfFromRaTested{} images, and Eq.~2 with the correction holds for the WAC IF in
\SpecIfFromRaCorrectedHolds{} of \SpecIfFromRaCorrectedTested{}. Two readings fit all these
numbers: the radiance product already carries the correction and the keyword holds its inverse, or the radiance
carries none and the correction sits in the IU files rather than the IF files. The archive alone does not say which. Both readings break the specification, and
the three sentences fail for this one reason, so Table~\ref{tab:specfam} counts three violated sentences and the
text one finding.

\paragraph{Saturation flag and saturated-pixel count} Byte~2 of
\texttt{DATA\_QUALITY\_ID} is set when more than five pixels exceed the onset of saturation, about 3400~DN in
the NAC and 3600~DN in the WAC~\cite{mdis_edr_sis}. It is set in \SatFlagRows{} rows of the EDR index
(\SatFlagRowsMercury{} of them of Mercury), and in \SatFlagLowCount{} of these \texttt{SATURATED\_PIXEL\_COUNT}
is five or less; the reverse, a count above five without the flag, occurs in \SatNoFlagHighCount{} rows. We read the pixels of
\SatProducts{} EDR products, those of the samples and those of a deterministic selection of these rows (\ref{app:repro}), with the 8-bit
products mapped back to 12 bits through the inverse tables of the volume. Counted over the whole image, the
flag follows the rule of the specification in \SatFlagWhole{} of \SatFlagTested{} products; without the masked
dark strip, in \SatFlagOutsideAgree{} of \SatFlagOutsideTested{}. The rule says nothing of a product with exactly
five pixels above the onset, so such products are not counted, and leaving the strip out changes which products
have exactly five (of the \SatProducts{} read, \SatFlagTested{} remain in the first count and
\SatFlagOutsideTested{} in the second). The count leaves the strip out: in
\SatCountOutsideDark{} of the \SatWithAbove{} products with pixels above the onset, it equals those outside the
dark strip. In \SatFlagByStrip{} of the \SatFlagLowProducts{} selected rows with the flag set and a count of
five or less, the flag passes five only through pixels of the dark strip; \texttt{\SatExample}, flagged with a
count of zero, has \SatExampleAbove{} pixels above the onset, of which \SatExampleDark{} lie in the strip. The
specification does not say which pixels enter either quantity, so we class the sentence on the count as an
ambiguity and not as a violation (Table~\ref{tab:specfam}). A selection by the flag and one by the count still
keep different images. The predicate for byte~2 (Table~\supref{tab:specmatrix}{S1}) is this
rule on the pixels; a first version tested a proxy on the index (flag set implies a count above zero) and was
replaced after these runs.

\paragraph{Not-applicable constants in the indices} Each column of the two cumulative indices declares its own
``not applicable'' and ``unknown'' constants, and the constants are not the same from one column to the next
(Table~\ref{tab:nulls}). Applied at load, they turn \NullEdrValues{} values of the EDR index (\NullEdrColumns{}
columns) and \NullCdrValues{} values of the CDR index (\NullCdrColumns{} columns) into missing values.  The eight columns of the corner coordinates are ``not
applicable'' in every row of both indices, so the corners are only in the product labels. The same column can
change its constant with the level: \texttt{DARK\_STRIP\_MEAN} uses one constant in the EDR index and another in
the CDR index, so a filter written for one level fails in the other. No value of either index equals a declared
``unknown'' constant.
\providecommand{\tabdash}[1]{\addlinespace[5pt]}
\begin{table}[!htbp]
\centering
\small
\caption{Declared ``not applicable'' constants found in the two cumulative indices: rows set to NULL when the label's constant is applied. \checkmark: used by the columns of the row in both indices; EDR, CDR: in that index only. No value equals a declared ``unknown'' constant.}
\label{tab:nulls}
\begin{tabular}{@{}lcccrrr@{}}
\toprule
 &  & \multicolumn{3}{c}{Constant} & \multicolumn{2}{c@{}}{Rows} \\
\cmidrule(lr){3-5}\cmidrule(l){6-7}
\multicolumn{1}{@{}l}{Columns} & \multicolumn{1}{c}{Cols.} & \multicolumn{1}{c}{$-99.999$} & \multicolumn{1}{c}{$-999.999$} & \multicolumn{1}{c}{Other} & \multicolumn{1}{c}{EDR} & \multicolumn{1}{c@{}}{CDR} \\
\midrule
Image corners & 8 & \checkmark & \checkmark &  & 291,008 & 694,232 \\
Surface geometry & 9 & \checkmark & \checkmark &  & 18,330 & 34,815 \\
Sub-points, altitude & 5 & \checkmark & \checkmark &  & 7,285 & 7,098 \\
Solar distance & 1 & \checkmark &  &  & 6,571 & 7,098 \\
Dark strip mean & 1 & EDR & CDR &  & 27,548 & 80,220 \\
Pivot motor position & 1 &  &  & \textminus{}99999 & 8,650 & 13,604 \\
Filter (NAC) & 2 &  & \checkmark & 99 & 156,234 & 309,657 \\
Optics temp.\ (WAC) & 1 &  & \checkmark &  & 134,774 & 384,575 \\
\bottomrule
\end{tabular}
\par\smallskip\parbox{0.95\linewidth}{\footnotesize Image corners: latitude and longitude of the four corners; Surface geometry: centre, angles, pixel scale, smear, slant distance and solar azimuth; Sub-points, altitude: sub-spacecraft and sub-solar points, spacecraft altitude; Filter (NAC): filter number and temperature, NAC rows only.}
\end{table}

\paragraph{Images without a calibrated product} Of the Mercury images in the EDR index,
\MercuryWithoutCdr{} have no CDR product (Table~\ref{tab:coverage}). All \CovWithoutSaturated{} have saturated
pixels (median \CovWithoutSaturatedMedian{}, up to \CovWithoutSaturatedMax{}), and all \CovWithoutQualityByte{}
have byte~2 of \texttt{DATA\_QUALITY\_ID} set, which the EDR SIS defines as an excessive number of pixels at or
near saturation~\cite{mdis_edr_sis}. Of the \CovWithImages{} images with a CDR, \CovWithSaturated{}
(\CovWithSaturatedPct\,\%) also have saturated pixels, up to \CovWithSaturatedMax{}, and \CovWithQualityByte{}
have the same quality byte set. The rule is not a threshold on either quantity: a tenth of the images left out
have at most \CovWithoutSaturatedPTen{} saturated pixels, fewer than some calibrated images, and the quality
byte is set in images on both sides. The CDR SIS does not state which images are left out~\cite{mdis_cdr_sis}.
\providecommand{\tabdash}[1]{\addlinespace[5pt]}
\begin{table*}[!htbp]
\centering
\small
\caption{Mercury EDR images with and without a calibrated (CDR) product. Byte~2 of \texttt{DATA\_QUALITY\_ID}: ``excessive number of pixels at or approaching saturation'' (EDR SIS). Saturated pixels: median and maximum number per image.}
\label{tab:coverage}
\begin{tabular}{@{}lrrrrrrrr@{}}
\toprule
 &  & \multicolumn{2}{c}{Saturated $>0$} & \multicolumn{2}{c}{Saturated pixels} & \multicolumn{3}{c@{}}{Share of the images (\%)} \\
\cmidrule(lr){3-4}\cmidrule(lr){5-6}\cmidrule(l){7-9}
 & \multicolumn{1}{c}{Images} & \multicolumn{1}{c}{n} & \multicolumn{1}{c}{\%} & \multicolumn{1}{c}{p50} & \multicolumn{1}{c}{max} & \multicolumn{1}{c}{Byte 2} & \multicolumn{1}{c}{12$\to$8 bit} & \multicolumn{1}{c@{}}{WAC} \\
\midrule
With CDR & 279,472 & 8,566 & 3.1 & 0 & 252,719 & 1.6 & 94.6 & 45.2 \\
Without CDR & 1,936 & 1,936 & 100.0 & 253,500 & 1,044,480 & 100.0 & 0.1 & 97.5 \\
\bottomrule
\end{tabular}
\end{table*}

\paragraph{DDR products outside the conditions of their catalogue} The catalogue of the DDR data set lists the
conditions for a DDR, among them that ``less than 20 percent of the image is saturated'', that the target is
Mercury, and that Mercury occupies at least part of the image~\cite{mdis_ddr_ds}. Matching the DDR index by image
with the EDR and CDR indices, \DdrWithoutCdr{} images have a DDR and no CDR. They are the Mercury images of the
EDR index without a CDR described above (\DdrWithoutCdrMercury{} of \MercuryWithoutCdr), and in each of them
byte~2 is set (\DdrWithoutCdrByteTwo) and \texttt{SATURATED\_PIXEL\_COUNT} is at least 20\,\% of the image
(\DdrWithoutCdrOverLimit; from \DdrWithoutCdrMinPct\,\%, median \DdrWithoutCdrMedPct\,\%). Another
\DdrNotMercury{} DDR are of images whose target is Venus (\DdrVenus) or the Earth (\DdrEarth) in the DDR index
itself, all taken in the cruise phases (\DdrNotMercuryCruise) and none with geometry at the image centre
(\DdrNotMercuryNoGeom). Among the
\DdrCmpFiles{} DDR files of the M\_lite images of M3 (both versions), \DdrCmpEmpty{} hold no value in any band: neither our geometry nor
the DDR finds the planet in these images. In the other direction, \DdrCdrMercuryNone{} calibrated Mercury images
have no DDR, \DdrCdrMercuryNoneNoGeom{} of them without the planet at the image centre. The catalogue does not say
how its conditions were applied, so we report these as differences between the catalogue and the product, not as
errors, and they are not counted in Table~\ref{tab:specfam}, which holds sentences of the interface specifications.
Joined by image, DDR and CDR therefore have products on one side only, and a DDR does not show that the planet is
in view (Table~\ref{tab:declare}, item DDR).

\begin{figure}[!htbp]
\centering
\includegraphics[width=0.6\linewidth]{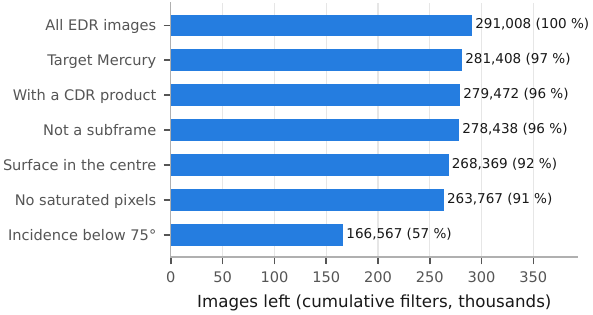}
\caption{Images of the EDR index left after each filter a user is likely to apply, in this order (cumulative). Surface in the centre: scene class lit surface or grazing light of the index.}
\label{fig:funnel}
\end{figure}

The CDR is only one of the filters a study applies before training. Fig.~\ref{fig:funnel} follows the whole EDR
index through the filters a study is likely to use: Mercury as target, a CDR product, no subframe, surface at the
centre of the image, no saturated pixels and an incidence below the grazing-light cut. The last one removes the
most images, and its effect depends on the cut (Table~\supref{tab:grazing}{S8} of the supplementary material; Table~\ref{tab:declare}, item Filters).

\paragraph{Special values in the calibrated products} We read the pixels of the
CDR products of samples M1, M2 and M3 (Section~\ref{sec:samples}), each once: \PixCdrProducts{} products, since
\CdrProductsShared{} of them belong to the \SampleShared{} images drawn in two samples. All \PixCdrMasked{} have their first columns set to
\texttt{CORE\_NULL}: the CCD dark strip, which is physically masked and replaced by this special value in the
CDR~\cite{mdis_cdr_sis}. Of the five special values the labels declare, two appear: \texttt{CORE\_NULL}
(\PixNullPixels{} pixels) and \texttt{CORE\_HIGH\_INSTR\_\allowbreak SATURATION} (\PixSatPixels{} pixels in
\PixSatProducts{} products); the other three appear \PixOtherSpecial{} times. Special pixels are a median of
\PixSpecialPct\,\% of a product and up to \PixSpecialPctMax\,\%. They are few, but they are stored as the most
negative 32-bit floats, so they set the range of any rule that does not mask them.

\begin{figure*}[!htbp]
\centering
\includegraphics[width=\linewidth]{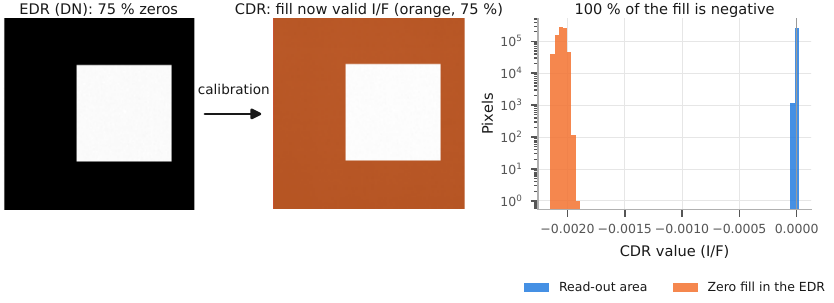}
\caption{A subframe image (EW0162133175J). Outside the read-out area the EDR holds zeros (a fill value, as its specification says); the CDR does not flag them and turns them into valid I/F, all negative in this image. Linear stretches: the EDR from 0 to the 99th percentile of its non-zero DN, the CDR between the 1st and 99th percentiles of its valid pixels.}
\label{fig:subframe}
\end{figure*}

\paragraph{Subframe fill stored as valid calibrated values} Of the \PixEdrImages{} EDR images of samples M1 to M3,
\PixFilledImages{} have at least \PixFilledZeroPct\,\% of their pixels at DN~0; all of them have
\texttt{MESS:SUBFRAME}~=~1, and the number of other images of these samples with a pixel at zero is \PixOtherZero. The EDR SIS
states that pixels outside the subframes are zero, and the CDR SIS that \texttt{CORE\_NULL} is used for pixel
locations outside the downlinked subframes~\cite{mdis_edr_sis,mdis_cdr_sis}. In the data, the dark strip follows
the specification but the fill does not: in the \PixFilledCdrProducts{} CDR products of these images,
\PixSpecialOnZero{} special values fall on a zero of the EDR, and the fill becomes valid calibrated values, a
median of \PixFilledNegativePct\,\% of them negative (Fig.~\ref{fig:subframe}). To see whether this holds beyond these few images, sample M4 draws up to \MFourPerStratum{} images per official phase
and camera from the \MFourPopulation{} Mercury images with subframes; they fall in \MFourStrata{} such cells,
which gives \MFourProducts{} images, and \MFourFilled{} of their \MFourEdrRead{} EDR products hold zero fill. Over all samples, the zero fill of the EDR holds in
\SpecSubframeZeroHolds{} of \SpecSubframeZeroTested{} EDR products with subframes, and \texttt{CORE\_NULL} marks
that fill in \SpecSubframeNullHolds{} of \SpecSubframeNullTested{} CDR products: the \PixFilledCdrProducts{} CDR
products of the \PixFilledImages{} filled images of M1 and M2, and the radiance products of the \MFourEdrRead{}
images of M4 (Table~\supref{tab:specmatrix}{S1}). In the EDR index,
\CovWithSubframe{} Mercury images with a CDR have \texttt{MESS:SUBFRAME}~=~1.

\subsection{Validation from declared constraints}
\label{sec:res-gx}
The suites built from the declarations hold \GxIndexExpectations{} expectations on the \GxIndexTables{} index tables
(\GxIndexRows{} rows), and none of them fails: every value has its declared format and length, and every table has
its declared number of rows. On the \GxProducts{} product files of the samples and of the rows selected for the saturation check, the \GxProductExpectations{}
expectations give \GxProductFailed{} failures in \GxProductsFailed{} files (Great Expectations \GxVersion). All of them
are statistics of EDR labels. The baseline computes a statistic over the whole image, as a general tool must,
while the EDR specification defines it over the exposed area of the detector~\cite{mdis_edr_sis}; the CDR products
pass every expectation.

\begin{figure*}[!htbp]
\centering
\includegraphics[width=\linewidth]{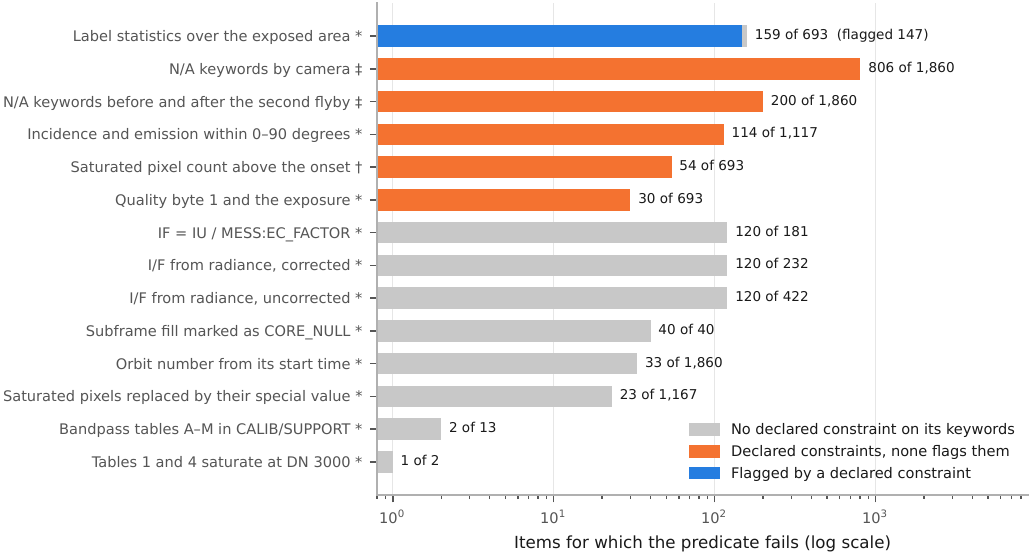}
\caption{The specification sentences that fail on at least one item, against validation built from the declared constraints and run with Great Expectations. Bar: items for which the predicate fails (label: of those tested). Grey: the declarations give no expectation on the keywords of the sentence; orange: they give expectations, and none fails on a failing product; blue: failing items on a product on which one of these expectations also fails. Class of the sentence: * violation, $\dagger$ ambiguity, $\ddagger$ convention. The numbers, with the family of each sentence, are in Table~\supref{tab:gx}{S10} of the supplementary material.}
\label{fig:gx}
\end{figure*}

Fig.~\ref{fig:gx} sets the baseline against the predicates. The comparison is one of coverage: a tool given only
the declared constraints cannot test a rule written in prose, and it shows which of the failing sentences lie
outside what such validation reaches. Of the \GxViolatedPredicates{} sentences that fail, the baseline fails on
items of one, the statistics of the exposed area. Even there its signal is not specific: it fails on
\GxProductsFailed{} of the \SpecStatsExposedTested{} EDR products, while the sentence holds for
\SpecStatsExposedHolds{} of the same \SpecStatsExposedTested. For the other sentences no declared constraint fails. For most of them the
declarations give no expectation at all on the keywords of the sentence (grey in Fig.~\ref{fig:gx}): the subframe
fill and the empirical correction of the WAC, for example, are defined only in the prose of the specifications. For
the rest (orange), the keywords do carry a declared format or range, and the format holds while the rule of the
sentence does not, as for the incidence and emission angles (\SpecAngleRangesHolds{} of \SpecAngleRangesTested{}
labels within 0--90 degrees) and the saturated-pixel count.

\subsection{Scene classes from the index and from the labels}
\label{sec:res-scene}
The scene class of an image can be taken from the index, for the
whole archive, or from the product label, which has the image corners. Table~\ref{tab:agreement} compares the two
on sample M2. \AgreeExact{} of \AgreeTotal{} images fall on the diagonal; reading the index name ``no centre
geometry'' as the label class ``no planet'', \AgreeEquiv{} agree, and the other \AgreeLimb{} are exactly the
limb images. Since the index has no corner coordinates, a limb image is called surface when its centre is on the
planet and ``no centre geometry'' when it is not. A filter
on the index therefore cannot keep or remove limb images, and these are the images where the state of the pixels
changes inside the image.
\providecommand{\tabdash}[1]{\addlinespace[5pt]}
\begin{table}[!htbp]
\centering
\small
\caption{Scene class from the index (rows) against the class from the product labels (columns), sample M2: 87 of 150 on the diagonal. The index has no image corners, so it has no limb class, and it calls ``no centre geometry'' what the labels call ``no planet''. Lit: lit surface; Graz.: grazing light; Disk: whole disk; No ctr.: no centre geometry; No pl.: no planet in the frame; Subfr.: subframe. Bold: same class; empty: no image.}
\label{tab:agreement}
\begin{tabular}{@{}lcccccc@{}}
\toprule
 & \multicolumn{6}{c@{}}{Class from the labels} \\
\cmidrule(l){2-7}
\multicolumn{1}{@{}l}{Class from the index} & \multicolumn{1}{c}{Lit} & \multicolumn{1}{c}{Graz.} & \multicolumn{1}{c}{Limb} & \multicolumn{1}{c}{Disk} & \multicolumn{1}{c}{No pl.} & \multicolumn{1}{c@{}}{Subfr.} \\
\midrule
Lit & \textbf{30} &  & 9 &  &  &  \\
Graz. &  & \textbf{33} & 6 &  &  &  \\
Disk &  &  &  & \textbf{18} &  &  \\
No ctr. &  &  & 12 &  & 36 &  \\
Subfr. &  &  &  &  &  & \textbf{6} \\
\bottomrule
\end{tabular}
\end{table}

\subsection{8-bit encodings}
\label{sec:res-encode}
Table~\ref{tab:8bit} compares five rules to convert the same
products to 8 bits. The unmasked min--max leaves the valid pixels on a single grey level in
\BitNaiveOneLevel{} of \BitProducts{} products, so the 8-bit image carries no information about the surface. With the special values masked, the min--max
uses a median of \BitValidLevels{} levels, but only \BitValidLevelsMin{} in the worst product, where a few bright
pixels take most of the range. The two percentile rules clip a few per cent of the pixels and stretch the rest:
against the masked min--max, the masked 1--99 rule moves a median of
\BitPercentileMovedPct\,\% of the pixels by more than eight levels (\BitPercentileMovedPctNinety\,\% at the 90th
percentile of products), the masked 0.1--99.9 rule, a variant used only here, moves \BitFineMovedPct\,\%, and the default export of ISIS
moves \BitIsisMovedPct\,\% (\BitIsisMovedPctNinety\,\% at the 90th percentile). Most of this is a change of
contrast, which keeps the order of the values.
\providecommand{\tabdash}[1]{\addlinespace[5pt]}
\begin{table}[!htbp]
\centering
\small
\caption{Five rules to convert the same calibrated products to 8 bits (1,127 RA, IF and IU products of samples M1, M2 and M3), named as in Section~\ref{sec:encodings}; masked 0.1--99.9 is a variant used only here. ISIS default: our reimplementation of the default 8-bit export of ISIS (isis2std), special values set to 0 or 255. Levels: grey levels used, median (minimum). Clipped: median share of the valid pixels outside the range of the rule (set to 0 or 255). RMSE/$\sigma$: error of the 8-bit image against the float image over its standard deviation, median (90th percentile). Moved: pixels that change by more than 8 levels against the min--max of the valid pixels, median (90th percentile).}
\label{tab:8bit}
\begin{tabular}{@{}lrrrr@{}}
\toprule
\multicolumn{1}{@{}l}{Rule} & \multicolumn{1}{c}{Levels} & \multicolumn{1}{c}{Clipped (\%)} & \multicolumn{1}{c}{RMSE/$\sigma$} & \multicolumn{1}{c@{}}{Moved (\%)} \\
\midrule
Unmasked min--max & 1 (1) & 0.0 & 1.698 (7.60) & $>$99 ($>$99) \\
Masked min--max & 224 (26) & 0.0 & 0.016 (0.31) & 0 (0) \\
Masked 1--99 & 256 (24) & 2.0 & 0.143 (0.81) & 87 (98) \\
Masked 0.1--99.9 & 256 (34) & 0.2 & 0.043 (0.68) & 79 (99) \\
ISIS default & 256 (26) & 1.0 & 0.101 (0.77) & 86 (99) \\
\bottomrule
\end{tabular}
\end{table}

\begin{figure*}[!htbp]
\centering
\includegraphics[width=\linewidth]{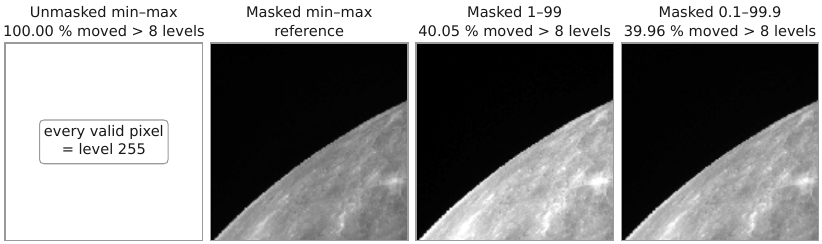}
\caption{The calibrated product of image EN0108829177M (limb) converted to 8 bits with four of the five rules of Table~\ref{tab:8bit}. Under the unmasked min–max the masked columns (about $-3.4\times10^{38}$) take the range and every valid pixel falls on one grey level. Above each panel: share of the valid pixels moved by more than 8 levels against the masked min–max (the reference).}
\label{fig:rules}
\end{figure*}

Fig.~\ref{fig:rules} shows four of these rules on one image. The first rule gives a frame with no content, and the two
percentile rules give images that look alike to the eye; over all products they differ from the masked min--max in
most pixels (Table~\ref{tab:8bit}), and in this image in the share given above each panel. The
hollow catalogue, for example, does not state its rule~\cite[Section~2.1]{bickel2025hollows}.

In the rebuilt sample the same holds image by image: the unmasked min--max leaves one grey level in
\CmpMinmaxOneLevel{} of \CmpImages{} images of M3, and the unmasked 1--99 encoding, whose percentiles are taken over
all the pixels and not only the valid ones as in Table~\ref{tab:8bit}, moves a median of
\CmpPercentileMovedPct\,\% of the pixels by more than eight levels against the masked min--max; in small images and in
heavily saturated ones the 1st percentile itself falls on a special value.

\subsection{From one image to a training set}
\label{sec:res-pool}
\paragraph{Per image} For most images, the masked min--max value alone separates lit surface, unlit surface and
space: the Bayes error of Equation~\eqref{eq:bayes} has a median of \CmpBayesPct\,\% (95\,\% interval
\CmpBayesLo--\CmpBayesHi\,\%; 90th percentile \CmpBayesPctNinety\,\%), never above the error of guessing the most
common state, as it must be, and the information that the context adds (Equation~\eqref{eq:info}) is close to zero
in most images (median \CmpHSV~bits per pixel; 90th percentile \CmpHSVNinety, maximum \CmpHSVMax). The bound
$\varepsilon(V) \le H(S \mid V)/2$ holds in \CmpHellmanHolds{} of \CmpHellmanImages{} images. The exceptions are
few but large: in \CmpBayesAboveOne{} images, at the terminator and at the limb, no rule that sees one pixel can
avoid an error of more than 1\,\%, and up to \CmpBayesPctMax\,\%. The window classifier has median errors of
\CmpWinThree, \CmpWinFifteen{} and \CmpWinSixtyThree\,\% with $3 \times 3$, $15 \times 15$ and $63 \times 63$
pixels, but its error stays above 1\,\% in \CmpWinThreeAboveOne, \CmpWinFifteenAboveOne{} and
\CmpWinSixtyThreeAboveOne{} of \CmpWinThreeImages{} images, up to \CmpWinThreeMax, \CmpWinFifteenMax{} and
\CmpWinSixtyThreeMax\,\%; in the images of the \CmpHellmanImages{} that are not among these \CmpWinThreeImages{}, the scored pixels fall on one colour of the checkerboard only, so the
two folds cannot be formed (Section~\ref{sec:model}). These maxima can exceed the one-pixel error because the two
are not measured in the same way: the window error is the error of one classifier on held-out tiles, over the
pixels whose whole window is valid, while $\varepsilon(V)$ is computed from all the counts of the image.

\paragraph{Per image, unmasked encodings} The medians above are low partly because most images hold a single
state: in \NaiveSingleImages{} of the \NaiveImages{} images the valid pixels are all lit surface, all unlit surface
or all space, and every encoding scores zero there. In the other \NaiveMultiImages{} images the Bayes error of the
masked min--max has a median of \NaiveOursMultiPct\,\% (90th percentile \NaiveOursMultiPctNinety, maximum
\NaiveOursMultiPctMax\,\%). Under the unmasked min--max the value tells nothing: the valid pixels share one grey
level, and the error equals that of guessing the most common state in \NaiveMinmaxAtPrior{} of \NaiveImages{}
images, with a median of \NaiveMinmaxMultiPct\,\% in the images with more than one state (90th percentile
\NaiveMinmaxMultiPctNinety, maximum \NaiveMinmaxMultiPctMax\,\%). The unmasked 1--99 encoding loses less, with a
median of \NaivePctMultiPct\,\% (90th percentile \NaivePctMultiPctNinety\,\%), but up to \NaivePctMultiPctMax\,\%:
it gives exactly the min--max error in \NaivePctAsMinmax{} images. In \NaivePctAsMinmaxBoth{} of the
\NaiveSpecialOverOne{} images whose special values make up 1\,\% of the pixels or more, the 1st percentile is itself
a special value and the two rules give the same error. The error also depends on the stretch when no special value
is involved: of the \NaiveMultiImages{} images with more than one state, in \NaivePctBetter{} the unmasked
1--99 encoding separates the three states slightly better than the masked min--max (by up to
\NaivePctBetterMaxPct{} percentage points), in \NaivePctWorse{} it does worse, and in the other
\NaivePctSameMulti{} the two give the same error. The masked min--max applies the mask of the label; it is not the best possible stretch. M\_lite stores the
I/F values without any stretch, so the rule is left to the user, and the rule is an item of
Table~\ref{tab:declare}.

With all the states of the context layer, the instrument states enter as well. Under the masked min--max every
masked pixel has the same symbol, so the masked pixels add an error only in images with two instrument states, the
dark strip and saturated pixels (\NaiveMaskedImages{} images), and never more than \NaiveMaskedMaxPct\,\% of the
pixels; the context layer tells them apart. Under the unmasked 1--99 encoding the dark strip is not kept apart:
when the special values are fewer than 1\,\% of the pixels, the 1st percentile lies above them, and the strip
shares level 0 with the darkest surface pixels. The error is then above zero in \NaivePctStripImages{} of the
\NaiveSingleImages{} single-state images (median \NaivePctStripPct\,\%). The bound
$\varepsilon(V) \le H(S \mid V)/2$ holds for the three encodings and both sets of states in \NaiveHellmanHolds{}
of \NaiveImages{} images. These figures are for M3, which has no subframe fill; the M4 part is in
Section~\ref{sec:res-product}. Other special values and unknown geometry occur in neither part, so this measure says
nothing about them (Section~\ref{sec:discussion}).

\paragraph{Pooled} The pool holds the \PoolImages{} images of M\_lite. Pooled, the same value tells the state far
less well. Under the masked min--max, with lit surface, unlit surface and space, the Bayes error is
\PoolOursThreeBayesImage\,\% as a pixel-weighted mean over the images and \PoolOursThreeBayesPooled\,\% when the counts
of all images are summed (95\,\% interval \PoolOursThreeBayesPooledLo--\PoolOursThreeBayesPooledHi\,\%), and
$H(S \mid V)$ rises from \PoolOursThreeHImage{} to \PoolOursThreeHPooled~bits per pixel: the identity of the image
carries $I(S; \mathrm{image} \mid V) = \PoolOursThreeIImage$~bits per pixel that the value does not. The unmasked
1--99 encoding pools to \PoolPctlThreeBayesPooled\,\%, the masked 1--99 control to \PoolPctlMaskedThreeBayesPooled\,\%,
the default export of ISIS to \PoolIsisThreeBayesPooled\,\% and the unmasked min--max to
\PoolMinmaxThreeBayesPooled\,\%. The ISIS default clips less than the masked 1--99 control and pools lower on
these three states, but the order reverses when every state is counted, the special values included: the ISIS
default then pools to \PoolIsisAllBayesPooled\,\% and the masked 1--99 control, whose special values are a symbol of
their own, to \PoolPctlMaskedAllBayesPooled\,\%.

\begin{figure}[!htbp]
\centering
\includegraphics[width=0.6\linewidth]{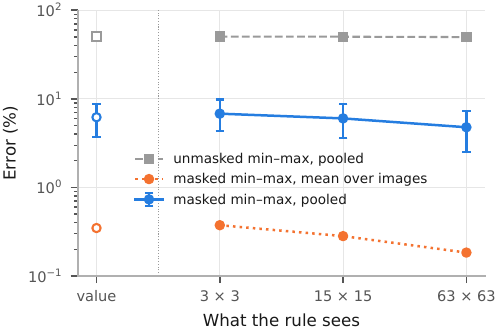}
\caption{Error of a rule that sees the value or a window of values, for the states lit, unlit and space: as a pixel-weighted mean over the images, and with the images pooled as in a training set (95 \% interval over images). Value (open markers): Bayes error from all the counts, a lower bound. Windows (filled markers): held-out error of the window table, an achievable error; the two are not joined. Log scale.}
\label{fig:pool}
\end{figure}

These figures depend on the design of the sample, which draws as many images of each scene class as its strata
hold, including images with no planet in the frame. On the \PoolSurfaceImages{} images that pass the filters of
Fig.~\ref{fig:funnel} up to the saturated pixels (no subframe, surface at the centre, no saturated pixels), the
masked min--max gives \PoolOursSurfaceBayesImage\,\% as a mean over the images and \PoolOursSurfaceBayesPooled\,\%
pooled (\PoolOursSurfaceBayesPooledLo--\PoolOursSurfaceBayesPooledHi\,\%); the unmasked and masked 1--99 encodings
give \PoolPctlSurfaceBayesPooled{} and \PoolPctlMaskedSurfaceBayesPooled\,\%, the default export of ISIS
\PoolIsisSurfaceBayesPooled\,\%, and the unmasked min--max
\PoolMinmaxSurfaceBayesPooled\,\%. On the lit surface only (\PoolLitImages{} images; the class is that of the index, while Table~\ref{tab:mlite} uses
the class of the label), the masked min--max pools to
\PoolOursLitBayesPooled\,\%. In a training set of this kind, pooling still multiplies the error of the value by
about four, while the choice of encoding changes it by about one point: the large losses of the percentile
encodings over the whole sample come from the images that the filters remove, most of them with space or no
planet in view. Fig.~\ref{fig:pool} shows the step
for the value and for the windows on the whole sample.

The window table shows the same step. Under the masked min--max its held-out error is \PoolOursWinThreeImage,
\PoolOursWinFifteenImage{} and \PoolOursWinSixtyThreeImage\,\% for windows of 3, 15 and 63 pixels as a mean over
the images, and \PoolOursWinThreePooled, \PoolOursWinFifteenPooled{} and \PoolOursWinSixtyThreePooled\,\% when one
table is learned on the pooled counts (intervals \PoolOursWinThreePooledLo--\PoolOursWinThreePooledHi,
\PoolOursWinFifteenPooledLo--\PoolOursWinFifteenPooledHi{} and
\PoolOursWinSixtyThreePooledLo--\PoolOursWinSixtyThreePooledHi\,\%). Under the unmasked min--max the pooled window
error stays at \PoolMinmaxWinThreePooled, \PoolMinmaxWinFifteenPooled{} and \PoolMinmaxWinSixtyThreePooled\,\%: the
valid pixels of an image share one level, and no window of such levels can tell the states.

\subsection{Models trained on held-out images}
\label{sec:res-learn}
Table~\ref{tab:learn} gives the held-out errors of the trained models on the \LearnImages{} images. The bounds on
these pixels differ from those of Section~\ref{sec:res-pool} because each image gives at most \LearnPixels{}
pixels, so large images weigh less. On the value alone, learning reaches the bound and no more: the table and the
trees are within about a point of it for every encoding (masked min--max \LearnOursTable{} and
\LearnOursValue\,\% against \LearnBoundOurs\,\%). The ranking of the encodings is the ranking of the bound: physical
below masked min--max, masked min--max below the ISIS default (bound \LearnBoundIsis\,\%), the ISIS default below
the two 1--99 encodings, and the unmasked min--max at the error of
guessing the most common state, \LearnMinmaxTable\,\%. Most of the pooled error of the masked min--max is also
present in the physical values (bound \LearnBoundPhys\,\% against \LearnBoundOurs\,\%): the same I/F occurs in
different states in different images, and the per-image stretch adds the rest. The masked 1--99 control is no better
than the unmasked one on the value (table \LearnPctlMaskedTable{} against \LearnPctlTable\,\%), so on one pixel the
loss of a percentile stretch comes from the clipping. A lookup table on the value is the plug-in classifier of
Equation~\eqref{eq:bayes}, so that it reaches the bound on held-out images is expected: it shows that the pooled
bound carries over to new images.

Windows change part of this. The trees with window features fall below the value bound for every encoding but
the unmasked min--max: \LearnPhysWindow\,\% on physical values, \LearnOursWindow\,\% under the masked min--max,
\LearnPctlWindow\,\% under the unmasked and \LearnPctlMaskedWindow\,\% under the masked 1--99 encoding, and
\LearnIsisWindow\,\% under the ISIS default. The window
gives back most of what a percentile stretch takes from a single pixel, but not what the unmasked min--max takes,
since its valid pixels share one level.

\begin{table}[!htbp]
\centering
\caption{Held-out error (\%) of models trained with whole images held out, on the same pixels for every encoding:
mean over \LearnSeeds{} seeds. Bound: in-sample pooled Bayes error of the value on these pixels. Trees on windows
use the mean and standard deviation of windows of 3, 15 and 63 pixels.}
\label{tab:learn}
\small
\begin{tabular}{@{}lrrrr@{}}
\toprule
 & & & \multicolumn{2}{c@{}}{Trees} \\
\cmidrule(l){4-5}
Encoding & Bound & Table & value & windows \\
\midrule
Physical & \LearnBoundPhys & \LearnPhysTable & \LearnPhysValue & \LearnPhysWindow \\
Masked min--max & \LearnBoundOurs & \LearnOursTable & \LearnOursValue & \LearnOursWindow \\
Unmasked 1--99 & \LearnBoundPctl & \LearnPctlTable & \LearnPctlValue & \LearnPctlWindow \\
Masked 1--99 & \LearnBoundPctlMasked & \LearnPctlMaskedTable & \LearnPctlMaskedValue & \LearnPctlMaskedWindow \\
ISIS default & \LearnBoundIsis & \LearnIsisTable & \LearnIsisValue & \LearnIsisWindow \\
Unmasked min--max & \LearnBoundMinmax & \LearnMinmaxTable & \LearnMinmaxValue & \LearnMinmaxWindow \\
\bottomrule
\end{tabular}
\end{table}

\subsection{The label geometry}
\label{sec:res-geometry}
Section~\supref{sec:supp-geometry}{S2} of the supplementary material tests the label geometry of both levels
against SPICE, one kernel at a time; three of its results bear on a study that takes geometry from the labels.
The CDR labels follow the final kernels once their pointing is read for the pixel they declare in
\texttt{RA\_DEC\_REF\_PIXEL}, half a pixel from the optical centre: the median difference for the NAC images in
orbit is then \SpiceFinalSfiveCdrNacOrbitRefpix~$\mu$rad. The EDR labels follow the kernels available on the day
each product was made, and \EraUnmatched{} of the \EraImages{} EDR labels of the samples match no archived CK
snapshot. At low altitude the CDR labels use the light time to the centre of Mercury and not to the surface
point, with a lag of \LagMs~ms along the ground track.

\subsection{The rebuilt sample (M\_lite)}
\label{sec:res-product}
M\_lite was built for the \MliteMThreeOk{} images of M3 that have an I/F product (of \MliteMThreeImages{})
and the \MliteMFourOk{} images of M4 (of \MliteMFourImages{}), \MliteImagesOk{} images in one build:
\MliteTiles{} tiles, \MliteMiB~MiB in total. On the control points, the per-pixel geometry agrees with SPICE to
\MlitePixelUradMaxMedian~$\mu$rad in the median image and to \MlitePixelUradMax~$\mu$rad at most. These angles
are ground differences divided by the range; the largest, \MlitePixelMMax~m, is at a grazing limb, where a ray
meets the sphere almost tangentially and a tiny difference in the ray, such as our first-order aberration
correction, moves the intercept far along the surface. The four corners, in the order of the label, match the
label corners with no relabelling in \MliteCornerIdentity{} of the \MliteCornerTested{} images whose CDR label gives
all four corners on the surface (the scene classes of Table~\ref{tab:mlite} come from the EDR label), and in every one of them
the next-best order is at least \MliteCornerRatioMin{} times further away, so the orientation of the images is
confirmed. Of all pixels, \MliteShareLit\,\% are lit surface, \MliteShareSpace\,\% space, \MliteShareFill\,\%
subframe fill, \MliteShareUnlit\,\% unlit surface, \MliteShareDark\,\% dark strip and \MliteShareSaturated\,\% saturated (Table~\ref{tab:mlite}).
These shares follow the design of M3, which draws as many images of each scene class as the strata hold,
including those with no planet in the frame, and of M4, which draws images with subframes; they are not shares of
the archive.
\providecommand{\tabdash}[1]{\addlinespace[5pt]}
\begin{table}[!htbp]
\centering
\small
\caption{M\_lite: share of pixels per context code, by scene of the label and camera (lit: lit surface, unlit: unlit surface, space: space, dark: dark strip, sat.: saturated, fill: subframe fill). No pixel is other special values or unknown geometry.}
\label{tab:mlite}
\begin{tabular}{@{}llrrrrrrrr@{}}
\toprule
 &  &  &  & \multicolumn{6}{c@{}}{Share of pixels (\%)} \\
\cmidrule(l){5-10}
\multicolumn{1}{@{}l}{Scene} & \multicolumn{1}{l}{Camera} & \multicolumn{1}{c}{Images} & \multicolumn{1}{c}{Tiles} & \multicolumn{1}{c}{lit} & \multicolumn{1}{c}{unlit} & \multicolumn{1}{c}{space} & \multicolumn{1}{c}{dark} & \multicolumn{1}{c}{sat.} & \multicolumn{1}{c@{}}{fill} \\
\midrule
Limb & NAC & 6 & 96 & 33.7 & 0.0 & 65.9 & 0.4 & 0.0 & 0.0 \\
 & WAC & 12 & 87 & 75.5 & 4.2 & 19.8 & 0.5 & $<$0.1 & 0.0 \\
\addlinespace[2pt]
No planet & NAC & 34 & 544 & 0.0 & 0.0 & 99.6 & 0.4 & $<$0.1 & 0.0 \\
(geometry) & WAC & 39 & 624 & 0.0 & 0.0 & 99.6 & 0.4 & $<$0.1 & 0.0 \\
\addlinespace[2pt]
Subframe & WAC & 20 & 320 & $<$0.1 & $<$0.1 & 24.5 & 0.4 & $<$0.1 & 75.1 \\
\addlinespace[2pt]
Grazing light & NAC & 40 & 364 & 99.6 & 0.0 & $<$0.1 & 0.4 & 0.0 & 0.0 \\
 & WAC & 33 & 162 & 79.5 & 17.6 & 0.0 & 0.5 & 2.3 & 0.0 \\
\addlinespace[2pt]
Lit surface & NAC & 40 & 376 & 99.6 & 0.0 & 0.0 & 0.4 & 0.0 & 0.0 \\
 & WAC & 30 & 354 & 99.6 & 0.0 & 0.0 & 0.4 & $<$0.1 & 0.0 \\
\bottomrule
\end{tabular}
\end{table}

\paragraph{M\_lite against the products it was built from} M\_lite takes its values from the CDR and masks
them with the rules of this audit, so this comparison is not a test of the findings: it checks that the build
loses no valid value and masks nothing else (Section~\ref{sec:product}). We compared every M\_lite image with the
original CDR product, pixel by pixel. In all \CmpImages{} images of M3 the valid values are the same
(\CmpValidChanged{} changed), and the pixels we mask are the special values of the original; what a reader
then does with them is Section~\ref{sec:res-encode}.

\paragraph{The subframe images, compared one to one} The \SubImages{} images of M4 are distant views of Mercury:
the planet fills \SubPlanetPxMin{} to \SubPlanetPxMax{} pixels of each image, and the fill outside the
subframe \SubFillPctMin{} to \SubFillPctMax\,\% of it. Here too no valid value changes (\SubValidChanged{}),
and the pixels we mask beyond the special values of the CDR are exactly the subframe fill of the context layer in
\SubFillExact{} of \SubImages{} images: the fill that the CDR passes as valid data is, in M\_lite, no-data with
its own state. The unmasked min--max leaves one grey level in \SubMinmaxOneLevel{} of them, the fill included, so
with all the states of the layer the Bayes error of Equation~\eqref{eq:bayes} is the share of pixels outside the fill and the dark strip
(\SubMinmaxAllPctMin{} to \SubMinmaxAllPctMax\,\%; exact in \SubMinmaxIsRest{} images): the value cannot tell the
fill from the planet or from space. Under the masked min--max the masked pixels share one symbol, so they add an
error equal to the share of the special values of the CDR (exact in \SubOursMaskedIsSpecial{} images, at most
\SubOursMaskedPctMax\,\% of the pixels), and the context layer tells these apart from the fill. The comparison of
the M\_lite geometry with the DDR backplanes, and the two definitions of pixel scale in the archive, are in
Section~\supref{sec:supp-ddr}{S3} of the supplementary material.

\section{Reporting checklist}
\label{sec:declare}
Each result of Section~\ref{sec:results} points to a choice that a study makes before any model is trained.
The archive values do not record these choices, so a reader cannot rebuild the input from the paper alone. Table~\ref{tab:declare} turns the results into a list of
what a study based on MDIS images should state. Most items take one line in a methods section or one column in a
published image list.

\begin{table}[!htbp]
\centering
\small
\caption{What a study based on MDIS images should declare, and why (the section that shows the effect).}
\label{tab:declare}
\setlength{\tabcolsep}{4pt}
\begin{tabular}{@{}>{\raggedright\arraybackslash}p{0.21\linewidth}>{\raggedright\arraybackslash}p{0.54\linewidth}>{\raggedright\arraybackslash}p{0.21\linewidth}@{}}
\toprule
\multicolumn{1}{@{}c}{Item} & \multicolumn{1}{c}{What to give} & \multicolumn{1}{c@{}}{Why} \\
\midrule
\multicolumn{3}{@{}l}{\textit{Input}} \\
\hangindent=1em\hangafter=0 Level and product & EDR, CDR or DDR; RA, IF or IU; data set identifier and product version & Table~\ref{tab:levels} \\
\hangindent=1em\hangafter=0 Image list & product identifiers, with the mirror, the download date and a checksum per file & Section~\ref{sec:data} \\
\hangindent=1em\hangafter=0 Filters & every filter in order, with the number of images left after each & Fig.~\ref{fig:funnel} \\
\hangindent=1em\hangafter=0 Missing CDR & whether the saturated images without a CDR were left out by the archive or by the study & Table~\ref{tab:coverage} \\
\addlinespace[2pt]
\multicolumn{3}{@{}l}{\textit{Values}} \\
\hangindent=1em\hangafter=0 Index constants & which ``not applicable'' constants were applied, per column & Table~\ref{tab:nulls} \\
\hangindent=1em\hangafter=0 Special values & how \texttt{CORE\_NULL}, saturated pixels and the dark strip were masked & Section~\ref{sec:res-archive} \\
\hangindent=1em\hangafter=0 Saturation & whether images were selected by byte~2 of \texttt{DATA\_QUALITY\_ID} or by \texttt{SATURATED\_PIXEL\_COUNT}, which count different pixels & Section~\ref{sec:res-archive} \\
\hangindent=1em\hangafter=0 Subframe fill & how images with \texttt{MESS:SUBFRAME}~$\neq 0$ were treated, and the fill in them & Fig.~\ref{fig:subframe} \\
\hangindent=1em\hangafter=0 8-bit rule & the rule, its range (per image or fixed), what was masked first and the share clipped & Table~\ref{tab:8bit} \\
\hangindent=1em\hangafter=0 Pixel state & whether the model is told which pixels are space, unlit surface or masked, and from what geometry & Section~\ref{sec:res-product} \\
\addlinespace[2pt]
\multicolumn{3}{@{}l}{\textit{Scene}} \\
\hangindent=1em\hangafter=0 Scene classes & the rules, whether they come from the index or the labels, and every cut (e.g.\ incidence) with the results at other cuts & Table~\ref{tab:agreement}; S8 (suppl.) \\
\hangindent=1em\hangafter=0 Phase & the mission phases or sub-phases in the data, as the effects differ between them & Fig.~\supref{fig:shift}{S5} (suppl.) \\
\addlinespace[2pt]
\multicolumn{3}{@{}l}{\textit{Geometry}} \\
\hangindent=1em\hangafter=0 Source & EDR label, CDR label, corner reticles or SPICE; for SPICE the kernel list with versions & Table~\supref{tab:kernelsets}{S2} (suppl.) \\
\hangindent=1em\hangafter=0 Conventions & epoch (mid-exposure), reference pixel, light time and aberration, body radius & Section~\supref{sec:res-spice}{S2.2} (suppl.) \\
\hangindent=1em\hangafter=0 EDR labels & if EDR geometry is used: the creation date of each product & Table~\supref{tab:eras}{S5} (suppl.) \\
\hangindent=1em\hangafter=0 Pixel scale & which definition: the label value (slant distance times the angle of one pixel) or the ground distance between pixels, which grows with the emission angle & Section~\supref{sec:supp-ddr}{S3} (suppl.) \\
\hangindent=1em\hangafter=0 DDR & if DDR backplanes are used: the version, that latitude and longitude lie on the elevation model, and how DDR without a CDR or without values were treated & Section~\ref{sec:res-archive}; S3 (suppl.) \\
\bottomrule
\end{tabular}
\end{table}

Most items are defined in the software interface specifications or in the labels~\cite{mdis_edr_sis,mdis_cdr_sis};
the table lists the choices that the archive leaves open. Our product M\_lite records its own choices in the metadata of every tile:
kernels and conventions, masks, processing steps and what was not done (Section~\ref{sec:product}). A study
that uses it can declare most of the list by citing the product version~\cite{sanchezleon2026mlite}.

\section{Discussion}
\label{sec:discussion}
\paragraph{Conformance and context} The MDIS archive agrees with most of its specification: of the
\SpecPredicates{} predicates we ran, \SpecHold{} hold for every item; of the \SpecViolated{} that fail,
\SpecFailConventionSentences{} are conventions of the labels, \SpecFailAmbiguitySentences{} an ambiguity of the
text and the other \SpecFailViolationSentences{} violations, in \SpecFailViolationFindings{} findings
(Section~\ref{sec:res-archive}). Five
other effects we measured are declared in its documentation: the special values, the subframes, the constants of the indices, the epoch and the reference pixel of the geometry. Read without that context, the
values change: the fill of the subframes passes as valid data in \SpecSubframeNullTested{} of
\SpecSubframeNullTested{} calibrated products tested, and pooling the images of the filtered set multiplies the
Bayes error of the value by about four (Section~\ref{sec:res-pool}). A min--max 8-bit stretch that does not mask
the special values is the extreme case: it leaves one grey level in every calibrated product read
(Section~\ref{sec:res-encode}).

\paragraph{Declared constraints and rules in prose} The comparison with Great Expectations
(Section~\ref{sec:res-gx}) separates two kinds of rule. Types, formats, row counts and statistics that the archive
declares in machine-readable form are met, except the statistics of the EDR labels, which a general tool computes
over the whole image while the specification defines them over the exposed area; a general tool can check such
constraints with no work per archive. The rules that the products break are of the other
kind: they link a keyword to the pixels, to another keyword or to another level, and they are written in prose.
Tools that turn prose into executable rules~\cite{abughazala2025quality,akella2025quality,afonja2026evs} could write
part of our predicates; the register adds what they do not record, which sentences were tested and which could not
be. We did not run such a tool on the \SpecSentences{} sentences, so how many of our predicates it would reproduce
is not measured.

\paragraph{Trained models} The bounds are statements about the input, not about one model, and the trained models
test them on the same pixels: learning on the value alone stays at the bound, and windows give back most of
what a percentile stretch takes from a pixel but nothing of what the unmasked min--max takes
(Section~\ref{sec:res-learn}). Most of the pooled error is present in the physical values too, so it is a property
of the archive rather than of an encoding, and on the images a study would keep the encodings differ by about one
point. The default 8-bit export of ISIS, the USGS processing system for planetary images, falls among the percentile
encodings: \PoolIsisThreeBayesPooled\,\% pooled on the whole sample against \PoolOursThreeBayesPooled\,\% for the
masked min--max, and \PoolIsisSurfaceBayesPooled\,\% against \PoolOursSurfaceBayesPooled\,\% on the filtered images. As Nevin et al.\ found for cleaning pipelines~\cite{nevin2025mismatched}, two studies that prepare the same
products in different ways train on different data; for this archive the size of the difference follows from the
counts before any model is trained. The models do not test a task of planetary science, such as finding a landform, which needs
labels that the archive does not hold.

\paragraph{Transfer to other archives} We applied the audit to one archive, so its value for others is a hypothesis
that this paper does not test. Its parts have stated requirements. The predicates need a specification that can be
split into sentences, and a reader for each sentence. The baseline needs the machine-readable declarations of the
archive, which PDS3 and PDS4 labels carry. The measure of context needs a value, a state and the metadata that
define the state. The second implementation needs the raw files and the logs. Image archives of other missions, and
archives of other fields that keep the meaning of a value in labels and specifications, meet these requirements;
whether they break as many of their rules is an open question.

\paragraph{Limits} The pixel results come from stratified samples and are counts, not rates of the archive; the
index results cover the whole archive. The register was not built twice independently, so no agreement between
readers is measured on which sentences state a rule or on their status. Lit and unlit surface are defined on a
sphere, without a digital elevation model, so topographic shadows are not in the context layer, and part of the
error at the terminator comes from this definition of the state rather than from the value. The window errors come
from three statistics of the window, so they are an upper bound of what a window model can reach. The trained models
are light ones (lookup tables and gradient-boosted trees), so a larger model could lower the errors that use the
neighbourhood. On the value alone, the bound is the error of the best single rule on the same images (one decision
per value), so no such rule goes below it there; a model whose rule changes from fold to fold is not bound by it. The measures on the unmasked encodings cover only
the states that occur in M\_lite (lit, unlit, space, dark strip, saturated pixels and, in the M4 part, subframe
fill). The ISIS default is applied to the CDR as
archived; a user who calibrates the EDR in ISIS (\texttt{mdis2isis}, \texttt{mdiscal}) starts from other files, and
how that path treats the subframe fill was not checked. The geometry is tested against SPICE with the archived kernels, which measures whether a label can be
reproduced, not how accurate it is on the ground. We read the PDS3 version of the archive from one mirror; of the
PDS4 migration of MDIS only the inventory could be compared: its collections (release of \PdsFourRelease) list
\PdsFourEdrLids{} raw and \PdsFourCdrLids{} calibrated products, as many as the rows of the PDS3 indices, but none of
the first \PdsFourProducts{} products of our sample had a PDS4 label on the \PdsFourHosts{} servers we probed. The
code of the audit is not public; the paper and its appendices give the procedure and the parameters of every
step.

\paragraph{Future work} An independent second extraction of the register, and the same audit on the PDS4 bundles of
MDIS once their products are online, are the next steps. The method can then be applied to a second archive, which
is the test of its generality.

\section{Conclusion}
\label{sec:conclusion}
For a user of the MDIS archive, three results bear on how the products are prepared. The CDR stores the fill outside
the downlinked subframes as valid radiance or I/F in \SpecSubframeNullTested{} of \SpecSubframeNullTested{} CDR products tested, and
validation built from the declared constraints does not flag it; masking it requires the EDR or a context layer. IF
and IU of a WAC image differ by \texttt{MESS:EC\_FACTOR} in the direction opposite to the one the specification
gives, and I/F recomputed from radiance with the keyword as defined matches the WAC IF product in only
\SpecIfFromRaCorrectedHolds{} of \SpecIfFromRaCorrectedTested{} images. Pooling images
raises the Bayes error of the 8-bit value, from \PoolOursSurfaceBayesImage{} to \PoolOursSurfaceBayesPooled\,\% on the
\PoolSurfaceImages{} images left after common filters; on the whole sample, models trained on the value alone reach
the pooled bound of their pixels (\LearnBoundOurs\,\%) and do not go below it, so the value alone cannot recover the
state that its context gives. M\_lite carries the masks and the context layer, and Table~\ref{tab:declare} lists
what a study based on the archive should report. Whether other PDS image archives break their specifications in the
same places is open; the register and the predicates are the parts of the audit that a second archive would test.

\appendix
\setcounter{table}{0}%
\renewcommand{\theHtable}{appendix.\thetable}%
\section{Fixed values}
\label{app:fixed}
The values below are fixed for all the results of this paper; the algorithms that use them are in
Section~\ref{sec:data}.

\newcommand{\fixgroup}[1]{\multicolumn{2}{@{}l}{\textbf{#1}}\\[1pt]}
\newcommand{\fixsrc}[1]{\newline{\footnotesize\color{black!60}#1}}
\begin{table}[!htbp]
\centering
\caption{Fixed values, grouped by what they set (source or reason in grey).}
\label{tab:fixed}
\small
\begin{tabular}{@{}>{\raggedright\arraybackslash}p{0.32\linewidth}>{\raggedright\arraybackslash}p{0.62\linewidth}@{}}
\toprule
\fixgroup{Body and coordinates}
\quad Reference body & sphere, $R = 2439.4$~km \fixsrc{\texttt{pck00010\_msgr\_v23}; final CDR products} \\
\quad IAU 2015 Mercury sphere & 2440.53~km, not used \fixsrc{named only to avoid confusion} \\
\quad Coordinates & planetocentric latitude, east longitude 0--360$^\circ$ \\
\quad Speed of light & $c = 299\,792.458$~km\,s$^{-1}$ \\
\addlinespace
\fixgroup{Geometry}
\quad Epoch & mid-exposure \fixsrc{CDR SIS; confirmed in Section~\supref{sec:res-spice}{S2.2} of the supplementary material} \\
\quad Aberration & light time and stellar aberration (LT+S) \fixsrc{observed geometry, as the labels} \\
\quad Light time (product) & to each surface point \fixsrc{current SPICE routines} \\
\quad Kernel set (product) & \texttt{final\_s5}: final kernels and monthly spacecraft CKs \fixsrc{attitude for every image} \\
\quad Snapshot match & reference-pixel ray within 2~$\mu$rad \\
\addlinespace
\fixgroup{Camera}
\quad CCD centre & sample 512.5, line 512.5 (1-based) \fixsrc{IK \texttt{CCD\_CENTER}} \\
\quad Pixel angle (IFOV) & NAC 25.6~$\mu$rad, WAC 179~$\mu$rad \fixsrc{field of $1.5^\circ$ and $10.5^\circ$ over 1024 pixels} \\
\addlinespace
\fixgroup{Product}
\quad Tile size & $256 \times 256$ pixels, no resampling \fixsrc{decision of the authors} \\
\quad Control point grid & every 32 pixels and the tile edges \\
\quad No-data value & $-\infty$ (float32) \\
\addlinespace
\fixgroup{Scenes and states}
\quad Lit / unlit surface & incidence $< 90^\circ$ / $\ge 90^\circ$ on the sphere \fixsrc{no topographic shadows} \\
\quad Grazing light & incidence $\ge 75^\circ$; also 60, 70 and $80^\circ$ \fixsrc{sensitivity reported} \\
\quad Whole-disk view & footprint $> 4878.8$~km \fixsrc{diameter of Mercury} \\
\quad Saturation onset & NAC 3400~DN, WAC 3600~DN (12-bit); byte~2 rule: more than 5 pixels above it \fixsrc{EDR SIS, 5.3; 8-bit products through \texttt{MDISLUTINV\_0}} \\
\bottomrule
\end{tabular}
\end{table}

\begin{table}[!htbp]
\centering
\caption{Fixed values of the samples, the statistics and the model (continued from Table~\ref{tab:fixed}).}
\label{tab:fixedmodel}
\small
\begin{tabular}{@{}>{\raggedright\arraybackslash}p{0.32\linewidth}>{\raggedright\arraybackslash}p{0.62\linewidth}@{}}
\toprule
\fixgroup{Statistics and samples}
\quad ``Moved'' 8-bit value & more than 8 grey levels \\
\quad Sample seeds & M1 \MOneSeed, M2 \MTwoSeed, M3 \MThreeSeed, M4 \MFourSeed \\
\quad Interval of a median & 95\,\%, order statistics, binomial $n$, $1/2$ \fixsrc{distribution-free; no resampling, no seed} \\
\addlinespace
\fixgroup{Window classifier}
\quad Windows & $3 \times 3$, $15 \times 15$, $63 \times 63$ pixels, whole window on valid pixels \\
\quad Statistics and bins & centre value and window mean: 16 bins of 16 levels; standard deviation: 9 bins with edges 0.5, 1, 2, 4, 8, 16, 32, 64 levels \\
\quad Held-out split & 256-pixel tiles in a checkerboard, two folds \fixsrc{the tiles of the product} \\
\addlinespace
\fixgroup{Predicates}
\quad EDR label mean & within 1\,\% of the mean of the exposed area \\
\quad IF and IU & $\lvert \mathrm{median}(\mathrm{IF}/\mathrm{IU})/\mathrm{EC} - 1 \rvert \le 10^{-6}$ and spread $\le 10^{-6}$ \fixsrc{float32 precision $\sim 10^{-7}$} \\
\quad Mid-exposure pointing & reference-pixel ray within 1~$\mu$rad of the CDR label \\
\quad Subframe fill special & at least 99\,\% of the EDR zero fill special in the CDR \\
\quad IF and RA & $\lvert (\mathrm{IF}/\mathrm{RA})\,F(f)/(\pi d^2) - 1 \rvert \le 10^{-3}$, $d$ in AU \fixsrc{solar distance given to 5 decimals in km, $F$ to 2} \\
\quad Label statistics & within 1\,\% of the statistic of the pixels \fixsrc{as the EDR label mean} \\
\quad Filter wheel & position within 500 counts of \texttt{MESS:FW\_GOAL} \fixsrc{EDR SIS Table 2} \\
\quad Temperatures & raw-to-$^\circ$C conversion within 0.0051 \fixsrc{labels give 2 decimals} \\
\quad 8-bit tables & last entry within 30~DN of 3000 \fixsrc{1\,\% of 3000} \\
\quad Body radius keywords & within 0.0011~km \fixsrc{keywords given to 5 decimals} \\
\bottomrule
\end{tabular}
\end{table}

\section{Reproduction details}
\label{app:repro}
The code of this study is not public (Data availability). This appendix gives the details that the text leaves
implicit, so that every number can be computed again from the archive.

\paragraph{Software} Python 3.13.17 (container image \texttt{python:3.13-slim}), NumPy 2.5.5~\cite{harris2020numpy},
SciPy 1.18.1~\cite{virtanen2020scipy}, scikit-learn 1.9.1~\cite{pedregosa2011sklearn}, SpiceyPy
8.4.0~\cite{annex2020spiceypy} with the CSPICE library it bundles, rasterio 1.5.2, Pillow 13.0.0 and Great
Expectations 1.25.0~\cite{gx_core}. Parameters of library functions not given in the text are at the defaults of
these versions.

\paragraph{Samples} Rows of the EDR cumulative index with Mercury as target are grouped by stratum; a numeric
stratum column is cut into bins that are closed on the left (the last one also on the right), and rows with no
value in a stratum column are left out. The key of a stratum is the text of its parts joined by
``\texttt{\ |\ }'' (space, vertical bar, space), in the order of the strata given below; a part is
\textit{column}\texttt{=}\textit{value} for a column taken as it is, and
\textit{column}\texttt{=[}\textit{a}\texttt{,}\textit{b}\texttt{)} for a bin, with the edges printed in Python's
\texttt{\%g} format and \texttt{]} closing the last bin; a column name has every character other than a letter, a
digit or the underscore replaced by an underscore, and the colon by two underscores
(\texttt{MESS:COMP12\_8} becomes \texttt{MESS\_\_COMP12\_8}). The strata are taken in sorted order of their keys. In
each stratum, the rows are listed in index order and drawn with Python's \texttt{random.Random} seeded with the text
``\textit{seed}\texttt{|}\textit{key}'', \textit{seed} being the integer of the sample, by
\texttt{sample}(rows, $\min(k, n)$) for $k$ asked and $n$ rows. The strata are: M1, \texttt{INSTRUMENT\_ID},
\texttt{MESS:COMP12\_8}, \texttt{MESS:WVLRATIO} in $[0, 1)$, $[1, 33]$ and \texttt{INCIDENCE\_ANGLE} in
$[-100, 0)$, $[0, 60)$, $[60, 90)$, $[90, 180]$ degrees; M2, sub-phase, scene class of the index and
\texttt{INSTRUMENT\_ID}; M3, scene class of the index and \texttt{INSTRUMENT\_ID}, within sub-phase S5; M4, rows
with \texttt{MESS:SUBFRAME}~$=1$, official phase and \texttt{INSTRUMENT\_ID}. The seeds are in
Table~\ref{tab:fixedmodel}. The images of M4 and those of M3 with an I/F product are listed in the image index of
M\_lite~\cite{sanchezleon2026mlite}. All CDR products are those of volume MSGRMDS\_2001 (data set
\path{MESS-E/V/H-MDIS-4-CDR-CALDATA-V1.0}); the version of each product is in its label.

\paragraph{Rows for the saturation check} The EDR products read for the check of the saturation flag
(Section~\ref{sec:res-archive}), besides those of the samples, are chosen from the whole EDR index without a seed:
every row with byte~2 of \texttt{DATA\_QUALITY\_ID} set and \texttt{SATURATED\_PIXEL\_COUNT} of five or less (at most
50, evenly spaced in index order); up to 20 rows with byte~2 not set and a count above five, evenly spaced; for each
camera and value of \texttt{MESS:COMP12\_8}, the 3 rows with byte~2 set and the smallest counts above five; and, for
each row of the first group, the 3 nearest rows in index order with byte~2 not set, a count of zero, the same
camera and the same \texttt{MESS:COMP12\_8}. A row is chosen at most once, and the cap applies only when a group
has more rows; the rows that are also in a sample are counted with that sample in Table~S1 of the supplementary
material, and the others as ``other''.

\paragraph{Scene classes} From the label, the first rule that applies gives the class: subframe if
\texttt{MESS:SUBFRAME} $\ne 0$; other target if the target is not Mercury; if all four corners lie on the
surface, grazing light when the incidence at the centre is at least the cut, otherwise lit surface; whole disk if
the centre is on the planet and the footprint $2\rho\tan(\mathrm{FOV}/2)$ at slant distance $\rho$ exceeds
4878.8~km (FOV $1.5^\circ$ for the NAC, $10.5^\circ$ for the WAC); limb if any corner or the centre is on the
planet; otherwise no planet in the frame. The index version uses the same order without the corners: subframe,
other target, no centre geometry (no centre latitude), whole disk, grazing light, lit surface.

\paragraph{8-bit inputs} A rule with range $[a, b]$ maps a value $x$ to $\mathrm{round}(255\,
\mathrm{clip}((x - a)/(b - a), 0, 1))$, with non-finite results set to 0 and every pixel set to 0 when $b \le a$.
The masked min--max takes $a$ and $b$ from the valid pixels; the unmasked min--max and the unmasked 1--99 from every
finite value of the product, the special values included; the masked 1--99 from the 1st and 99th percentiles of the
valid pixels. Percentiles are those of NumPy (linear interpolation). In the two masked encodings a masked pixel is a
symbol of its own (257 symbols). The ISIS default takes $a$ and $b$ from the 0.5th and 99.5th percentiles of the
pixels that are not special values in the CDR, sets the special values to 0 and the high saturation values
(\texttt{CORE\_HIGH\_INSTR\_SATURATION}, \texttt{CORE\_HIGH\_REPR\_SATURATION}) to 255; ISIS takes these
percentiles from a histogram of the cube, and we take them exactly.

\paragraph{Tables and window features} A decision table predicts the most common training state of each symbol or
bin; a bin with no training pixel gets the most common state of the training set, and ties go to the lowest state
code (lit, unlit, space). The 1,024 bins of the physical value have equal pixel counts on the training pixels,
cut only between distinct values; a value that holds more than 1/1024 of the pixels gets a bin of its own. The
bound of the physical value in Table~\ref{tab:learn} is Equation~(\ref{eq:bayes}) applied to the same kind of bins,
computed on all the pixels of the table. Window
statistics count only windows that lie wholly on valid pixels inside the image (zero padding, then a count of the
valid pixels of the window); the standard deviation is that of the population (divisor $n$). For the trees, the
statistics of other windows are missing values, which the trees take natively.

\paragraph{Pixels, folds and seeds of the trained models} From each image, up to \LearnPixels{} pixels in the three
states are drawn without replacement with NumPy's \texttt{default\_rng} seeded with 20261209 and the CRC-32 of the
product identifier; the images, sorted by identifier, are permuted with \texttt{default\_rng} seeded with 20261209
and the model seed $s$, and the $j$-th image of the permutation goes to fold $j \bmod 5$. Tables and trees use
$s = 0, 1, 2$, the trees with \texttt{random\_state}~$=s$.

\paragraph{Pooling and intervals} The pooled counts are the sums $\sum_i n_i(s, v)$ over the images of a set, and
Equations~\eqref{eq:bayes}, \eqref{eq:info} and~\eqref{eq:pool} are applied to them. Intervals resample the images
with replacement 1,000 times (NumPy \texttt{default\_rng}, seed 20261207), recompute the pooled error each time and
take the 2.5 and 97.5 percentiles. The filtered sets keep the images of M\_lite whose EDR, in the scene catalogue of
the index, has \texttt{MESS:SUBFRAME}~$=0$ or no value, a scene class of lit surface or grazing light (lit surface
only for the second set), and no saturated pixel in \texttt{SATURATED\_PIXEL\_COUNT}.

\paragraph{Kernels} The kernel sets are listed file by file, in the order of loading, in Table~\supref{tab:kernelsets}{S2}
of the supplementary material.

\section*{Data availability}
The MDIS EDR, CDR and DDR products, their indices, the SPICE kernels and the USGS elevation model are public in the
Planetary Data System (PDS Imaging Node and NAIF)~\cite{mdis_edr_ds,mdis_cdr_ds,mdis_ddr_ds,naif_messsp1000,mdis_dem_ds}. M\_lite~1.0.0, with the logs of its build and of its
comparison with the original products, is published on Zenodo under CC~BY~4.0~\cite{sanchezleon2026mlite}. Its
image index lists the images of M4 and those of M3 with an I/F product; M1 and M2 can be drawn again, with the
strata, seeds and procedure of~\ref{app:repro}, from the public EDR index.
The register of the two interface specifications (Table~\supref{tab:specmatrix}{S1} of the supplementary material) is
supplied with the supplementary material as two CSV files: one row per sentence, and one row per item for which a
predicate fails.
The code used in this study is not publicly available, as it is part of the authors' research software and
shares components with work that is still in progress. The paper gives every step needed to reproduce the
results: the predicates and the model (Sections~\ref{sec:predicates} and~\ref{sec:model}), the algorithms, equations, parameters and random
seeds of every step (Section~\ref{sec:data} and~\ref{app:repro}), the fixed values (\ref{app:fixed}), and the
camera model, the geometry algorithms and the kernel sets (supplementary material).

\section*{Declaration of competing interest}
The authors declare that they have no known competing financial interests or personal relationships that could
have appeared to influence the work reported in this paper.

\section*{CRediT authorship contribution statement}
\textbf{Christian Sanchez-Leon:} Conceptualization, Data curation, Formal analysis, Investigation, Methodology,
Project administration, Resources, Software, Validation, Visualization, Writing -- original draft, Writing --
review \& editing. \textbf{Dongming Chen:} Supervision, Funding acquisition, Writing -- review \& editing.

\section*{Declaration of generative AI and AI-assisted technologies in the manuscript preparation process}
During the preparation of this work the authors used Claude (Anthropic) in order to improve language and
readability and to assist with the analysis code. After using this tool, the authors reviewed and edited the content as needed and take full
responsibility for the content of the published article.

\section*{Acknowledgements}
Funding: This work was supported by the Key Technologies R\&D Program of Liaoning Province [grant number
2024JH2/102400072] and the Fundamental Research Funds for the Central Universities [grant number N25BSS062].
The funders had no role in the study design, data collection and analysis, writing of the article or the decision
to submit it.

\bibliographystyle{elsarticle-num}
\bibliography{references}

\clearpage


\section*{Supplementary material}

# Supplementary material to “Specification Conformance and Context Dependence of Pixel Values in the MESSENGER MDIS Image Archive”

## S1 The interface specifications as a verification matrix

The sentences of the two interface specifications of MDIS that could state a rule about the products or their labels, grouped by family as in the table of families of the paper, with the document, the section and the page of the PDF, and the result. The documents are the copies in the archive volumes: the EDR SIS V2T (volume MSGRMDS_1001) and the CDR/RDR SIS 1.2.21 (volume MSGRMDS_2001); version 1.2.23 (volume MSGRMDS_3001) is cited only where 1.2.21 says nothing. The same register, one row per sentence with its status, class and counts, is supplied as a CSV file (Table_S1_register.csv) with this supplementary material, and the items for which a predicate fails, one row per item with the value that was tested, as a second one (Table_S1_failing_items.csv).

Table S1: Verification matrix: the sentences of the EDR SIS V2T and the CDR/RDR SIS 1.2.21 (1.2.23 where 1.2.21 is silent) that could state a rule about the products or their labels, with their section, the page of the PDF, and the result. h/n: the predicate holds for h of the n items tested, followed by what an item is and where the items come from. A predicate that fails on at least one item is marked by class: * violation, † ambiguity of the specification, ‡ convention of the labels (Table 6 of the paper); the sentences of the IF and IU paragraph of the paper are one finding. An item of an image drawn in two samples counts in each of them, so the counts per sample can add up to more than n; other: items in none of M1–M4, which are the rows selected for the saturation check (Appendix B of the paper) or, for the bandpass and 12-to-8-bit tables, calibration files of the volume.

| Family | Sentence | Source | Result |
| --- | --- | --- | --- |
| F1 | A DDR has 5 bands of 32-bit reals: latitude, longitude, incidence, emission and phase, with the band names of Table 3-9 | CDR SIS 1.2.21, 2.4.2; 3.3.6.2; Table 3-9, p. 29, 53, 55 | 272 / 272 DDR label (M3 252, M4 20) |
| F1 | A CDR name is pcrnnnnnnnnnf_tt_v with p = C and tt = RA, IF or IU; IU only for the WAC | CDR SIS 1.2.21, 3.3.5.1, p. 48 | 694,232 / 694,232 row of the CDR index (whole index) |
| F1 | A CDR is one image of 32-bit PC_REAL or IEEE_REAL | CDR SIS 1.2.21, 3.3.5.2, p. 49 | 1,167 / 1,167 CDR label (M1 220, M2 336, M3 582, M4 40) |

| Family | Sentence | Source | Result |
|---|---|---|---|
| F1 | Lines and samples are 1024 / (MESS:FPU_BIN x MESS:PIXELBIN) | CDR SIS 1.2.21, 3.3.5.2; 3.3.6.2, p. 49, 53 | 2,132 / 2,132 EDR, CDR and DDR label (M1 316, M2 486, M3 1,074, M4 80, other 192) |
| F1 | A DDR name has product type D and data type DE | CDR SIS 1.2.21, 3.3.6.1, p. 52 | 320,598 / 320,598 row of the DDR index (whole index) |
| F1 | ^IMAGE gives the record where the image starts; RECORD_BYTES and FILE_RECORDS give the file size | CDR SIS 1.2.21, App. B, ^IMAGE, p. 92 | 2,132 / 2,132 product file with its label (M1 316, M2 486, M3 1,074, M4 80, other 192) |
| F1 | In MDIS CDRs the offset is zero and the scaling factor is unity | CDR SIS 1.2.21, App. B, OFFSET; SCALING_FACTOR, p. 103, 104 | 1,167 / 1,167 CDR label (M1 220, M2 336, M3 582, M4 40) |
| F1 | PDS_VERSION_ID is PDS3 | CDR SIS 1.2.21, App. B, PDS_VERSION_ID; EDR 5.3, p. 92 | 2,132 / 2,132 EDR, CDR and DDR label (M1 316, M2 486, M3 1,074, M4 80, other 192) |
| F1 | PRODUCT_ID is unique within its data set | CDR SIS 1.2.21, App. B, PRODUCT_ID; EDR 5.3, p. 94 | 1,305,838 / 1,305,838 row of the EDR, CDR and DDR indices (whole index) |
| F1 | DDR version 2 was made only for WAC G-filter images used in multispectral products | CDR SIS 1.2.23, 2.4.2, p. 29 | 39,086 / 39,086 version 2 row of the DDR index (whole index) |
| F1 | There is one EDR product per MDIS image | EDR SIS V2T, 4.2, p. 7 | 291,008 / 291,008 image in the EDR index (whole index) |
| F1 | File names are within the 36.3 rule; EDR names are 13.3, CDR and DDR names 18.3 | EDR SIS V2T, 5.1.4; CDR 3.3.5.1, 3.3.6.1, p. 16 | 985,240 / 985,240 row of the EDR and CDR indices (whole index) |
| F1 | The MET in the file name is the last second of the exposure | EDR SIS V2T, 5.1.4; CDR 3.3.5.1, p. 16 | 693 / 693 EDR label (M1 96, M2 150, M3 240, M4 20, other 192) |
| F1 | An EDR name is xcr#########f: E, camera W or N, clock partition minus 1, MET, and filter letter A to L or U for the WAC, M for the NAC | EDR SIS V2T, 5.1.4, p. 16 | 291,008 / 291,008 row of the EDR index (whole index) |

| Family | Sentence | Source | Result |
| --- | --- | --- | --- |
| F1 | The bandpass of each WAC filter and of the NAC is in CALIB/SUPPORT/MDISBPWa.TAB, a = A through M | EDR SIS V2T, 5.1.6, CALIB directory, p. 24 | 11 / 13* bandpass table A to M (INDEX/MD5.TAB of the EDR volume) (other 13) |
| F1 | In PRODUCT_ID the filter letter is A to L for the WAC and M for the NAC (the file name also allows U) | EDR SIS V2T, 5.3, PRODUCT_ID, p. 27 | 291,008 / 291,008 row of the EDR index (whole index) |
| F2 | SOLAR_DISTANCE is the distance of the target centre from the Sun in km; 1 AU is 149597870.691 km | CDR SIS 1.2.21, 2.5.2.1.2, p. 36 | 1,825 / 1,825 EDR and CDR label (target Mercury) (M1 316, M2 486, M3 822, M4 60, other 157) |
| F2 | The geometry in the label is computed at the mid-point time of the observation | CDR SIS 1.2.21, 2.6.3; EDR 4.4.2, p. 41 | 473 / 473 CDR label (M1 94, M2 150, M3 234) |
| F2 | The geometry of the labels uses a sphere of 2440 km radius, and of 2439.4 km in the end-of-mission products | CDR SIS 1.2.21, 2.6.3, p. 41 | 1,825 / 1,825 EDR and CDR label (M1 316, M2 486, M3 822, M4 60, other 157) |
| F2 | The celestial coordinate system and the inertial frame are J2000 | EDR SIS V2T, 4.4.2; CDR 2.6.3, p. 13, 14 | not testable: no keyword names the frame; that RA and DEC of the labels are J2000 is what the predicate on the epoch of the pointing measures (label against the J2000 ray of SPICE, within 1 $\mu$rad) |
| F2 | Longitudes range from 0 to 360 degrees east, latitudes from -90 to 90, azimuths and local hour angle from 0 to 360 | EDR SIS V2T, 4.4.2; CDR 2.6.3, p. 14 | 1,826 / 1,826 EDR and CDR label (M1 316, M2 486, M3 822, M4 60, other 158) |
| F2 | Distances are in km, speeds in km/s and angles in degrees | EDR SIS V2T, 4.4.2; CDR 2.6.3, p. 14 | 1,860 / 1,860 EDR and CDR label (M1 316, M2 486, M3 822, M4 60, other 192) |
| F2 | Incidence and emission angles at the intercept point lie between 0 and 90 degrees | EDR SIS V2T, 5.3, INCIDENCE_ANGLE; EMISSION_ANGLE, p. 47 | 1,003 / 1,117* EDR and CDR label (M1 238, M2 314, M3 542, M4 3, other 26) |

| Family | Sentence | Source | Result |
|---|---|---|---|
| F2 | SMEAR_MAGNITUDE is in pixels | EDR SIS V2T, 5.3, SMEAR_MAGNITUDE, p. 45 | 1,117 / 1,117 EDR and CDR label (M1 238, M2 314, M3 542, M4 3, other 26) |
| F2 | TWIST_ANGLE = (180 - CELESTIAL_NORTH_CLOCK_ANGLE) mod 360 | EDR SIS V2T, 5.3, TWIST_ANGLE, p. 44 | not run |
| F3 | Every keyword of Tables 3-8 and 3-9 takes one of its listed values (integer ranges, closed lists, N/A) | CDR SIS 1.2.21, Table 3-8; Table 3-9, p. 50-52, 53-55 | 1,439 / 1,439 CDR and DDR label (M1 220, M2 336, M3 834, M4 60) |
| F3 | OBSERVATION_ID, MESS:IMG_ID_LSB, MESS:IMG_ID_MSB and MESS:PIV_POS_MOTOR are N/A up to Mercury flyby 2; MESS:PIV_GOAL is N/A after it | EDR SIS V2T, 4.3.5; CDR 3.3.5.3, p. 9 | 1,660 / 1,860[‡] EDR and CDR label (M1 316, M2 486, M3 822, M4 60, other 192) |
| F3 | MESS:COMP12_8 is 0 for 12-bit images and 1 for 8-bit images | EDR SIS V2T, 5.3, MESS:COMP12_8, p. 35 | 297 / 297 8-bit EDR product (M1 48, M2 78, M3 161, other 10) |
| F3 | MESS:EXPOSURE is the exposure time in milliseconds (equal to EXPOSURE_DURATION) | EDR SIS V2T, 5.3, MESS:EXPOSURE; CDR App. B, p. 35 | 1,860 / 1,860 EDR and CDR label (M1 316, M2 486, M3 822, M4 60, other 192) |
| F3 | MESS:FW_GOAL is the position of Table 2 for FILTER_NUMBER, and MESS:FW_POS is within 500 counts of it when the wheel is in position | EDR SIS V2T, 5.3, Table 2; MESS:FW_POS, p. 26, 27, 34 | 1,054 / 1,054 WAC EDR and CDR label (M1 174, M2 252, M3 462, M4 60, other 110) |
| F3 | MESS:IMAGER is 0 for the WAC and 1 for the NAC | EDR SIS V2T, 5.3, MESS:IMAGER, p. 35 | 1,860 / 1,860 EDR and CDR label (M1 316, M2 486, M3 822, M4 60, other 192) |
| F3 | MESS:IMG_ID_LSB, MESS:IMG_ID_MSB and MESS:PIV_POS_MOTOR are N/A before 2009-08-18; MESS:PIV_GOAL is N/A after it | EDR SIS V2T, 5.3, MESS:IMG_ID_LSB; MESS:PIV_POS_MOTOR; MESS:PIV_GOAL; CDR App. B, p. 32, 33 | 1,860 / 1,860 EDR and CDR label (M1 316, M2 486, M3 822, M4 60, other 192) |
| F3 | FILTER_NAME, FILTER_NUMBER and FILTER_TEMPERATURE are N/A for the NAC, OPTICS_TEMPERATURE for the WAC, and MESS:EC_FACTOR for the NAC | EDR SIS V2T, 5.3, FILTER_NAME; FILTER_NUMBER; FILTER_TEMPERATURE; OPTICS_TEMPERATURE; CDR Table 3-8, p. 30-32 | 1,054 / 1,860[‡] EDR and CDR label (M1 316, M2 486, M3 822, M4 60, other 192) |

| Family | Sentence | Source | Result |
|---|---|---|---|
| F3 | Orbit 1 starts at 2011-03-18 06:50:12 and the number increments at each apoapsis | EDR SIS V2T, 5.3, ORBIT_NUMBER, p. 30 | 1,827 / 1,860* EDR and CDR label (M1 316, M2 486, M3 822, M4 60, other 192) |
| F3 | The four temperatures are linear in the raw counts MESS:CCD_TEMP, MESS:CAM_T1 and MESS:CAM_T2, with coefficients per camera | EDR SIS V2T, 5.3, DETECTOR_, FOCAL_PLANE_, FILTER_, OPTICS_TEMPERATURE, p. 31, 32 | 1,860 / 1,860 EDR and CDR label (M1 316, M2 486, M3 822, M4 60, other 192) |
| F4 | The 12-to-8-bit tables 1 and 4 saturate at a DN of 3000 | EDR SIS V2T, 5.3, MESS:COMP_ALG, p. 36 | 1 / 2* 12-to-8-bit table 1 and 4 (CALIB/SUPPORT/MDISLUTFWD_0) (other 2) |
| F4 | Byte 0 is 1 for a test pattern (MESS:SOURCE 1 or 2) and 0 for the CCD | EDR SIS V2T, 5.3, DATA_QUALITY_ID byte 0, p. 26 | 693 / 693 EDR label (M1 96, M2 150, M3 240, M4 20, other 192) |
| F4 | Byte 1 is 1 when MESS:EXPOSURE is 0 ms (cruise) or at most 2 ms (orbit) | EDR SIS V2T, 5.3, DATA_QUALITY_ID byte 1, p. 26 | 663 / 693* EDR label (M1 96, M2 150, M3 240, M4 20, other 192) |
| F4 | Byte 2 of DATA_QUALITY_ID is set when more than 5 pixels exceed the onset of saturation (about 3400 DN NAC, 3600 DN WAC) and not set when fewer than 5 | EDR SIS V2T, 5.3, DATA_QUALITY_ID byte 2, p. 26 | 692 / 692 EDR product (8-bit products through the inverse 12-to-8 table) (M1 96, M2 149, M3 240, M4 20, other 192) |
| F4 | Byte 3 is 1 when MESS:PIV_PV is 0 | EDR SIS V2T, 5.3, DATA_QUALITY_ID byte 3, p. 26 | 693 / 693 EDR label (M1 96, M2 150, M3 240, M4 20, other 192) |
| F4 | Byte 4 (WAC only) is 1 when the filter wheel is not in position | EDR SIS V2T, 5.3, DATA_QUALITY_ID byte 4; CDR App. B, p. 26 | 693 / 693 EDR label (M1 96, M2 150, M3 240, M4 20, other 192) |
| F4 | Byte 5 is 1 when MESS:ATT_FLAG is 0 to 3 and 0 when it is 5 to 7 (4 is not a legal value) | EDR SIS V2T, 5.3, DATA_QUALITY_ID byte 5, p. 27 | 693 / 693 EDR label (M1 96, M2 150, M3 240, M4 20, other 192) |
| F4 | Byte 6 is 1 when MESS:CCD_TEMP is outside 1005 to 1130 | EDR SIS V2T, 5.3, DATA_QUALITY_ID byte 6, p. 27 | 693 / 693 EDR label (M1 96, M2 150, M3 240, M4 20, other 192) |
| F4 | Byte 7 is 1 when some pixels are 0 (missing data); 0 cannot be a valid data value | EDR SIS V2T, 5.3, DATA_QUALITY_ID byte 7, p. 27 | 693 / 693 EDR label (M1 96, M2 150, M3 240, M4 20, other 192) |

| Family | Sentence | Source | Result |
| --- | --- | --- | --- |
| F4 | SATURATED_PIXEL_COUNT counts the pixels beyond the linear range, about 3600 DN (WAC) and 3400 DN (NAC) | EDR SIS V2T, 5.3, SATURATED_PIXEL_COUNT; CDR App. B, p. 48 | 639 / 693[†] EDR product read for the saturation check (M1 96, M2 150, M3 240, M4 20, other 192) |
| F4 | Automatic exposures are always shorter than 1 s; exposure times run from 1 ms to about 10 s | EDR SIS V2T, App. B, exposure control; Table 4, p. 57, 58, 60 | 693 / 693 EDR label (M1 96, M2 150, M3 240, M4 20, other 192) |
| F5 | In the CDR, the pixels under the dark mask are replaced by CORE_NULL | CDR SIS 1.2.21, 2.5.2.1.3, p. 36 | 1,147 / 1,147 CDR product (M1 220, M2 336, M3 582, M4 20) |
| F5 | In the CDR, DARK_STRIP_MEAN is the mean calibrated value under the dark mask | CDR SIS 1.2.21, 2.5.2.1.3, p. 36 | not testable: the pixels under the mask are replaced by CORE_NULL in the CDR, so the calibrated values that DARK_STRIP_MEAN averages are not in the product |
| F5 | In the CDR, saturated pixels are replaced by CORE_HIGH_INSTR_SATURATION | CDR SIS 1.2.21, 2.5.2.1.3, p. 36 | 1,144 / 1,167[*] CDR product of an EDR read for the saturation check (M1 220, M2 336, M3 582, M4 40) |
| F5 | In the CDR, CORE_NULL marks the pixel locations outside the downlinked subframes | CDR SIS 1.2.21, App. B, CORE_NULL, p. 104 | 0 / 40[*] CDR product of an EDR with subframe fill (M1 8, M2 12, M4 20) |
| F5 | CORE_LOW_INSTR_SATURATION comes only from EDR pixels with the value 0 | CDR SIS 1.2.21, App. B, CORE_LOW_INSTR_SATURATION, p. 104 | 1,167 / 1,167 CDR product with its EDR (M1 220, M2 336, M3 582, M4 40) |
| F5 | The representation saturation values are not expected in MDIS CDRs | CDR SIS 1.2.21, App. B, CORE_LOW_REPR_SATURATION; CORE_HIGH_REPR_SATURATION, p. 104 | 1,147 / 1,147 CDR product (M1 220, M2 336, M3 582, M4 20) |
| F5 | Without binning the dark strip is 4 columns wide and the exposed part is at most 1020 x 1024 | EDR SIS V2T, 4.3.5, p. 12 | 713 / 713 unbinned CDR product (M1 130, M2 226, M3 348, M4 20) |

| Family | Sentence | Source | Result |
|---|---|---|---|
| F5 | In an EDR with subframes, the value outside the subframes and the dark strip is zero | EDR SIS V2T, 4.3.5, p. 12 | 30 / 30 EDR product with MESS:SUBFRAME not 0 (M1 4, M2 6, M4 20) |
| F5 | On-chip binning reduces a full image from 1024 x 1024 to 512 x 512 pixels | EDR SIS V2T, 5.3, MESS:FPU_BIN, p. 35 | 698 / 698 label of an image binned on the chip only (M1 120, M2 149, M3 395, other 34) |
| F5 | LINES = 0 means that no data were received | EDR SIS V2T, 5.3, LINES, p. 47 | nothing to test |
| F5 | MEAN is the arithmetic mean DN within the exposed area of the CCD | EDR SIS V2T, 5.3, MEAN, p. 48 | 493 / 493 EDR product (radiance pair) (M1 94, M2 150, M3 234, M4 20) |
| F5 | MISSING_PIXELS counts the pixels not downlinked within the subframe area, which have the value 0 | EDR SIS V2T, 5.3, MISSING_PIXELS, p. 48 | 471 / 471 EDR product without subframes (M1 92, M2 144, M3 240) |
| F5 | MINIMUM, MAXIMUM and STANDARD_DEVIATION are computed within the exposed area of the CCD (MINIMUM and STANDARD_DEVIATION tested; MAXIMUM is not recorded for the exposed area) | EDR SIS V2T, 5.3, MINIMUM; MAXIMUM; STANDARD_DEVIATION, p. 48 | 534 / 693* EDR product read for the saturation check (M1 96, M2 150, M3 240, M4 20, other 192) |
| F5 | The first four columns are downlinked as subframe 0, even for a full image | EDR SIS V2T, 5.3, MESS:SUBFRAME, p. 40 | 40 / 40 unbinned CDR product of an image with subframes (M1 8, M2 12, M4 20) |
| F6 | I/F is radiance divided by Correct(f,MET), and MESS:EC_FACTOR is Correct(f,MET): so IF = IU / MESS:EC_FACTOR | CDR SIS 1.2.21, 2.5.2.1.2, Eq. 2; Table 3-8; App. B, MESS:EC_FACTOR, p. 36, 50, 100 | 61 / 181* WAC image with IF and IU (M1 32, M2 36, M3 114) |
| F6 | The WAC IF divides the radiance by Correct(f,MET) (MESS:EC_FACTOR) before pi x (SOLAR_DISTANCE / 1 AU)^2 / F(f) | CDR SIS 1.2.21, 2.5.2.1.2, Eq. 2; App. B, MESS:EC_FACTOR, p. 36 | 112 / 232* WAC image with IF and RA (M1 47, M2 72, M3 114) |
| F6 | I/F = radiance x pi x (SOLAR_DISTANCE / 1 AU)^2 / F(f), with F(f) from Table 2-16, where Correct(f,MET) is unity: the WAC IU and the NAC IF | CDR SIS 1.2.21, 2.5.2.1.2, Eq. 2; Table 2-16, p. 36, 37 | 302 / 422* image with IU and RA (WAC) or IF and RA (NAC) (M1 79, M2 114, M3 234) |
| F6 | For the WAC, IF and IU of one image differ by one factor, Correct(f,MET), given as MESS:EC_FACTOR (tested as IF = IU x MESS:EC_FACTOR) | CDR SIS 1.2.21, 2.5.2.1.2; Table 3-8, p. 36, 50 | 181 / 181 WAC image with IF and IU (M1 32, M2 36, M3 114) |

| Family | Sentence | Source | Result |
|---|---|---|---|
| F6 | For the NAC the empirical correction is unity and only IF is produced (no IU) | CDR SIS 1.2.21, 2.5.2.1.2, p. 36 | 156,081 / 156,081 NAC image in the CDR index (whole index) |
| F7 | Eq. 2 multiplies radiance by pi d^2 / F; step (c) of 2.5.2.3 divides it by (correction x pi x F x d^2) | CDR SIS 1.2.21, 2.5.2.1.2, Eq. 2 against 2.5.2.3 (c), p. 36, 37 | inconsistent |
| F7 | Byte 4 is set by two conditions in the EDR SIS and by three in the CDR SIS (MESS:FW_RV added) | CDR SIS 1.2.21, CDR App. B against EDR 5.3, byte 4, p. 93 | inconsistent |
| F7 | MESS:EXPOSURE is a time in seconds in Table 3-8 and in milliseconds in Appendix B and in the EDR SIS | CDR SIS 1.2.21, Table 3-8 against App. B, MESS:EXPOSURE (and EDR 5.3), p. 51, 110 | inconsistent |
| F7 | Filter F is 433 nm / 18 nm FWHM in the CDR example and 419 nm / 44 nm FWHM in the DDR example (Table 3-7: 433.2 / 18.1) | CDR SIS 1.2.21, 3.3.5.1 against 3.3.6.1, p. 49, 52 | inconsistent |
| F7 | CDRs are not geometrically corrected (2.4.1); a CDR is an image corrected for geometric and optical effects (3.3.5.2) | CDR SIS 1.2.21, 2.4.1 against 3.3.5.2, p. 29, 49 | inconsistent |
| F7 | The same keywords are N/A up to Mercury flyby 2 (3.3.5.3) or before 2009-08-18 (App. B); the two dates differ by ten months | CDR SIS 1.2.21, 3.3.5.3 against App. B (EDR: 4.3.5 against 5.3), p. 49, 50, 108, 109 | inconsistent |
| F7 | The calibrated CCD range, raw 1005 to 1130, gives -45.30 to -11.32 C (WAC) and -48.30 to -14.09 C (NAC) through the formulas of DETECTOR_TEMPERATURE, as stated (-45 to -11, -48 to -14) | EDR SIS V2T, 5.3 byte 6; CDR App. B byte 6, p. 27 | consistent |
| F7 | Both documents give the onset of saturation as about 3600 DN (WAC) and 3400 DN (NAC) | EDR SIS V2T, 5.3 byte 2 and SATURATED_PIXEL_COUNT; CDR App. B, p. 26, 48 | consistent |
| F7 | The NAC filter is 100 nm wide (optical design) and the NAC range is 725 to 775 nm (Table 4); the CDR SIS gives 52.55 nm (Table 2-16) | EDR SIS V2T, App. B, optical design against Table 4, p. 58, 60 | inconsistent |
| F7 | The NAC IFOV is 25 $\mu$rad in the text and 26 $\mu$rad in Table 4 | EDR SIS V2T, App. B, optical design against Table 4, p. 58, 60 | inconsistent |
| F7 | MESS:PIV_POS is in units of 180/2^15 deg (Table 1) and of 360/2^16 deg (5.3): the same unit | EDR SIS V2T, Table 1 against 5.3, MESS:PIV_POS, p. 20, 33 | consistent |
| F8 | CDR versions 1 to 5 improve the accuracy of the radiometric calibration | CDR SIS 1.2.21, 2.4.1, p. 29 | not testable: needs a radiometric reference; we only compare versions with each other |

| Family | Sentence | Source | Result |
|---|---|---|---|
| F8 | The geometry in the EDR labels should not be used for precision science | EDR SIS V2T, 5.1.3; App. A, p. 16, 51 | not a rule: advice to users; the paper measures how far the label geometry is from the final kernels |
| F8 | MESS:PIV_POS gives the pivot angle in units of 360/2^16 deg from nadir | EDR SIS V2T, 5.3, MESS:PIV_POS, p. 33 | not testable: the pivot C-kernel is made from this value (App. A, p. 52), so comparing them is circular; we have no independent pivot angle |
| F8 | Binned images are sampled from a part of the CCD offset by 8 unbinned pixels; the frames kernel accounts for it | EDR SIS V2T, App. B, pixel shift due to binning, p. 63 | not testable: needs a binned and an unbinned image of the same ground; our samples do not pair them |
| F8 | The dark columns follow the scene within 0.26 DN in row, exposure time and temperature | EDR SIS V2T, App. B, dark columns, p. 62 | not testable: needs dark frames and the ground calibration |
| F8 | Instrument specifications: 12 bits, TH7888A CCD of 1024 x 1024 and 14 um pixels, NAC 550 mm, WAC 78 mm, pivot stops at -185 and 55 deg, 1.1 deg/s, steps of 0.01 deg | EDR SIS V2T, App. B, p. 53-61 | not a rule: description of the instrument |
| F8 | EDR labels conform to PDS standards 3.7, CDR and DDR labels to 3.8 | EDR SIS V2T, 4.3.5; CDR 3.3.5.3, p. 8 | not testable: the labels carry only PDS3, not the minor version of the standards reference |

# S2 The geometry against SPICE

The paper uses SPICE geometry for the per-pixel context of M_lite. This section gives the camera model and the algorithms of that geometry, and the test of the label geometry of both levels against SPICE, one kernel at a time. The kernel sets are listed file by file in Table S2.

## S2.1 Method

The label geometry is recomputed with the SPICE toolkit [1] through SpiceyPy [2], using the MESSENGER kernels archived by NAIF [3]. For each image we compute, at the start and at the middle of the exposure, the right ascension and declination of the camera boresight, the intercept of the boresight and of the four image corners on the body, the sub-spacecraft point and the altitude. The geometry is observed geometry (light time and stellar aberration), as stated for the labels. Each value is then compared with the EDR and with the CDR label of the same image: the angle

between the two pointing directions, the distance between the two surface points in kilometres and in pixels of that image, and the altitude difference.

A kernel set is a fixed, ordered list of kernel files, written in the project configuration with the date each file was archived. The reference set (`final`) follows the final meta-kernel of the mission. Other sets add the reconstructed orbits of GSFC, the “smithed” attitude of USGS, or keep only what NAIF had archived by the date the flyby EDRs were created. To find which component explains a difference, we change one component at a time: the reference set plus one older kernel, loaded last so that it wins where it has data (a text kernel replaces the keys it defines; a CK or SPK wins only inside its coverage). Because a CK only acts inside its coverage, the tool records, for every image and epoch, which CK gave the attitude, and it describes every CK (segment types, number of intervals, covered time). Without this record a component that has no data at that instant would look like a component that changes nothing. A hypothesis that comes out of one round is written down, with its expected value, before the next round is run.

**Camera model** For a pixel centre at 1-based sample $s$ and line $l$ of an image with summing factor $k$ (2 for $2 \times 2$ binning, else 1), the detector coordinates are $s_d = (s - 0.5)\,k + 0.5$ and $l_d = (l - 0.5)\,k + 0.5$. With the instrument kernel coefficients of the camera or filter,

$$x = T_0^x + T_1^x(s_d - s_c) + T_2^x(l_d - l_c), \qquad y = T_0^y + T_1^y(s_d - s_c) + T_2^y(l_d - l_c), \tag{S1}$$

where $(s_c, l_c)$ is `CCD_CENTER` and $T^x$, $T^y$ are `TRANSX`, `TRANSY` (mm). The distortion polynomial maps the undistorted focal-plane point $(u, v)$ to the measured $(x, y)$: $x = \sum_{j=0}^{9} D_j^x\, t_j(u, v)$ and the same for $y$, with $t = (1, u, v, u^2, uv, v^2, u^3, u^2v, uv^2, v^3)$ and $D^x$, $D^y$ the `OD_T_X`, `OD_T_Y` coefficients. It is inverted by the fixed-point iteration $u \leftarrow u + (x - D^x \cdot t(u, v))$, $v \leftarrow v + (y - D^y \cdot t(u, v))$ from $(u, v) = (x, y)$ until the change is below $10^{-12}$ mm. The focal length is $f = \sum_i F_i\, T^i$ with the `FL_TEMP_COEFFS` $F_i$ and the focal plane temperature $T$ of the label (the nominal `FOCAL_LENGTH` if either is missing). The ray in the camera frame is $(u, v, f)/\|(u, v, f)\|$. For the WAC, keys that the filter code does not hold are read from the camera code. This follows the MDIS camera model of ISIS.

**Ray to the surface** Algorithm S1 gives the surface point of each ray. Every image is checked against SPICE `sincpt` and `ilumin` on the control point grid.

**Algorithm S1** Surface point of one ray (light time to the surface point). The body-fixed rotation is taken once, at $t_0$: in the few milliseconds between $t_0$ and the epoch of the surface point Mercury turns by less than $10^{-8}$ rad.

$\mathbf{d} \leftarrow M_{\mathrm{cam} \to \mathrm{J2000}}(t)\,\mathbf{r}$ ▷ camera attitude at the epoch $t$<br>
$\boldsymbol{\beta} \leftarrow \mathbf{v}_{\mathrm{sc}}/c; \quad \mathbf{d} \leftarrow \mathbf{d} - \boldsymbol{\beta} + (\mathbf{d} \cdot \boldsymbol{\beta})\,\mathbf{d};$ normalise ▷ remove stellar aberration, first order<br>
$\tau \leftarrow$ light time from the spacecraft to the centre of Mercury; $t_0 \leftarrow t - \tau$<br>
$R_{\mathrm{bf}} \leftarrow$ rotation J2000 $\to$ body-fixed at $t_0$<br>
**for** 3 iterations **do**<br>
$\quad \mathbf{c} \leftarrow \mathbf{c}_{\mathrm{M}}(t_0) + \mathbf{v}_{\mathrm{M}}\,((t - \tau) - t_0)$ ▷ centre of Mercury, linear in time<br>
$\quad \mathbf{o} \leftarrow R_{\mathrm{bf}}(\mathbf{p}_{\mathrm{sc}}(t) - \mathbf{c}); \quad \mathbf{u} \leftarrow R_{\mathrm{bf}}\mathbf{d}$<br>
$\quad b \leftarrow \mathbf{u} \cdot \mathbf{o}; \quad q \leftarrow \mathbf{o} \cdot \mathbf{o} - R^2; \quad \rho \leftarrow -b - \sqrt{b^2 - q}$ ▷ no hit if $b^2 < q$ or $\rho \leq 0$<br>
$\quad \mathbf{x} \leftarrow \mathbf{o} + \rho\,\mathbf{u}; \quad \tau \leftarrow \rho/c$<br>
**end for**<br>
latitude $= \arcsin(x_z/R)$, longitude $= \operatorname{atan2}(x_y, x_x) \bmod 360^\circ$; incidence, emission and phase from $\mathbf{x}/R$, the Sun direction and $-\mathbf{u}$

**Label conventions** The pointing of a label is the ray of the pixel given in `RA_DEC_REF_PIXEL`, which is $(N/2, N/2)$ for an image of $N$ pixels; the optical centre is at $((N+1)/2, (N+1)/2)$. The difference is half a pixel of the delivered image in each direction, an angle of $\mathrm{IFOV} \cdot (1024/N)/\sqrt{2}$. The CDR label geometry agrees with the apparent centre of Mercury (Section S2.2): the centre is taken at $t - \tau_c$, with $\tau_c$ the light time to the centre, and moved by the stellar aberration of the vector to it, $\Delta = \mathrm{stelab}(\mathbf{c} - \mathbf{p}_{\mathrm{sc}}, \mathbf{v}_{\mathrm{sc}}) - (\mathbf{c} - \mathbf{p}_{\mathrm{sc}})$; the sub-spacecraft point is the point of the sphere nearest to the spacecraft (as SPICE `SUBPT`). The light time to the surface point (SPICE `SUBPNT`) is shorter by about $R/c = 8.14$ ms.

**Along-track lag** Let $\mathbf{g}_0$ and $\mathbf{g}_1$ be our sub-spacecraft points at the start and in the middle of the exposure, $\Delta t$ the time between them, and $\mathbf{g}_L$ the point in the label, all as east and north offsets on the sphere. With $\hat{\mathbf{w}} = (\mathbf{g}_1 - \mathbf{g}_0)/\|\cdot\|$ and ground speed $w = \|\mathbf{g}_1 - \mathbf{g}_0\|/\Delta t$, the along-track offset is $a = (\mathbf{g}_L - \mathbf{g}_1) \cdot \hat{\mathbf{w}}$, the cross-track offset is the other component, and the lag is $a/w$.

**CK snapshots** Algorithm S2 finds the archived CK snapshot that reproduces an EDR label.

**Algorithm S2** Which archived CK snapshot reproduces an EDR label.

**for** each EDR label with acquisition date $t_a$ and creation date $t_c$ **do**
    **for** each snapshot $j$ with end date $e_j$ (two variants: frames kernel v231, and v220 with the 2011 constants) **do**
        $\theta_j \leftarrow$ angle between the ray of the reference pixel and the label RA/DEC, minimum over the variants
    **end for**
    matches $\leftarrow \{j : \theta_j \leq 2\ \mu\mathrm{rad}\}$; earliest match = min matches
    prediction: first $j$ with $t_a \leq e_j \leq t_c$; post hoc rule: first $j$ with $e_j \geq t_a$
**end for**

Table S2: The kernel sets, with their files in the order of loading (the kernel loaded last wins where two hold data for the same instant). Base: a set made of the base set with these files loaded after it. All files are in the SPICE archive of the mission [3], under `https://naif.jpl.nasa.gov/pub/naif/pds/data/mess-e_v_h-spice-6-v1.0/messsp_1000`.

| Set | Base | Files |
|---|---|---|
| `final` | – | `naif0011.tls`, `pck00010_msgr_v23.tpc`, `messenger_2548.tsc`, `msgr_dyn_v600.tf`, `msgr_v231.tf`, `msgr_mdis_v160.ti`, `msgr_040803_150430_150430_od431sc_2.bsp`, `msgr_mdis_sc040812_150430v1.bc`, `msgr_mdis_gm040819_150430v1.bc`, `msgr_mdis_sc050727_100302_sub_v1.bc` |
| `gsfc` | final | `msgr_110318_110714_recon_gsfc_1.bsp`, `msgr_110716_120430_recon_gsfc_1.bsp`, `msgr_120501_130430_recon_gsfc_1.bsp`, `msgr_130501_140430_recon_gsfc_1.bsp`, `msgr_140501_150429_recon_gsfc_1.bsp` |

| Set | Base | Files |
| --- | --- | --- |
| usgs | final | msgr_mdis_sc2011_usgs_v1.bc, msgr_mdis_sc2012_usgs_v1.bc, msgr_mdis_sc2013_usgs_v1.bc, msgr_mdis_sc2014_usgs_v1.bc, msgr_mdis_sc2011_wacg_usgs_v1.bc, msgr_mdis_sc2012_wacg_usgs_v1.bc, msgr_mdis_sc2013_wacg_usgs_v1.bc, msgr_mdis_sc2014_wacg_usgs_v1.bc, msgr_mdis_sc2015_wacg_usgs_v1.bc |
| era2011 | – | naif0009.tls, pck00009_msgr_v10.tpc, messenger_1147.tsc, msgr_dyn_v600.tf, msgr_v210.tf, msgr_mdis_v120.ti, msgr_de405_de423s.bsp, msgr_040803_110601_120401_od216sc.bsp, msgr_mdis_sc040812_110603v1.bc, msgr_mdis_gm040819_110603v1.bc, mdis_hdr_sc_080109_080115v1.bc |
| abl_fk210 | final | msgr_v210.tf |
| abl_fk220 | final | msgr_v220.tf |
| abl_ik120 | final | msgr_mdis_v120.ti |
| abl_ik140 | final | msgr_mdis_v140.ti |
| abl_pck09 | final | pck00009_msgr_v10.tpc |
| abl_sclk1147 | final | naif0009.tls, messenger_1147.tsc |
| abl_ck2011 | final | msgr_mdis_sc040812_110603v1.bc, msgr_mdis_gm040819_110603v1.bc, mdis_hdr_sc_080109_080115v1.bc |
| abl_spk2011 | final | msgr_de405_de423s.bsp, msgr_040803_110601_120401_od216sc.bsp |
| abl2_fk220_ck2011 | abl_ck2011 | msgr_v220.tf |
| edr_hyp | abl2_fk220_ck2011 | pck00009_msgr_v10.tpc, msgr_de405_de423s.bsp, msgr_040803_110601_120401_od216sc.bsp |
| final_full | – | naif0011.tls, pck00010_msgr_v23.tpc, messenger_2548.tsc, msgr_dyn_v600.tf, msgr_v231.tf, msgr_mdis_v160.ti, msgr_040803_150430_150430_od431sc_2.bsp, msgr_0801_v03.bc, msgr_1011_v02.bc, msgr_1103_v02.bc, msgr_1112_v02.bc, msgr_1206_v02.bc, msgr_1209_v03.bc, msgr_1210_v02.bc, msgr_1302_v02.bc, msgr_1306_v02.bc, msgr_1311_v02.bc, msgr_1409_v02.bc, msgr_mdis_sc040812_150430v1.bc, msgr_mdis_gm040819_150430v1.bc, msgr_mdis_sc050727_100302_sub_v1.bc |

| Set | Base | Files |
|---|---|---|
| final_s5 | – | naif0011.tls, pck00010_msgr_v23.tpc, messenger_2548.tsc, msgr_dyn_v600.tf, msgr_v231.tf, msgr_mdis_v160.ti, msgr_040803_150430_150430_od431sc_2.bsp, msgr_0801_v03.bc, msgr_1011_v02.bc, msgr_1103_v02.bc, msgr_1112_v02.bc, msgr_1206_v02.bc, msgr_1209_v03.bc, msgr_1210_v02.bc, msgr_1302_v02.bc, msgr_1306_v02.bc, msgr_1311_v02.bc, msgr_1312_v02.bc, msgr_1401_v02.bc, msgr_1402_v02.bc, msgr_1403_v02.bc, msgr_1404_v02.bc, msgr_1405_v02.bc, msgr_1406_v02.bc, msgr_1407_v02.bc, msgr_1408_v02.bc, msgr_1409_v02.bc, msgr_1410_v01.bc, msgr_1411_v01.bc, msgr_1412_v01.bc, msgr_1501_v01.bc, msgr_1502_v01.bc, msgr_1503_v01.bc, msgr_1504_v01.bc, msgr_mdis_sc040812_150430v1.bc, msgr_mdis_gm040819_150430v1.bc, msgr_mdis_sc050727_100302_sub_v1.bc |
| final_s5_lt | final_s5 | |
| final_s5_none | final_s5 | |
| edr_ck110922 | final_s5 | msgr_mdis_sc040812_110922v1.bc, msgr_mdis_gm040819_110921v1.bc |
| edr_hyp110922 | edr_ck110922 | msgr_v220.tf, pck00009_msgr_v10.tpc |
| edr_ck120522 | final_s5 | msgr_mdis_sc040812_120522v1.bc, msgr_mdis_gm040819_120520v1.bc |
| edr_hyp120522 | edr_ck120522 | msgr_v220.tf, pck00009_msgr_v10.tpc |
| edr_ck120919 | final_s5 | msgr_mdis_sc040812_120919v1.bc, msgr_mdis_gm040819_120924v1.bc |
| edr_hyp120919 | edr_ck120919 | msgr_v220.tf, pck00009_msgr_v10.tpc |
| edr_ck130318 | final_s5 | msgr_mdis_sc040812_130318v1.bc, msgr_mdis_gm040819_130425v1.bc |
| edr_hyp130318 | edr_ck130318 | msgr_v220.tf, pck00009_msgr_v10.tpc |
| edr_ck130918 | final_s5 | msgr_mdis_sc040812_130918v1.bc, msgr_mdis_gm040819_130918v1.bc |
| edr_hyp130918 | edr_ck130918 | msgr_v220.tf, pck00009_msgr_v10.tpc |
| edr_ck140420 | final_s5 | msgr_mdis_sc040812_140420v1.bc, msgr_mdis_gm040819_140420v1.bc |
| edr_hyp140420 | edr_ck140420 | msgr_v220.tf, pck00009_msgr_v10.tpc |
| edr_ck140921 | final_s5 | msgr_mdis_sc040812_140921v1.bc, msgr_mdis_gm040819_140921v1.bc |
| edr_hyp140921 | edr_ck140921 | msgr_v220.tf, pck00009_msgr_v10.tpc |

**Geolocation shift between levels** Let the camera have pixel angle IFOV and the image a summing factor $k$, so that a delivered pixel spans $k\,\mathrm{IFOV}$. A pointing difference $\theta$ moves the image centre on the ground by about $\theta\rho$ at slant distance $\rho$, while the pixel scale is $\rho\,k\,\mathrm{IFOV}$; in pixels the shift is

$$\Delta_{\mathrm{px}} = \frac{\theta\rho}{\rho\,k\,\mathrm{IFOV}} = \frac{\theta}{k\,\mathrm{IFOV}}, \tag{S2}$$

whatever the altitude. A change of the body-fixed frame moves a surface point by a distance that is almost constant in kilometres: a change $\Delta W$ of the prime meridian angle moves it by $R\,\Delta W \cos\varphi$ at latitude $\varphi$, and a change $\Delta R$ of the radius moves the intercept of a ray seen at emission angle $e$ by about $\Delta R \tan e$. In pixels these terms are divided by $\rho\,k\,\mathrm{IFOV}$ and grow as the altitude falls. A fixed convention of the producer, such as the reference pixel, adds a constant half pixel. With

$\theta$ the angle between the ray of the reference pixel and the pointing of the EDR label (so the half pixel is already removed), and $t$ the time in seconds from J2000, the predictors of the shift of the image centre are

$$
\begin{aligned}
&\hat{s}_{\text{point}} = \theta\rho, \qquad \hat{s}_{\text{fit}} = a\,\theta\rho + d, \\
&\hat{s}_{\text{phys}} = \sqrt{(\theta\rho)^2 + \left(R\,\tfrac{\pi}{180}\,|\Delta W_0 + \Delta\dot{W}\,t/86400|\cos\varphi\right)^2}, \qquad \hat{s}_{\text{phys},R} = \sqrt{\hat{s}_{\text{phys}}^2 + (\Delta R \tan e)^2},
\end{aligned}
\tag{S3}
$$

where $a$ and $d$ are fitted by least squares per camera on one half of the images, and $\Delta W_0$ (degrees), $\Delta\dot{W}$ (degrees per day) and $\Delta R$ are the differences of the constants `BODY199_PM` and `BODY199_RADII` between the planetary constants of the EDR labels (2011) and the final ones. The two physical predictors have no fitted parameter. The logs keep the size of the pointing difference but not its direction, so the terms are added in quadrature, as for independent directions; $\hat{s}_{\text{phys},R}$ is not computed for images seen at an emission of $85^\circ$ or more, where the sphere model of the term no longer holds. An image is in the fit half when the last byte of the SHA-256 of its product identifier is even, and in the check half otherwise; errors are given in pixels of the label scale on the check half. For two overlapping images with independent errors $e_1$ and $e_2$, a catalogue that matches detections within a radius $r$ keeps a duplicate with probability $P(|e_1 - e_2| > r)$; this model gives the size of $e$, and we do not estimate this probability here. The constants are read from the two planetary constants kernels: `pck00009_msgr_v10` (used by the EDR labels of 2011) gives `BODY199_PM` $= (329.5469, 6.1385025)$ and a radius of 2440.0 km, and `pck00010_msgr_v23` (final) gives $(329.5988, 6.1385108)$ and 2439.4 km. The model is fitted on the images of samples M1, M2 and M3 with a valid EDR-label comparison: 164 in the fit half and 161 in the check half.

## S2.2 Results

**The CDR label geometry follows the final kernels at a stated reference pixel** With the final kernels, the boresight differs from the CDR label by exact steps (Fig. S1): one, two or four times $\text{IFOV}/\sqrt{2}$ for images of 1024, 512 and 256 pixels, that is, half a pixel of the delivered image in both directions. The labels give their pointing for the pixel in `RA_DEC_REF_PIXEL`, which is $N/2$ for an image of $N$ pixels, while the optical centre is at $(N + 1)/2$. When we trace the ray of that pixel through the camera model, the median difference for the images in orbit drops to 0.1 $\mu$rad in the NAC (at most 0.1 $\mu$rad) and 0.1 $\mu$rad in the WAC. It does so only with the geometry at mid-exposure, which is also the predicate on the epoch of the pointing in Table S1. The convention is declared in every label, but it is easy to miss: a user who compares the label with the boresight sees a systematic offset that depends on the binning.

**One kernel at a time** Table S3 gives the same comparison for every kernel set, against the CDR and the EDR labels, on the images of M1 and M2. With the final kernels the CDR label is reproduced to the half pixel, and the alternative orbits give the same pointing. Loading one kernel of 2011 at a time, the frames kernels and the MDIS CK of 2011 move the pointing by several pixels; the instrument kernels, the planetary constants and the spacecraft clock of 2011 leave it at the value of the final set. The effects are not always separable: for the narrow-angle flyby images, the frames kernel `msgr_v220` and the MDIS CK of 2011 reproduce the EDR label together but neither does alone, so we report each component alone and the combinations that the tests needed, not a sum of separate effects. The order of loading decides only where two kernels hold data for the same instant, and there the kernel loaded last wins (Section S2.1); every set is an ordered list.

Fig. S2 shows the same comparison image by image. For the final set and most one-kernel sets the values form a few tight clusters, one per camera and binning, not a cloud; the archived CK

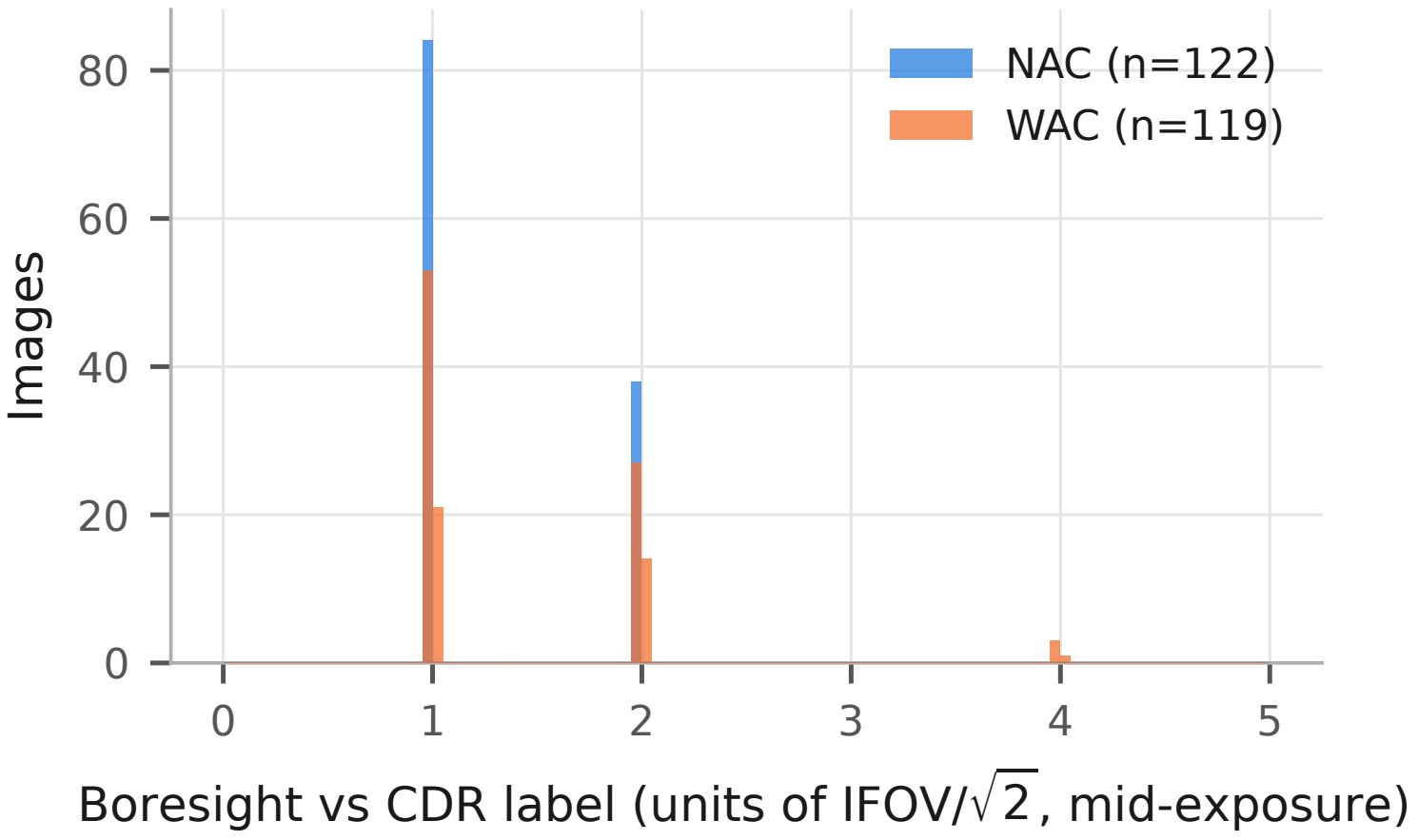


Figure S1: Boresight difference with the CDR label (final kernels with monthly CKs, `final_s5`; images of samples M1 and M2) in units of half a pixel in both directions: peaks at 1, 2 and 4 for images of 1024, 512 and 256 pixels. The ray of the label's reference pixel (RA_DEC_REF_PIXEL) removes the step.

snapshots spread over a wider range.

Table S4 gives the shift of the image centre on the surface and the difference of the spacecraft altitude. The planetary constants of 2011 do not change the pointing, but they move the image centre by several pixels away from the CDR label and towards the EDR label; they also change the altitude, because they use another radius of Mercury [4]. The geometry of a label is therefore the product of several kernels, each of which moves a different part of it.

**Spacecraft clock kernel of 2011** With the spacecraft clock kernel of 2011 the pointing stays at the value of the final set (largest difference $8 \times 10^{-5}$ arcsec), but the image centre moves more than 100 px from the CDR label in 17 of 93 images (Table S4), and 17 of these were taken after the last correlation record of that kernel (2 June 2011). Past that record the kernel extrapolates a single rate, while the final kernel holds what the clock did: the offset between the two grows in steps, not as a drift, and reaches 2.44 s by May 2012. Of the 8 engine burns of the period, 7 lie in an interval of the final kernel with a step (0.06–0.75 s); outside them, the final kernel has 0 steps of more than 0.01 s and 1 ppm over their interval. The spacecraft clock was driven by its less stable coarse oscillator whenever an engine burn was performed [5], for about a day around each orbit-correction manoeuvre, with a drift of typically tenths of a second over that time [6]. Attitude is looked up by clock ticks and position by ephemeris time, so the wrong time moves only the position: the shift of the sub-spacecraft point equals the ground speed times the time offset (median ratio 0.9997, $n = 52$).

**The EDR label follows the kernels of the day it was made** The pointing in the EDR labels is not the final one (Table S3). Changing one component at a time showed that, for the flyby images, the EDR label is reproduced by the MDIS CKs of 2011, the frames kernel `msgr_v220` and the planetary constants of 2011. NAIF archived cumulative snapshots of the MDIS CKs during the mission, so we repeated the test for each snapshot (Table S5). Of the 481 EDR labels of the samples, the rule written down before the run (the first snapshot that ends between acquisition and creation) applies to 130 and holds for 125. A simpler rule, seen only after the run and still to be tested on new images, says that the label matches the first snapshot that ends after the acquisition.

Table S3: Median angle ($\mu$rad) between the boresight computed with each kernel set and the one in the CDR or EDR label of the same image, at mid-exposure, images of samples M1 and M2; number of images in brackets (upper median, as in the logs). Sets of 2011 and the archived snapshots only cover the images acquired before the end of their kernels, hence the smaller counts. One pixel is 25.6 $\mu$rad (NAC) and 179 $\mu$rad (WAC). Sets with the same values are on one row; Table S2 lists the files of each set.

| | vs CDR label | | | | vs EDR label | | | |
|---|---|---|---|---|---|---|---|---|
| Set | NAC flyby | NAC orbit | WAC flyby | WAC orbit | NAC flyby | NAC orbit | WAC flyby | WAC orbit |
| *Final kernels and alternatives* | | | | | | | | |
| final, GSFC orbits | 18 (36) | 18 (67) | 127 (39) | 252 (66) | 581 (36) | 136 (68) | 338 (39) | 217 (67) |
| USGS attitude | 18 (36) | 36 (68) | 127 (39) | 252 (66) | 581 (36) | 143 (69) | 338 (39) | 230 (67) |
| *Kernels of 2011* | | | | | | | | |
| as archived in 2011 | 142 (36) | 276 (4) | 229 (39) | 332 (4) | 435 (36) | 444 (4) | 346 (39) | 379 (4) |
| CK 2011 + FK v220 + PCK, SPK 2011 | 559 (36) | 213 (4) | 514 (39) | 290 (4) | 18 (36) | 36 (4) | 127 (39) | 253 (4) |
| *Final set with one 2011 kernel loaded last* | | | | | | | | |
| FK v210 | 283 (36) | 283 (67) | 360 (39) | 379 (66) | 848 (36) | 398 (68) | 758 (39) | 387 (67) |
| FK v220 | 159 (36) | 159 (67) | 127 (39) | 252 (66) | 429 (36) | 81 (68) | 338 (39) | 217 (67) |
| IK v120, IK v140, PCK 09 | 18 (36) | 18 (67) | 127 (39) | 252 (66) | 581 (36) | 136 (68) | 338 (39) | 217 (67) |
| SCLK 1147 | 18 (36) | 18 (35) | 127 (39) | 253 (28) | 581 (36) | 135 (35) | 338 (39) | 259 (28) |
| CK 2011 | 404 (36) | 49 (4) | 514 (39) | 290 (4) | 171 (36) | 180 (4) | 127 (39) | 253 (4) |
| SPK 2011 | 18 (36) | 36 (4) | 127 (39) | 253 (4) | 581 (36) | 230 (4) | 338 (39) | 217 (4) |
| FK v220 + CK 2011 | 559 (36) | 213 (4) | 514 (39) | 290 (4) | 18 (36) | 36 (4) | 127 (39) | 253 (4) |
| *Archived MDIS CK snapshot (end date)* | | | | | | | | |
| 2011-09-22 | 404 (48) | 45 (8) | 514 (51) | 285 (11) | 171 (48) | 171 (8) | 127 (51) | 253 (11) |
| 2012-05-22 | 404 (48) | 58 (35) | 514 (51) | 222 (29) | 171 (48) | 171 (35) | 127 (51) | 253 (29) |
| 2012-09-19 | 404 (48) | 58 (38) | 514 (51) | 222 (34) | 171 (48) | 171 (38) | 127 (51) | 253 (34) |
| 2013-03-18 | 404 (48) | 61 (46) | 514 (51) | 221 (42) | 171 (48) | 171 (46) | 127 (51) | 252 (42) |
| 2013-09-18 | 18 (48) | 18 (50) | 127 (51) | 252 (50) | 581 (48) | 131 (50) | 338 (51) | 262 (50) |
| 2014-04-20 | 18 (48) | 31 (56) | 127 (51) | 252 (52) | 581 (48) | 131 (56) | 338 (51) | 253 (53) |
| 2014-09-21 | 18 (48) | 36 (69) | 127 (51) | 253 (62) | 581 (48) | 126 (70) | 338 (51) | 253 (63) |
| *Snapshot with the 2011 constants (end date)* | | | | | | | | |
| 2011-09-22 | 559 (48) | 209 (8) | 514 (51) | 285 (11) | 18 (48) | 18 (8) | 127 (51) | 253 (11) |
| 2012-05-22 | 559 (48) | 124 (35) | 514 (51) | 222 (29) | 18 (48) | 18 (35) | 127 (51) | 253 (29) |
| 2012-09-19 | 559 (48) | 124 (38) | 514 (51) | 222 (34) | 18 (48) | 18 (38) | 127 (51) | 253 (34) |
| 2013-03-18 | 559 (48) | 124 (46) | 514 (51) | 221 (42) | 18 (48) | 18 (46) | 127 (51) | 252 (42) |
| 2013-09-18 | 159 (48) | 159 (50) | 127 (51) | 252 (50) | 429 (48) | 39 (50) | 338 (51) | 262 (50) |
| 2014-04-20 | 159 (48) | 159 (56) | 127 (51) | 252 (52) | 429 (48) | 56 (56) | 338 (51) | 253 (53) |
| 2014-09-21 | 159 (48) | 159 (69) | 127 (51) | 253 (62) | 429 (48) | 76 (70) | 338 (51) | 253 (63) |
| *Final kernels with monthly CKs: light-time convention* | | | | | | | | |
| LT+S, LT, none | 18 (48) | 18 (74) | 127 (51) | 252 (68) | 581 (48) | 135 (75) | 338 (51) | 217 (69) |

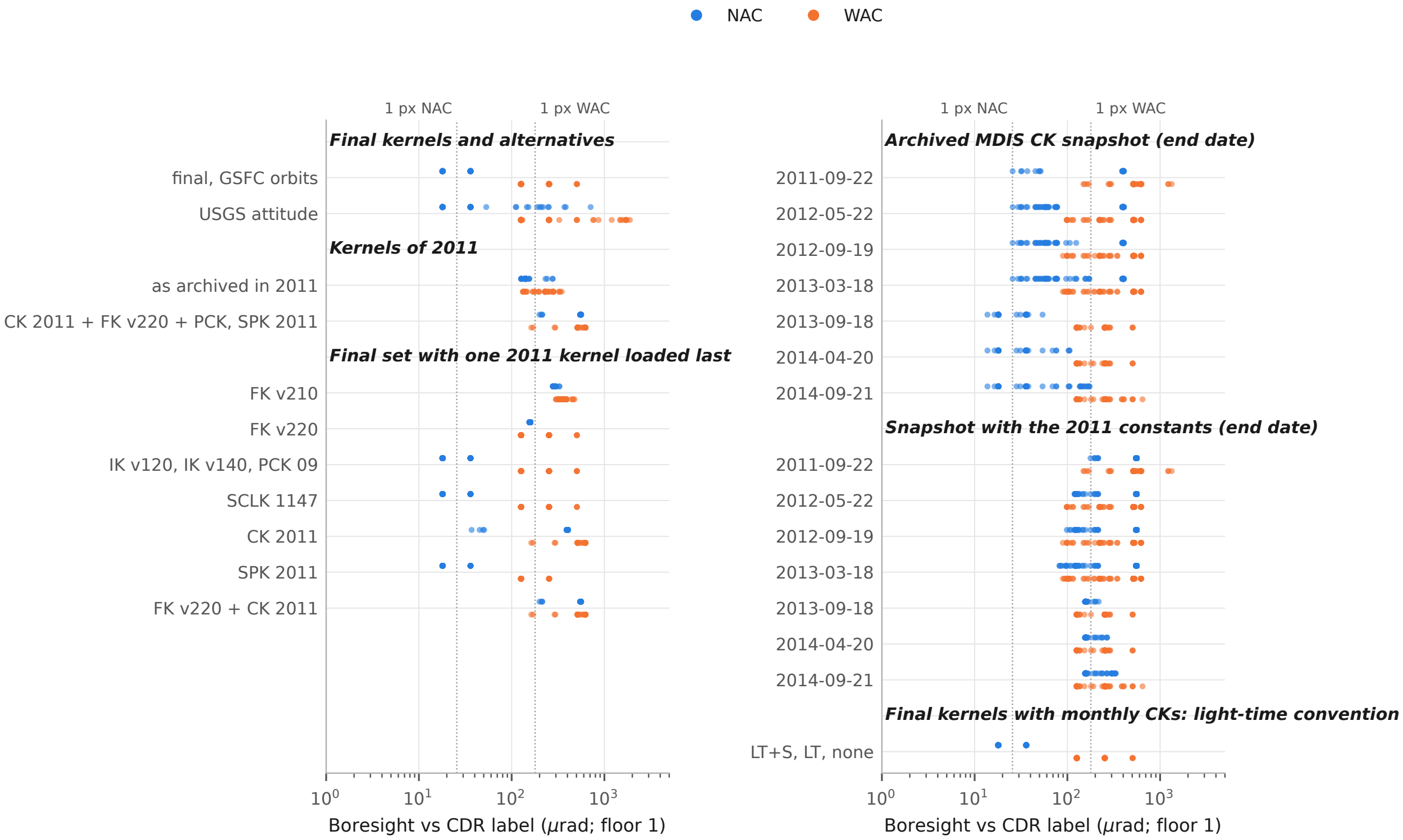


Figure S2: Boresight difference between SPICE and the CDR label, one dot per image and kernel set (mid-exposure). Sets that give the same value for every image are on one line. The final set reproduces the CDR label to a fraction of a pixel; each 2011 kernel swapped in alone shows which change moves the pointing.

Table S4: Image centre on the surface, SPICE with each kernel set against the CDR or EDR label of the same image (samples M1 and M2), at mid-exposure: median and 90th percentile of the shift in pixels (number of images in brackets), and median absolute difference of the spacecraft altitude in km.

| | vs CDR label | | | vs EDR label | | |
|---|---|---|---|---|---|---|
| Set | p50 px | p90 px | alt. km | p50 px | p90 px | alt. km |
| *Final kernels and alternatives* | | | | | | |
| final | 0.8 (142) | 3.8 | 0.24 | 16.1 (143) | 109.2 | 0.59 |
| GSFC orbits | 1.7 (142) | 11.1 | 0.24 | 16.6 (143) | 110.6 | 0.59 |
| USGS attitude | 1.4 (143) | 7.7 | 0.23 | 15.4 (144) | 109.2 | 0.59 |
| *Kernels of 2011* | | | | | | |
| as archived in 2011 | 4.0 (49) | 13.7 | 0.85 | 8.9 (48) | 27.8 | 0.36 |
| CK 2011 + FK v220 + PCK, SPK 2011 | 15.7 (48) | 37.8 | 0.85 | 0.8 (48) | 2.6 | 0.36 |
| *Final set with one 2011 kernel loaded last* | | | | | | |
| FK v210 | 5.3 (142) | 14.0 | 0.24 | 18.9 (143) | 109.7 | 0.59 |
| FK v220 | 2.0 (142) | 11.1 | 0.24 | 14.3 (143) | 106.0 | 0.59 |
| IK v120, IK v140 | 0.8 (142) | 3.8 | 0.24 | 16.1 (143) | 109.2 | 0.59 |
| PCK 09 | 8.6 (142) | 111.1 | 0.62 | 3.3 (143) | 36.4 | 0.11 |
| SCLK 1147 | 1.8 (93) | 358.2 | 0.42 | 22.5 (92) | 379.1 | 0.99 |
| CK 2011 | 5.3 (49) | 28.3 | 0.36 | 4.6 (48) | 16.0 | 0.36 |
| SPK 2011 | 0.7 (50) | 2.6 | 0.36 | 14.1 (49) | 44.6 | 0.36 |
| FK v220 + CK 2011 | 5.3 (48) | 37.6 | 0.36 | 1.4 (48) | 12.0 | 0.36 |
| *Archived MDIS CK snapshot (end date)* | | | | | | |
| 2011-09-22 | 4.8 (72) | 25.8 | 0.38 | 3.7 (71) | 17.8 | 0.58 |
| 2012-05-22 | 2.9 (109) | 22.0 | 0.35 | 8.0 (108) | 64.7 | 0.60 |
| 2012-09-19 | 2.9 (117) | 19.8 | 0.34 | 8.8 (116) | 64.2 | 0.60 |
| 2013-03-18 | 2.9 (126) | 18.2 | 0.32 | 9.5 (125) | 64.2 | 0.60 |
| 2013-09-18 | 0.8 (136) | 2.9 | 0.31 | 14.3 (135) | 64.8 | 0.60 |
| 2014-04-20 | 0.8 (140) | 3.3 | 0.30 | 14.4 (140) | 66.0 | 0.60 |
| 2014-09-21 | 0.8 (154) | 3.7 | 0.28 | 14.4 (155) | 76.1 | 0.59 |
| *Snapshot with the 2011 constants (end date)* | | | | | | |
| 2011-09-22 | 11.4 (71) | 37.2 | 0.85 | 0.8 (71) | 2.6 | 0.38 |
| 2012-05-22 | 14.6 (108) | 68.4 | 0.58 | 0.9 (108) | 8.5 | 0.33 |
| 2012-09-19 | 14.6 (116) | 66.7 | 0.58 | 1.0 (116) | 8.0 | 0.32 |
| 2013-03-18 | 14.6 (125) | 66.7 | 0.62 | 1.1 (125) | 9.5 | 0.30 |
| 2013-09-18 | 7.8 (136) | 61.5 | 0.61 | 3.9 (135) | 21.3 | 0.26 |
| 2014-04-20 | 8.0 (140) | 65.6 | 0.62 | 3.9 (140) | 21.5 | 0.25 |
| 2014-09-21 | 8.9 (154) | 82.2 | 0.62 | 4.3 (155) | 23.6 | 0.21 |
| *Final kernels with monthly CKs: light-time convention* | | | | | | |
| LT+S | 0.8 (164) | 3.8 | 0.26 | 15.3 (165) | 83.7 | 0.59 |
| LT | 1.8 (164) | 7.6 | 0.26 | 16.0 (165) | 89.9 | 0.59 |
| none | 0.9 (164) | 4.0 | 0.69 | 15.3 (165) | 83.6 | 0.76 |

It cannot be tested on 27 labels, because that snapshot gives no geometry for them (its kernels have no attitude at that epoch); it holds for 368 of the other 454. Of the 86 labels where it fails, 81 are reproduced by no archived snapshot and 5 by another snapshot than the one it names. In all, 86 labels match no archived snapshot; most were acquired after the last intermediate snapshot (September 2014). We did not find the kernels they were made with among the archived ones; whether such kernels exist outside the archive we cannot tell from the data. A user who takes geometry from EDR labels therefore mixes several generations of kernels, and only the creation date of each product tells which.

Table S5: EDR labels by creation month (consecutive months with the same result on one row): the earliest archived NAIF snapshot of the MDIS CKs whose geometry reproduces the label (ray of the reference pixel within 2 $\mu$rad of the label RA/DEC, mid-exposure; number of images in brackets). The snapshot 2011-06-03 is the 2011 set of Table S3 (CK 2011 + FK v220 + PCK, SPK 2011) and 2015-04-30 the final CK. Prediction written before the run: the first snapshot ending between acquisition and creation (only defined for some images). Post hoc: the first snapshot ending after the acquisition; a label is left out of the count when that snapshot gives it no geometry (no attitude data at that epoch).

| Created | Cameras | Images | Earliest matching snapshot | Prediction | Post hoc |
|---|---|---:|---|---:|---:|
| 2011-05 | NAC, WAC | 14 | 2011-06-03 (7), 2011-09-22 (2), none (5) | 0/0 | 7/7 |
| 2011-10 | NAC | 1 | 2012-05-22 (1) | 0/0 | 1/1 |
| 2011-11 | NAC, WAC | 106 | 2011-06-03 (71), 2011-09-22 (25), 2012-05-22 (10) | 79/84 | 81/86 |
| 2011-12–2012-03 | NAC, WAC | 26 | 2012-05-22 (26) | 0/0 | 26/26 |
| 2012-06 | NAC, WAC | 18 | 2012-05-22 (16), 2012-09-19 (2) | 16/16 | 18/18 |
| 2012-07–2012-08 | NAC, WAC | 5 | 2012-09-19 (5) | 0/0 | 5/5 |
| 2012-10 | NAC, WAC | 4 | 2012-09-19 (1), 2013-03-18 (3) | 1/1 | 4/4 |
| 2012-11–2013-03 | NAC, WAC | 13 | 2013-03-18 (13) | 2/2 | 13/13 |
| 2013-04–2013-07 | NAC, WAC | 10 | none (10) | 0/0 | 0/10 |
| 2013-09 | NAC | 1 | 2013-09-18 (1) | 0/0 | 1/1 |
| 2013-10 | NAC, WAC | 3 | 2013-09-18 (1), 2014-04-20 (2) | 1/1 | 3/3 |
| 2013-11–2014-04 | NAC, WAC | 53 | 2014-04-20 (53) | 0/0 | 53/53 |
| 2014-05 | NAC, WAC | 25 | 2014-04-20 (7), 2014-09-21 (18) | 7/7 | 25/25 |
| 2014-06–2014-09 | NAC, WAC | 109 | 2014-09-21 (109) | 1/1 | 109/109 |
| 2014-10 | NAC, WAC | 37 | 2014-09-21 (16), none (21) | 16/16 | 16/37 |
| 2014-11–2015-03 | NAC, WAC | 50 | none (50) | 0/0 | 0/50 |
| 2015-04 | NAC | 6 | 2015-04-30 (6) | 2/2 | 6/6 |

**At low altitude the light-time convention moves the label by up to tens of metres** In the low-altitude sub-phase, the CDR label is 1.5 px from our image centre (median; 90th percentile 12.2) and 10.6 m from our sub-spacecraft point (Table S6). We first expected stellar aberration to be the cause, and this prediction failed: with light time alone the sub-spacecraft point moves further from the label (108.5 m), and with no correction it does not come closer (18.5 m).

The offset is along the ground track (median $-10.4$ m, the label behind ours) and 0.0 m across it, and it equals a nearly constant lag of $-8.1$ ms (95 % interval of the median $-8.1$ to $-8.1$; Fig. S3). This is the light time across the radius of Mercury, $R/c = 8.14$ ms. The label agrees with the apparent centre of Mercury, as the deprecated SPICE routine `SUBPT` computes it, and not

Table S6: Low-altitude sub-phase (S5): our geometry with the final kernels against the CDR label, at mid-exposure, for each light-time convention. Image centre in pixels (median and 90th percentile) and sub-spacecraft point in metres (median). Images: those of the three samples in S5 with a CDR label and the image centre on the planet (the sub-spacecraft point is compared for every S5 image with a CDR label). LT+S: light time and stellar aberration; LT: light time only. The apparent-centre convention is the one of the deprecated SPICE routine SUBPT; the residual centre shift is the half pixel of the reference pixel.

| | Centre (px) | | Sub-s/c (m) | |
|---|---|---|---|---|
| Convention | p50 | p90 | p50 | Images |
| Surface point, LT+S | 1.53 | 12.15 | 10.65 | 180 |
| Surface point, LT | 1.68 | 11.33 | 108.52 | 180 |
| Surface point, no correction | 1.52 | 12.59 | 18.50 | 180 |
| Apparent centre, SUBPT with LT+S | 0.72 | 1.02 | 0.14 | 180 |

with the light time to the surface point used by its successor `SUBPNT`. With the apparent centre our sub-spacecraft point is 0.1 m from the label and the lag is 0.0 ms; the remaining 0.7 px at the image centre is the half pixel of the reference pixel. The two conventions differ by $R/c$. With the surface-point convention, the label centre is more than 12.2 px from ours in one image out of ten, against 1.0 px with the apparent centre, and these are the images with the finest detail; the labels do not say which convention they use.

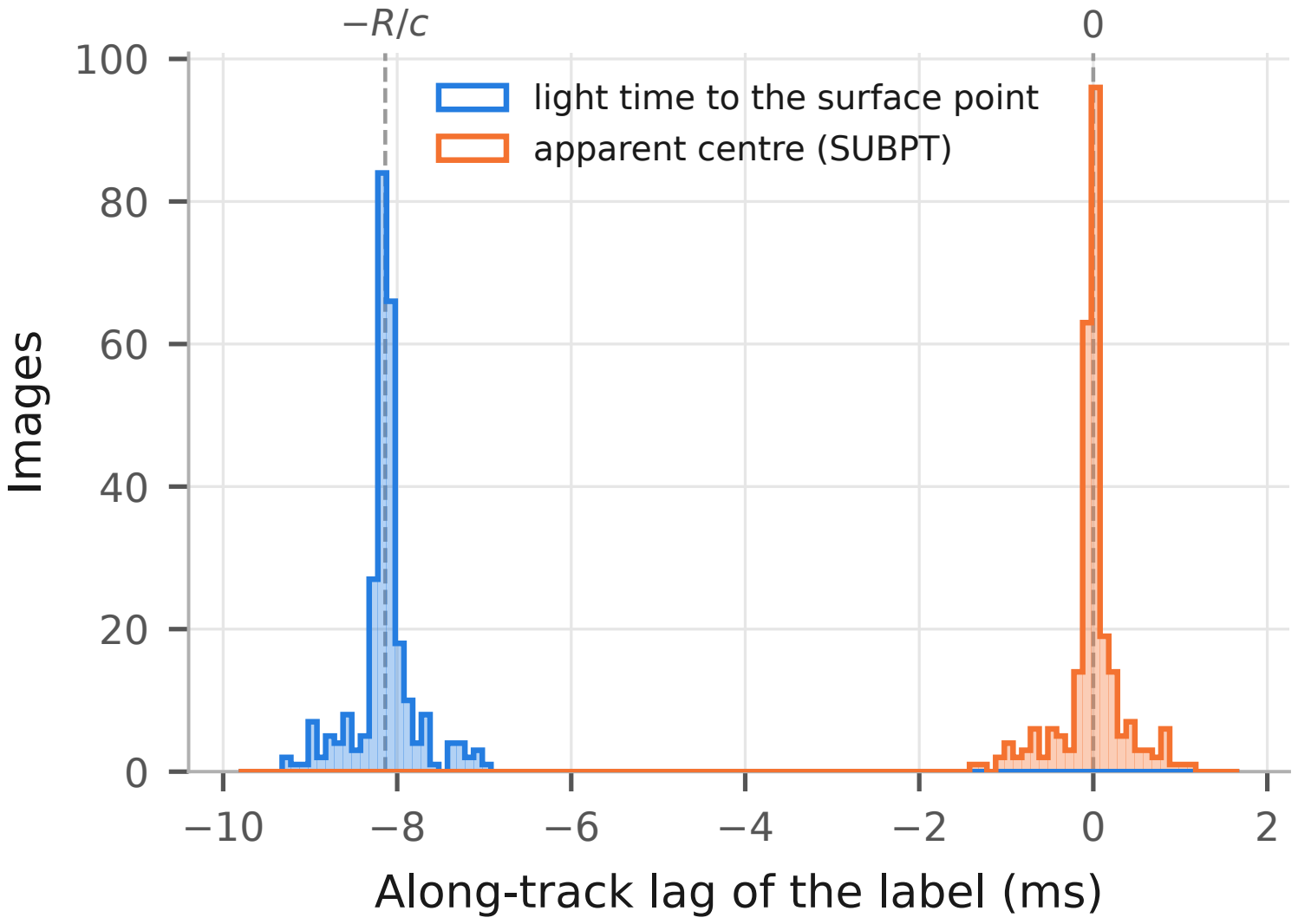


Figure S3: Low-altitude sub-phase (S5): offset of the CDR-label sub-spacecraft point from ours along the ground track, as a time lag, for the two light-time conventions (one count per image). With light time to the surface point the label lags by about $R_{\text{Mercury}}/c$; with the apparent centre of Mercury the lag is close to zero.

**Pointing difference between the EDR and CDR labels** The pointing of the EDR and CDR labels of the same image is not the same, and the difference is not noise (Fig. S4). In the flybys it is the same for every image of a camera; in orbit it changes smoothly with the acquisition date and differently for each camera; and it vanishes for the EDR products created in 2015, the year of

the CDR. In pixels, the shift of the image centre depends on the phase and is large at low altitude, where one kilometre on the ground is many pixels (Fig. S5).

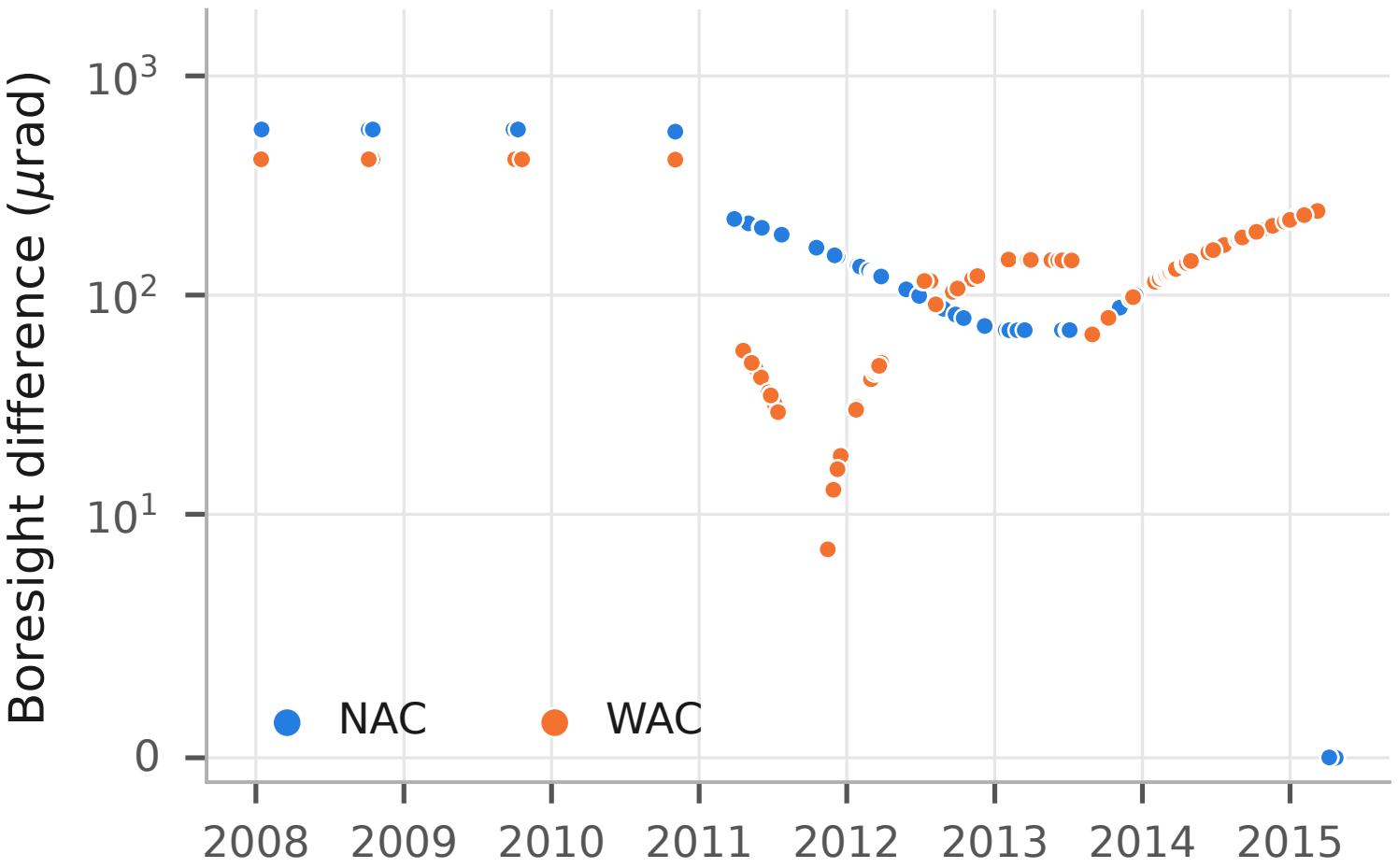


Figure S4: Angle between the boresight in the EDR label and in the CDR label of the same image, by acquisition date (samples M1, M2 and M3). Constant per camera during the flybys; smooth with time in orbit; zero for EDRs created in 2015.

**Model of the shift between levels (exploratory)** Following this model, a pointing difference $\theta$ gives a shift of $\theta/(k\,\mathrm{IFOV})$ pixels at any distance. The far views lie on that line or above it, none clearly below (Fig. S6); in orbit most points lie well above it, which shows a second component fixed on the ground. On the 161 images of the check half, the observed centre shift is 21.6 px (median; 90th percentile 242.2). The pointing term alone leaves 13.9 px, a fit of a scale and an offset per camera 6.6 px, and the physical predictor, which adds the change of the prime meridian of Mercury between the planetary constants of 2011 and the final ones, 3.0 px (95 % interval of the median 2.4 to 5.0; 90th percentile 56.9; WAC 0.7, NAC 12.4). Adding the change of radius (0.6 km) gives 2.9 px on the 161 images of the check half seen at an emission below $85^\circ$. The form of the physical predictor was chosen after the fit had been seen, so we report it as exploratory. The model does not explain the tail at the 90th percentile; grazing views and EDR products made with other kernels (Section S2.2) are the likely sources.

# S3 The geometry of M_lite against the DDR, and the pixel scale

The derived data records (DDR) of the archive give a per-pixel geometry of their own. This section compares the M_lite geometry with them and compares the two definitions of pixel scale found in the archive; the paper keeps the findings that bear on what a study should declare (Table 13 of the paper, items DDR and Pixel scale).

## S3.1 Method

At every control point of an image, the five DDR bands are read at the same pixel, with special values taken as missing. The DDR latitude and longitude are put on our sphere, and the arc from our point to it is split into a part $d_{\parallel}$ along the ground track of the line of sight, positive towards the spacecraft, and a part across it. A surface point at height $h$ above the sphere, seen at emission

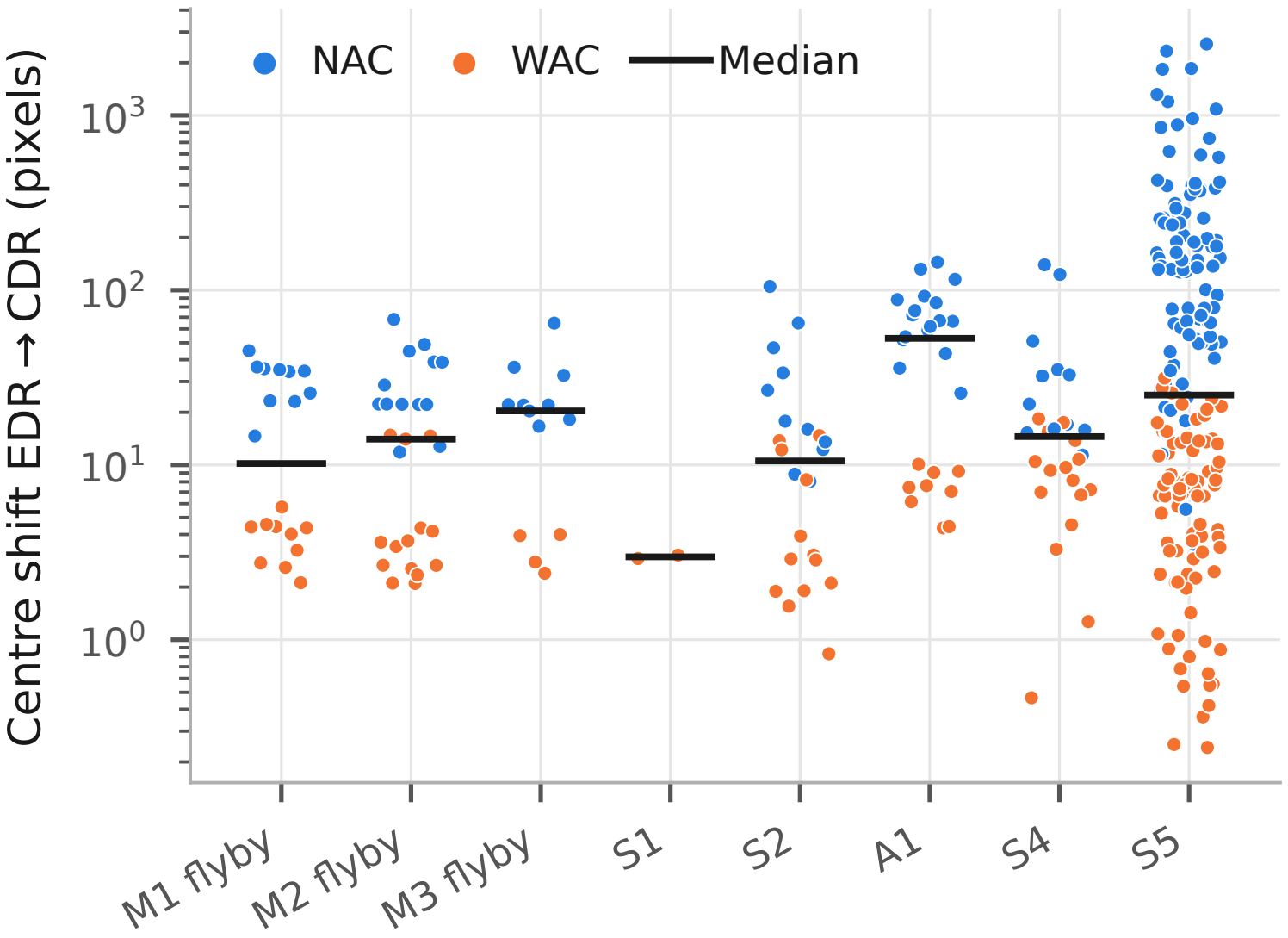


Figure S5: Shift of the image centre between the EDR and CDR labels of the same image, in pixels of the CDR, by mission phase or sub-phase (samples M1, M2 and M3; log scale).

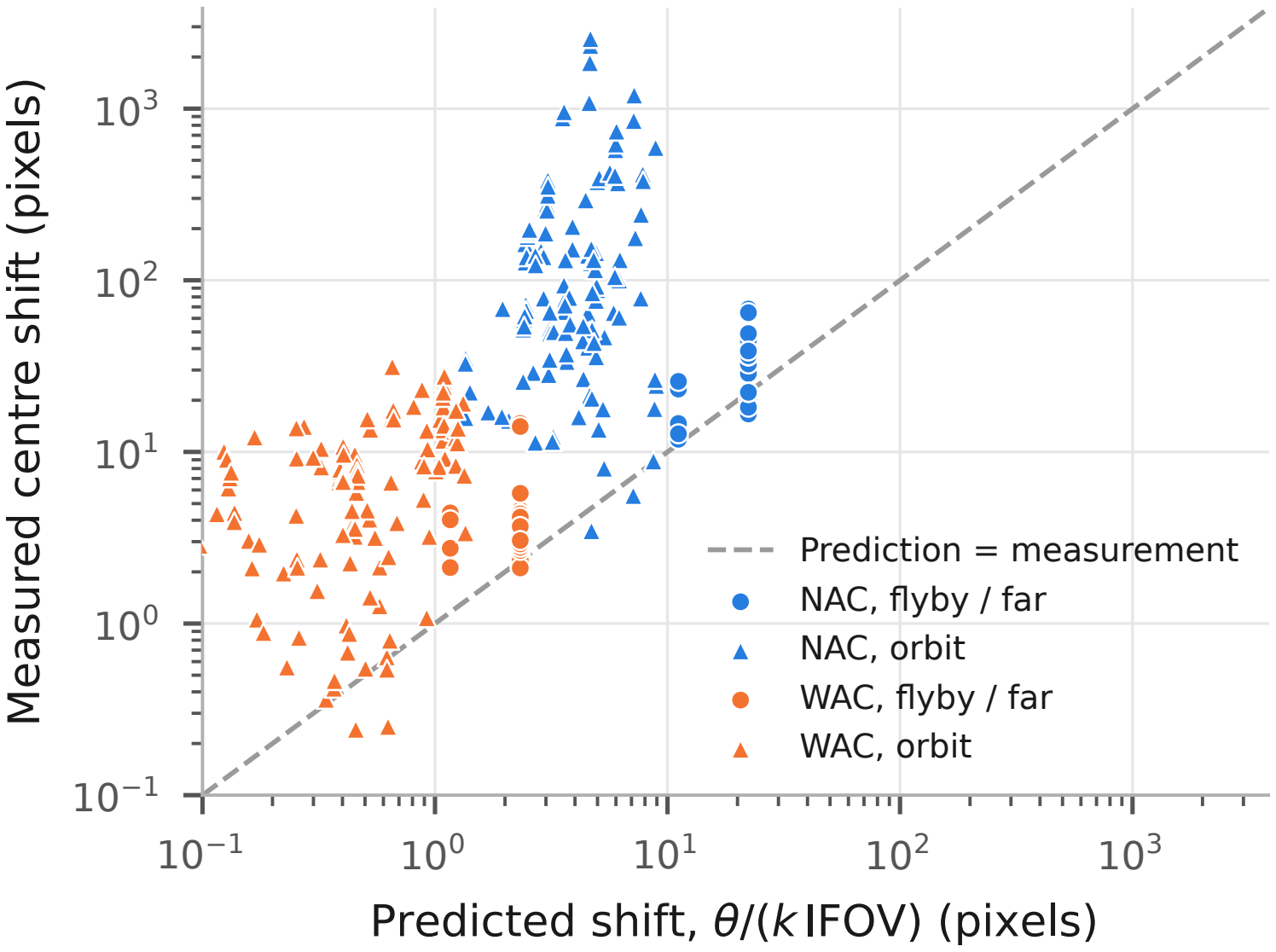


Figure S6: A pointing change $\theta$ moves the image by $\theta/(k\,\mathrm{IFOV})$ pixels at any distance ($k$: summing factor of the delivered image). Far views lie on the line or above it; in orbit most points lie well above it: a second, body-fixed component. One point per image of samples M1, M2 and M3, one per sample for the 2 images drawn in two samples (9 with a value below 0.1 pixel not shown, none of them a far view).

angle $e$, is met by the same ray a distance $h \tan e$ before the sphere, towards the spacecraft; for $e \geq 10^\circ$ we report $h = d_\parallel / \tan e$ as the height that would explain the along-track part. The pixel size of an image is the median spacing of our own control points, and the orientation is checked by also reading the DDR flipped and rotated. To test whether the along-track part is relief, the line of sight of every control point is also followed to the surface of the USGS elevation model, whose heights are given above the same 2439.4 km sphere: the point on the sphere gives a height $h_0$ from the model, the ray is intersected with the sphere of radius $R + h_0$, and the step is repeated until the height changes by less than 1 m (at most 20 times). The DDR point is then compared with this point as well as with the sphere point.

## S3.2 Results

Of the 234 M_lite images of M3, 234 have a DDR (12 of them also in version 2). In 173 of the 173 DDR files that have surface on our control points (version 1 of 86 NAC and 75 WAC images, and version 2 of 12 WAC images), the DDR is read with the same orientation as our tiles, and it is missing on 0.09 % of our surface points. The two geometries differ by a median of 222 m (9.8 pixels; 90th percentile 103.6) in the NAC and 629 m (0.9 pixels; 90th percentile 7.1) in the WAC, as medians of the images in version 1. In 123 of the 136 compared DDR files with control points seen at an emission angle of $10^\circ$ or more, the difference lies mostly along the ground track of the line of sight, and the heights that would explain it range from $-3.7$ to 3.7 km, inside the elevations of the global model (from 5.38 km below to 4.48 km above its datum radius of 2439.4 km [7]). When our line of sight is followed to the USGS elevation model [8], the median difference falls from 9.8 to 4.6 pixels in the NAC (222 to 47 m; halved or better in 43 of 86 images) and from 0.9 to 0.2 pixels in the WAC, and the heights implied by the DDR offsets follow the heights of the model ($r = 0.76$ over 34,856 NAC control points and $r = 0.93$ over 33,871 WAC points; median absolute difference 204 and 195 m). Much of the difference is therefore the relief: the DDR point lies on an elevation model and ours on the sphere. The rest is not: the 36 NAC images whose median emission angle at the control points is below $10^\circ$ still differ by 3.3 pixels after the relief is removed. The adjusted pointing, the constants kernel and the version of the elevation model are possible sources. The constants kernel that the DDR labels cite is not in the archive (Section 3.8), so its part cannot be tested with archived kernels, and we did not separate the other two. The phase angles agree to within $0.10^\circ$; incidence or emission differ by more than $1^\circ$ in 7 images, all with a median emission of at least $53.1^\circ$. Version 2 moves the points of the same images by 0.9 to 2.2 WAC pixels from version 1 (more than one pixel in 11 of 12); after the relief, version 2 is still 4.5 pixels from our points, and its implied heights differ from the model by 1,072 m, so that part is not relief. A label placed with the DDR and one placed with M_lite are therefore several NAC pixels apart (Table 13 of the paper, item DDR).

The pixel scale in the CDR labels (`HORIZONTAL_PIXEL_SCALE`) is the slant distance times the angular size of one pixel in 154 of the 154 M_lite images with a scale in the label (largest difference below 0.01 %). It does not include the tilt of the surface. The ground distance to the next pixel at the centre of our images is larger by a median of 2.4 % (from $-0.8$ to 411 %, the largest at an emission angle of $84^\circ$), and lies between the label value and the label value divided by the cosine of the emission angle in 152 of the 154 images; we have not traced the other two (Table 13 of the paper, item Pixel scale).

# S4 Mission phases, sub-phases and scene classes

Fig. 2 of the paper places the official mission phases on the journey to Mercury and shows, for every month in orbit, the lowest and the median altitude of the images, with the main changes of the orbit. Fig. S7 shows the monthly statistics the sub-phases of the paper come from: the number of images, the share compressed from 12 to 8 bits on board and the median pixel scale; the low-altitude sub-phase stands out in the last panel, with pixel scales an order of magnitude finer than in the primary mission. Fig. S8 shows one calibrated image of each phase and sub-phase present in the samples, with the pixels that do not hold a valid value marked in red.

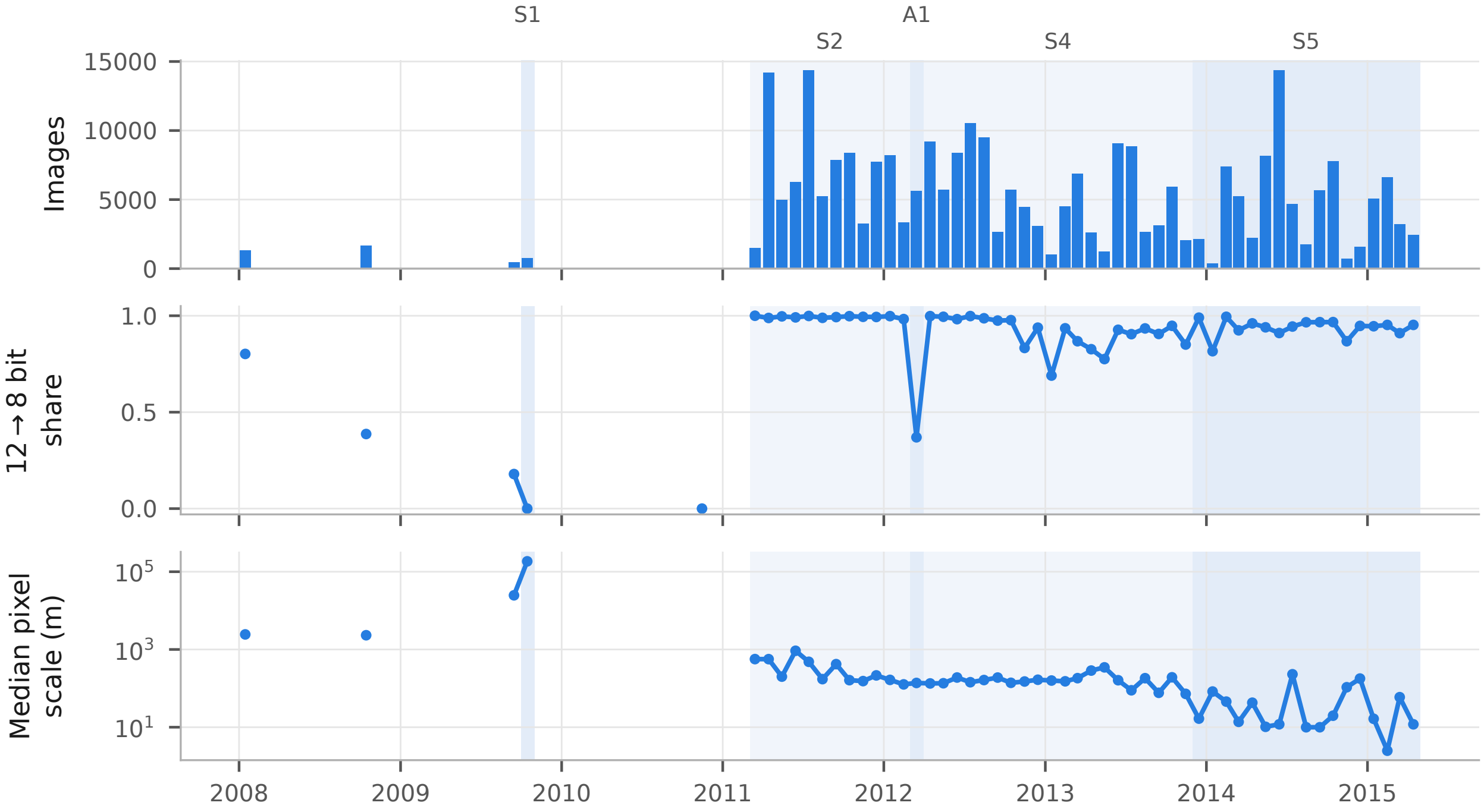


Figure S7: The MDIS archive month by month (EDR index): images, share of images compressed from 12 to 8 bits on board, and median pixel scale (log scale). Shaded: the sub-phases of Table S7.

The sub-phases are listed in Table S7. Fig. S9 crosses the phases and sub-phases with the scene classes of the index for the whole EDR index; many cells hold few images, which is why the samples are stratified. Table S8 gives how many surface images of the whole EDR index are classed as grazing light for each incidence cut.

# S5 Trained models: the range over seeds

Table S9 gives, for every cell of Table 11 of the paper, the error of the lowest and of the highest seed (%).

# S6 The declared-constraint baseline

Table S10 gives the numbers behind Fig. 6 of the paper: for each specification sentence that fails on at least one item, its family and class, its violations, the kinds of expectation that the declarations of the archive give on its keywords, and the violations that one of these expectations also flags.

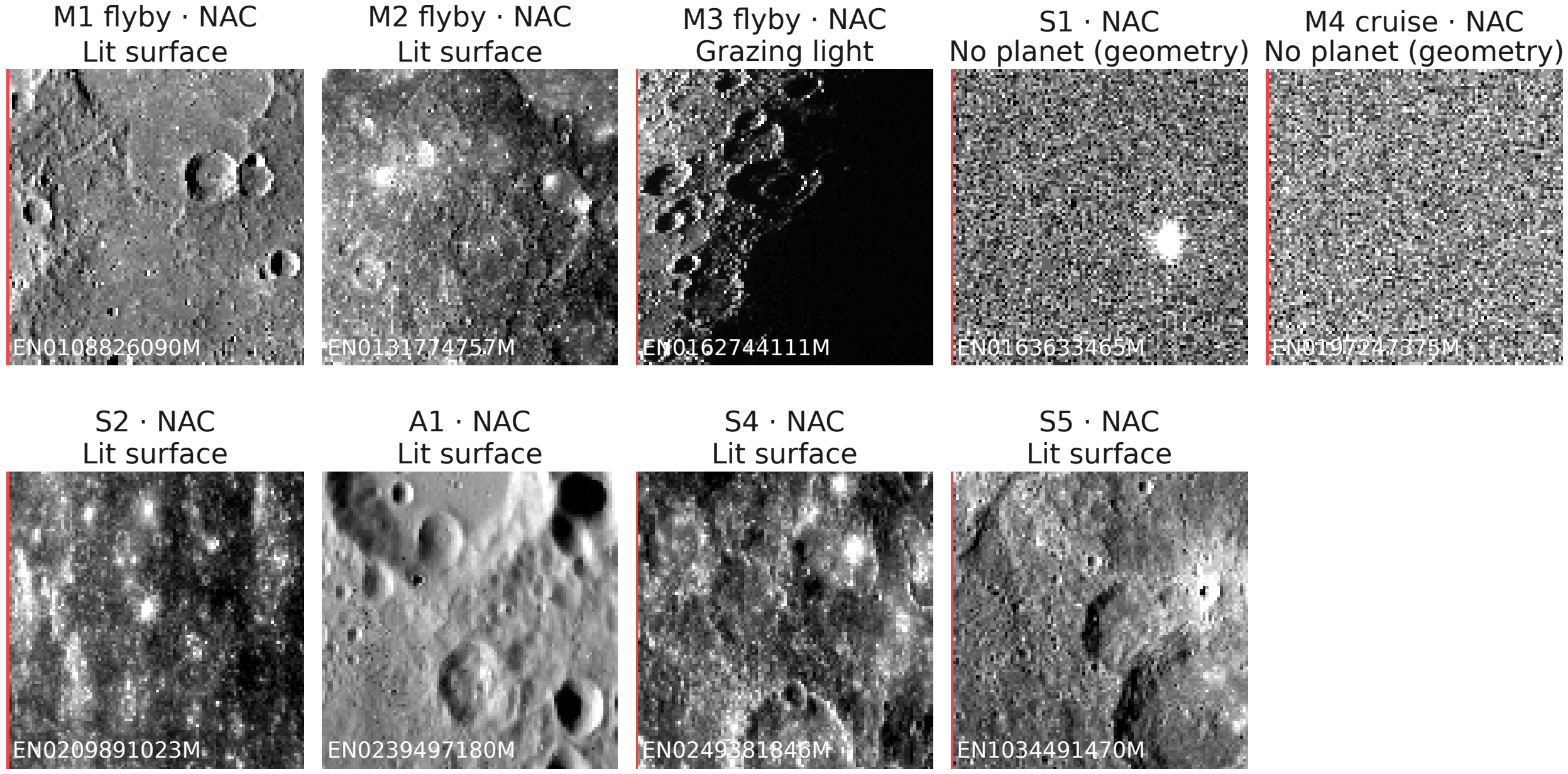


Figure S8: One calibrated radiance image (CDR) per mission phase or sub-phase of the samples, stretched between the 1st and 99th percentile of its valid pixels. Red: pixels flagged as not valid in the product (the masked dark columns at the left edge, and saturation).

Table S7: Sub-phases, defined where the data change considerably from month to month (decided by the authors from the monthly statistics of the index, Fig. S7, before any result was computed on them). An image whose start time falls in a sub-phase takes the sub-phase in place of its official phase. Official phases: the phases of the mission catalogue [9] that the dates of the sub-phase overlap (Orbit and Year $n$: Mercury Orbit and Mercury Orbit Year $n$); only S2 lies inside one. They are numbered in time order; the third is a single month flagged as an anomaly and is called A1 instead of S3: on-board 12-to-8-bit compression falls sharply and the median pixel scale is an order finer than in the months around it. S2 starts with the official orbital phase, two weeks before orbit insertion. Images: EDR index.

| Sub-phase | Start | Stop | Official phases | Images | NAC (%) |
|---|---|---|---|---:|---:|
| S1 Mercury 3 Departure Distant | 2009-10-01 | 2009-10-31 | M3 Flyby, M4 Cruise | 773 | $<1$ |
| S2 Primary Orbit | 2011-03-04 | 2012-02-29 | Orbit | 85,308 | 32 |
| A1 Anomaly | 2012-03-01 | 2012-03-31 | Orbit, Year 2 | 5,635 | 76 |
| S4 Extended High Altitude | 2012-04-01 | 2013-11-30 | Year 2, Year 3 | 107,747 | 52 |
| S5 Low Altitude | 2013-12-01 | 2015-04-30 | Year 3, Year 4, Year 5 | 79,238 | 82 |

Table S8: Surface images of the whole EDR index classed as grazing light for each incidence cut. The cut used in the paper is 75°; the others show how much a conclusion “by illumination” depends on it.

| Cut | Lit | Grazing | Grazing share (%) |
|---|---:|---:|---:|
| 60° | 86,066 | 184,236 | 68 |
| 70° | 136,316 | 133,986 | 50 |
| 75° | 168,577 | 101,725 | 38 |
| 80° | 209,410 | 60,892 | 23 |

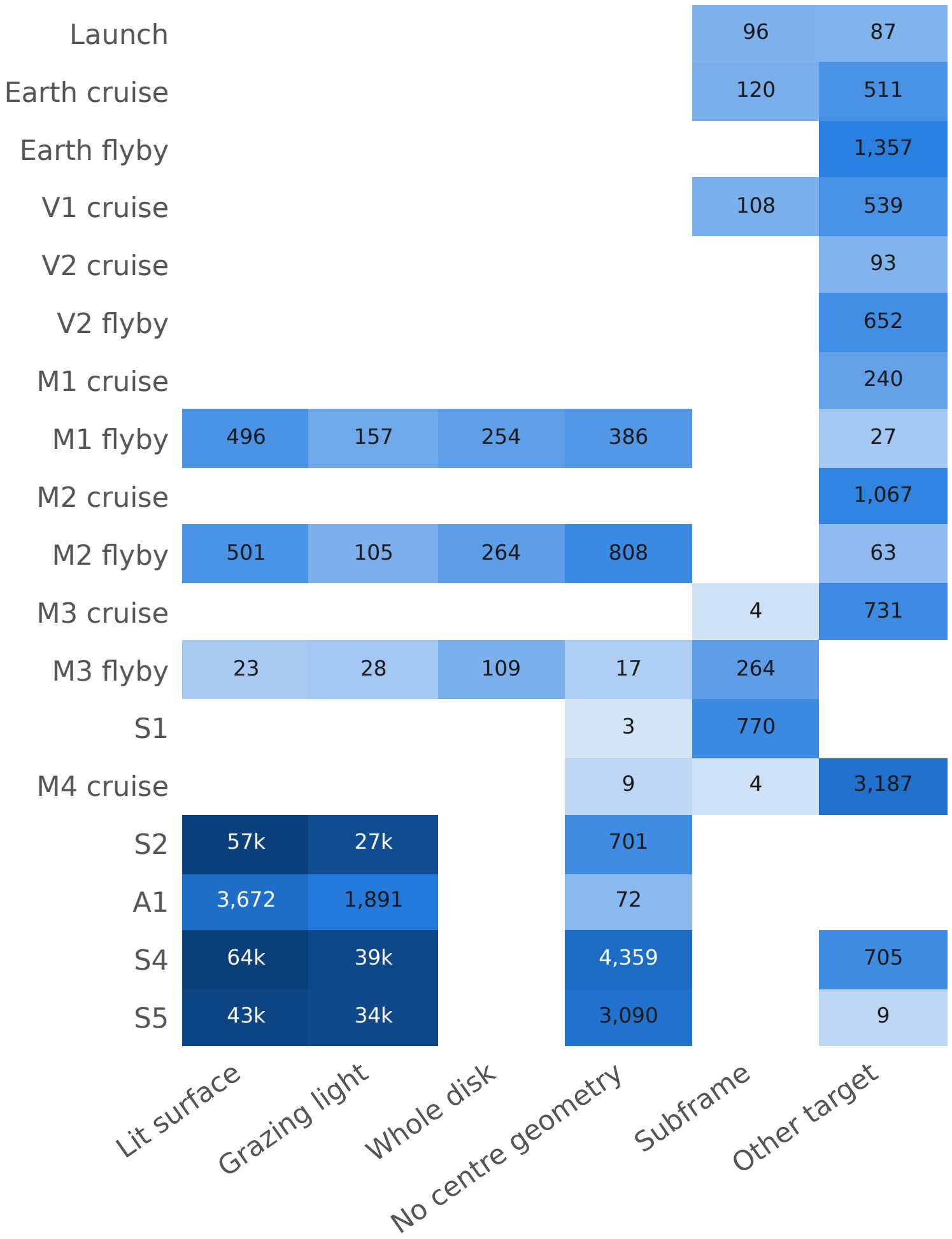


Figure S9: The whole EDR index as a matrix of mission phase or sub-phase and scene class (index version of the classes; counts in each cell, colour on a log scale).

Table S9: Held-out error (%) of the lowest and the highest seed, as lowest–highest, for every model and encoding of Table 11 of the paper.

| | | Trees | |
|---|---|---|---|
| Encoding | Table | value | windows |
| Physical | 5.59–5.81 | 5.41–5.67 | 2.17–2.66 |
| Masked min–max | 6.96–7.12 | 6.96–7.12 | 5.76–6.05 |
| Unmasked 1–99 | 24.73–25.04 | 24.85–25.16 | 5.98–6.46 |
| Masked 1–99 | 28.08–28.25 | 28.11–28.32 | 6.67–6.94 |
| ISIS default | 22.74–23.12 | 22.90–23.21 | 6.63–7.67 |
| Unmasked min–max | 41.74–41.74 | 41.74–41.74 | 41.74–41.74 |

Table S10: The specification sentences that fail on at least one item, against validation built from the declared constraints and run with Great Expectations (the numbers of Fig. 6 of the paper). Family: as in Table 6 of the paper; class of the sentence: * violation, † ambiguity, ‡ convention. Violations: items for which the predicate fails, of those tested; the counts of different rows are of different items and are not added. Rules: kinds of expectation that the declarations give on the keywords of the sentence (0: none). Seen: violations on a product on which one of these expectations also fails.

| Family | Sentence | Violations | Rules | Seen |
| --- | --- | ---: | ---: | ---: |
| F1 | Bandpass tables A–M in CALIB/SUPPORT* | 2 / 13 | 0 | 0 |
| F2 | Incidence and emission within 0–90 degrees* | 114 / 1,117 | 2 | 0 |
| F3 | N/A keywords by camera‡ | 806 / 1,860 | 3 | 0 |
| F3 | N/A keywords before and after the second flyby‡ | 200 / 1,860 | 2 | 0 |
| F3 | Orbit number from its start time* | 33 / 1,860 | 0 | 0 |
| F4 | Tables 1 and 4 saturate at DN 3000* | 1 / 2 | 0 | 0 |
| F4 | Quality byte 1 and the exposure* | 30 / 693 | 1 | 0 |
| F4 | Saturated pixel count above the onset† | 54 / 693 | 1 | 0 |
| F5 | Saturated pixels replaced by their special value* | 23 / 1,167 | 0 | 0 |
| F5 | Label statistics over the exposed area* | 159 / 693 | 12 | 147 |
| F5 | Subframe fill marked as `CORE_NULL`* | 40 / 40 | 0 | 0 |
| F6 | I/F from radiance, uncorrected* | 120 / 422 | 0 | 0 |
| F6 | I/F from radiance, corrected* | 120 / 232 | 0 | 0 |
| F6 | IF = IU / `MESS:EC_FACTOR`* | 120 / 181 | 0 | 0 |


\end{document}